\documentclass{article}

\usepackage{microtype}
\usepackage{graphicx}
\usepackage{subcaption}
\usepackage{booktabs}
\usepackage{array}
\usepackage{pifont}
\usepackage{hyperref}

\usepackage[preprint]{icml2027}
\hypersetup{pdfsubject={Preprint}}

\usepackage{amsmath}
\usepackage{amssymb}
\usepackage{mathtools}
\usepackage{amsthm}

\theoremstyle{plain}

\newtheorem{proposition}{Proposition}
\newtheorem{lemma}{Lemma}

\theoremstyle{definition}

\theoremstyle{remark}

\newcommand{\peektok}{\textsc{PeekTok}}
\newcommand{\cmark}{\ding{51}}
\newcommand{\xmark}{\ding{55}}
\newcommand{\pmark}{$\sim$}
\newcommand{\cnrc}{\mathrm{CNR}_c}

\icmltitlerunning{PeekTok: Pre-Encoder Nested Tokenization}

\begin{document}

\twocolumn[
  \icmltitle{PeekTok: Pre-Encoder Nested Tokenization for High-Resolution Transformers}

  \icmlsetsymbol{equal}{*}

  \begin{icmlauthorlist}
    \icmlauthor{Othman Sbai}{ind}
  \end{icmlauthorlist}

  \icmlaffiliation{ind}{Independent Researcher, Zurich, Switzerland}
  \icmlcorrespondingauthor{Othman Sbai}{othman.sbai@ponts.org}

  \icmlkeywords{Adaptive Tokenization, Vision-Language Models, Vision Transformers, Morton Trie, Rotary Position Embeddings, Systems Efficiency}

  \vskip 0.3in
]

\printAffiliationsAndNotice{}

\begin{abstract}
Uniform patch grids drive high-resolution Transformers into prefill speed and memory walls. Existing token reducers either prune \emph{too late} (running dense layers first, stalling batching, and dropping multi-turn context) or split \emph{too blind} (blurring small targets, chasing texture, or running sequential crops). We introduce \peektok{}, a pre-encoder nested tokenizer that separates \emph{where to look} from \emph{how to spend tokens}, packing mixed-scale square tiles into static batches. Avoiding the empty-sibling tax of standard quadtrees, one parameter-free rule overlays fine tiles onto retained coarse parents one token at a time without double-counting, retiring covered parents to fit $3\times$--$7\times$ more sparse targets in 2D--3D while halting at native pixel pitch and collapsing to even grids under an analytical contrast-to-noise law. Scale-aligned rotary position embeddings keep frozen 2D vision--language models (VLMs) compatible. Guided by a $0.53\mathrm{M}$ head on frozen CLIP (or zero-training CLIP), \peektok{} matches native-4K dense visual question answering (VQA) accuracy up to $26.8\times$ faster on GPU prefill ($3.5\times$ multi-token), scales beyond dense memory limits, and holds across small crops, sparse scenes, and dense pages. It speeds up batch-$32$ serving up to $9.0\times$, reuses $77$--$84\%$ of cached tiles across turns ($0.0$\,pp Turn-3 drop), transfers zero-shot across five VLM families, adapts to documents from $110$ box-free question--answer pairs with the frozen VLM as teacher, and trains 1D--3D Transformers from scratch.
\end{abstract}

\section{Introduction}
\label{sec:intro}

\begin{figure*}[t]
  \centering
  \includegraphics[width=0.96\textwidth]{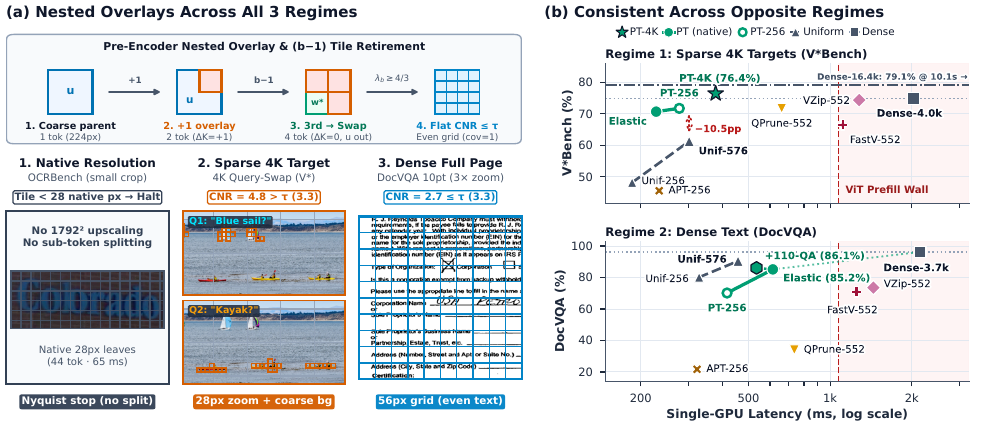}
  \caption{\textbf{\peektok{} adapts pre-encoder tokenization across small crops, sparse 4K scenes, and dense pages on frozen \texttt{Qwen2.5-VL-7B}}~\citep{bai2025qwen25vl}. \textbf{(a)} Top: fine square tiles overlay onto coarse parents, replacing each parent once covered. Bottom: small crops stop at native pixel pitch (left); high contrast-to-noise ratio ($\mathrm{CNR} > \tau$) shifts $28$\,px tiles from sail to kayak when the query changes (middle); flat contrast ($\mathrm{CNR} \le \tau$) falls back to an even $56$\,px grid on dense text (right, $3\times$ zoom). \textbf{(b)} Single-GPU latency vs.\ accuracy (Table~\ref{tab:frozen_vlm}A--B): on \texttt{V*Bench}, \texttt{PT-4K} ($L{=}4$ Elastic, $76.4\%$, $378$\,ms) statistically ties $16.4\mathrm{k}$-token \texttt{Dense-3584} ($79.1\%$, $10.1$\,s; $p{=}0.47$) $26.8\times$ faster on 1-token prefill; on \texttt{DocVQA}, pruners stall behind the ViT prefill wall while \peektok{} reaches $85.2\%$ zero-shot ($86.1\%$ with \texttt{+110-QA}, \S\ref{sec:query_adapt}).}
  \label{fig:hero}
\end{figure*}

A 4K street photo often hides its answer on one distant road sign, yet a Vision Transformer (ViT) spends equal compute on empty sky. Scanned forms, long waveforms, and 3D medical scans hit the same wall: uniform patch grids grow quadratically in 2D and cubically in 3D until encoder prefill dominates latency and GPU memory~\citep{wang2024qwen2vl,bai2025qwen25vl}. Existing token reducers force an awkward choice (Table~\ref{tab:positioning}). Post-encoder, intra-ViT, and in-LLM methods~\citep{bolya2023tome,chen2024fastv,yang2024visionzip,divprune2025} \emph{prune too late}: running dense layers first still hits high-resolution memory limits, stalls batch serving, and drops tokens that follow-up turns need. Pre-encoder shortcuts skip dense prefill, but \emph{split too blind}: thumbnails blur tiny text, pixel entropy~\citep{apt2025} chases water or foliage, and multi-crop search~\citep{wu2024vstar,dyfo2025} runs sequential passes one image at a time.

Why does an adaptive tokenizer shine on one benchmark and fail on the next? Deciding how to tokenize an input before the encoder runs comes down to \textbf{three physical properties} behind any single-turn query:
\begin{enumerate}
  \item \textbf{Real detail:} Does the source actually contain finer pixels, or would splitting only subdivide an already-small crop?
  \item \textbf{Coarse visibility:} Does the target stand out at low resolution, or is it undetectable?
  \item \textbf{Spatial spread:} Is the answer confined to a small spot that needs a handful of fine tiles, or spread across the whole input, calling for a uniform grid?
\end{enumerate}

Acting on those cues before a frozen encoder runs hits a geometric snag: standard quadtrees spend three extra sibling tiles per 2D split (seven in 3D) on empty neighbors. \peektok{} avoids this (\S\ref{sec:method}, Figure~\ref{fig:hero}a). A Source-Nyquist floor halts splitting at native pixel pitch. Above it, fine square tiles overlay onto coarse parents one token at a time, retiring a parent once all but one child is covered to fit $3\times$ more sparse 2D targets ($7\times$ in 3D). Under an analytical contrast-to-noise ratio (CNR) law, sharp peaks trigger local zoom over coarse context, whereas flat contrast collapses to an even grid. Rescaling rotary position embeddings (RoPE) to the finest tile stride aligns frozen 2D backbones, while scale-damped RoPE (\texttt{Scale-M-RoPE}) stabilizes deep multi-octave trees.

Tokenizing before the encoder changes what vision--language models (VLMs) can serve (Figure~\ref{fig:hero}b). Static batches decouple image resolution from ViT memory, unlock high-batch GPU serving, and let multi-turn dialogue splice new leaves into cached ViT tiles while blurred parents frame context without double-counting. Because the partitioner takes only a coarse score map, it pairs unchanged with four lightweight scorers: zero-training CLIP similarity, an open-world distilled head, a box-free question--answer (QA) adapter taught by the frozen VLM, or a tiny conv/variance stem in 1D--3D (\S\ref{sec:frozen}--\S\ref{sec:boundaries}).

\noindent\textbf{Contributions.}
\begin{itemize}\setlength{\itemsep}{1pt}\setlength{\parskip}{0pt}\setlength{\topsep}{2pt}
  \item \textbf{Pre-Encoder Partitioner \& Operating Law (\S\ref{sec:method}):} We introduce a parameter-free GPU partitioner and scale-aligned RoPE (Algorithm~\ref{alg:compiler}, Lemma~\ref{lem:compiler}) packing any score map into static batches for frozen encoders, plus a CNR law for mode and budget selection (Prop.~\ref{prop:criteria}).
  \item \textbf{Frozen 4K--8K VLMs, Serving \& Dialogue (\S\ref{sec:frozen}):} Without VLM retraining, \peektok{} accelerates 4K--8K GPU visual question answering (VQA) prefill \mbox{$7.7\times$--$26.8\times$} ($3.5\times$ multi-token) while matching native-4K dense accuracy, scales beyond dense memory, holds across mixed streams, speeds up batch-$32$ serving up to $9.0\times$, and reuses $77$--$84\%$ of cached ViT tiles ($0.0$\,pp Turn-3 drop).
  \item \textbf{Transfer, Self-Taught Adaptation \& 1D--3D Scaling (\S\ref{sec:boundaries}):} One COCO-distilled $0.53\mathrm{M}$ head transfers zero-shot across five native-/tile-grid VLM series (degrading on rigid AnyRes grids); a $352$\,KB adapter learns document routing from $110$ box-free QA pairs via the frozen VLM and transfers across VLMs; and \peektok{} validates 1D--3D scaling from scratch.
  \item \textbf{Verified Operating Boundaries (\S\ref{sec:related_conclusion}):} We validate Proposition~\ref{prop:criteria}'s two predicted limits: 4K GUI icons (where \peektok{} locates targets yet inherits dense VLM ceilings) and sub-$100\mathrm{M}$ ViTs (where scoring overhead outweighs encoder savings).
\end{itemize}

\section{\peektok{} Architecture and Operating Law}
\label{sec:method}

\peektok{} separates \emph{where to look} from \emph{how to spend tokens} (\S\ref{sec:intro}): a lightweight coarse pass scores where detail matters, a parameter-free partitioner and rotary rule (\S\ref{sec:compiler}--\S\ref{sec:rope}) pack mixed-scale tiles into static batches, and an operating law (\S\ref{sec:criteria}) picks mode and budget.

\begin{table*}[t]
  \caption{\textbf{Token-reduction paradigms across physical properties and serving requirements} (\cmark: yes; \pmark: partial; \xmark: no; fixed-$K$ disjoint trees pack $[B,K,d]$ while RL policies vary $K$, and in-LLM pruners re-route turns only by caching all post-ViT tokens). Only \peektok{} handles all three properties while packing static $[B,K,d]$ (batch, tokens, dim) batches pre-ViT.}
  \label{tab:positioning}
  \vskip 0.05in
  \centering
  \scriptsize
  \setlength{\tabcolsep}{1.0pt}
  \renewcommand{\arraystretch}{0.88}
  \begin{tabular}{@{}lccccccc@{}}
    \toprule
    Paradigm & \shortstack{Pre-ViT\\Savings} & \shortstack{Real Detail\\(Nyquist)} & \shortstack{Coarse\\Visibility} & \shortstack{Spread \&\\Budget} & \shortstack{Static\\$[B,K,d]$} & \shortstack{Multi-Turn\\Re-Route} & \shortstack{1D--3D\\Inputs} \\
    \midrule
    Post-ViT / In-LLM (\emph{FastV, VisionZip}~\citep{chen2024fastv,yang2024visionzip,zhang2025sparsevlm}) & \xmark & \xmark & \xmark & \xmark & \pmark & \xmark & \xmark \\
    Intra-ViT Pruners (\emph{QuietPrune}~\citep{quietprune2026}) & \pmark & \xmark & \xmark & \xmark & \pmark & \pmark & \xmark \\
    Blind Pre-ViT / VLM Thumb.\ (\emph{APT}~\citep{apt2025}, Table~\ref{tab:ablations}) & \cmark & \xmark & \xmark & \xmark & \cmark & \pmark & \pmark \\
    Rigid Crops / 2-Scale (\emph{MultiBox, DyFo}~\citep{wu2024vstar,dyfo2025}) & \cmark & \xmark & \xmark & \pmark & \pmark & \pmark & \xmark \\
    Elastic Uniform Grids (\emph{FlexiViT, NaViT}~\citep{flexivit2023,dehghani2023navit}) & \cmark & \pmark & \cmark & \xmark & \cmark & \cmark & \pmark \\
    Disjoint Trees / RL (\emph{Quadformer, SPLIT}~\citep{quadformer2023,split2026}) & \cmark & \xmark & \xmark & \xmark & \pmark & \xmark & \pmark \\
    \midrule
    \textbf{\peektok{} (Ours)} & \cmark & \cmark & \cmark & \cmark & \cmark & \cmark & \cmark \\
    \bottomrule
  \end{tabular}
\end{table*}

\subsection{Coarse Scorer, Source-Nyquist Floor, and Nested Tile Retirement}
\label{sec:compiler}

\noindent\textbf{Scorer-Agnostic Interface.}
Algorithm~\ref{alg:compiler} takes a score map from any coarse scorer. Given a $D$-dimensional input of native size $R_{\mathrm{orig}} \in \mathbb{R}^D$ on canvas side $C_a$ ($a \in [D]$), the tree starts from $N_0$ coarse roots $\mathcal{V}_0$ of width $s_0$ and branches by $b = 2^D$ across octaves $\mathcal{V}_\ell$ of width $s_\ell = s_0 2^{-\ell}$ to $N_{\max} = N_0 b^L$ cells, rescaling $S(x, q) \in \mathbb{R}^{B \times N_{\max}}$ per item to $\hat{S} \in [0, 1]^{N_{\max}}$. We pair Algorithm~\ref{alg:compiler} unchanged with four scorers: (i)~zero-training CLIP cosine maps (\texttt{MC2-S0}~\citep{mobileclip2_2025}, frozen $74.8\mathrm{M}$ trunk); (ii)~a $0.53\mathrm{M}$ feature pyramid network (FPN) head distilled on $8{,}000$ images in ${\sim}0.5$ GPU-hour with zero box loss (\texttt{FPN-Dual}, App.~\ref{app:crc_routers}); (iii)~a $352$\,KB QA query residual (\S\ref{sec:query_adapt}); and (iv)~a ${\le}0.05\mathrm{M}$ conv stem (or zero-parameter local variance) in 1D--3D (\S\ref{sec:elastic_lora}).

\begin{algorithm}[tb]
  \caption{Unified Tile-Retiring Partitioner with Source-Nyquist Floor}
  \label{alg:compiler}
  \begin{algorithmic}[1]
    \REQUIRE Score map $S \in \mathbb{R}^{B \times N_{\max}}$ ($N_{\max}{=}N_0 b^L$, $b{=}2^D$), source $R_{\mathrm{orig}}$, canvas $C^D$, floor $p_{\mathrm{leaf}}$, budget $K \in [N_0, N_{\max}]$, penalty $\lambda_b > 0$, order $\in \{\texttt{morton}, \texttt{rowband}\}$.
    \ENSURE Static batch $X_{\mathrm{tok}} \in \mathbb{R}^{B \times K \times d}$ (patch dim $d$), boxes $\{(c_k, E_k)\}_{k=1}^{K}$, stride $s_{\min} = \min_k E_k$.
    \STATE Normalize $\hat{S} \in [0, 1]^{B \times N_{\max}}$; compute cell means $\bar{S}(v)$ via $L$ bottom-up $\texttt{avgpool}_b$ passes.
    \STATE Score descendants ($\ell \ge 1$): $p_v^{(\ell)} \leftarrow \bar{S}(v) - \ell\lambda_b + \eta_{\mathrm{tie}}(v)$~\eqref{eq:trie_priority} (Lemma~\ref{lem:compiler}); mask to $-\infty$ where $N_0 b^{\ell-1} \ge K$ and $s_{\mathrm{nat}}(\ell) < p_{\mathrm{leaf}}$.
    \IF{$\lambda_b \ge b/(b{-}1)$}
      \STATE \emph{Even refinement:} rank parents ($\ell{<}L$) by mean child priority; split top $\lfloor(K{-}N_0)/(b{-}1)\rfloor$ into $b$ children ($\mathrm{cov}{=}1$) and overlay $(K{-}N_0)\bmod(b{-}1)$ leaves.
    \ELSE
      \STATE \emph{Local zoom:} init active and visited masks $\mathcal{A} \leftarrow \mathcal{V}_0$, $\mathcal{X} \leftarrow \mathcal{V}_0$; \textbf{for} round $r = 1$ \textbf{to} $T = O(L)$ \textbf{do}:
      \STATE \quad \emph{Refill:} add the $K - |\mathcal{A}|$ highest-scoring unvisited descendants ($\notin \mathcal{X}$) via one batched $\texttt{topk}$ to $\mathcal{A}, \mathcal{X}$.
      \STATE \quad \emph{Coverage \& swap:} recompute $\mathrm{cov}(v){=}\mathbf{1}\{v{\in}\mathcal{A} \lor n_{\mathrm{cov}}(v){=}b\}$ bottom-up ($\ell{=}L..1$); if active parent $u$ has $b{-}1$ covered children, swap $u$ for uncovered child $w^*$ and add $w^*$ to $\mathcal{X}$ ($\Delta K{=}0$).
      \STATE \quad \emph{Retire ($r{<}T$):} first drop active parents with $b$ covered children; then, on updated $\mathcal{A}$, drop middle tiles between a remaining active ancestor and descendant ($\Delta K{=}{-}1$).
    \ENDIF
    \STATE Gather $K$ active square tiles in \texttt{morton} or \texttt{rowband} order into static $[B, K, d]$ tensors with $\{(c_k, E_k)\}$ and $s_{\min}$.
  \end{algorithmic}
\end{algorithm}

\noindent\textbf{Source-Nyquist Floor.}
Splitting a tile below native pixel pitch only magnifies interpolation blur. At octave $\ell$, a tile spans $s_{\mathrm{nat}}(\ell) := \max_{a \in [D]} \frac{R_{\mathrm{orig},a}}{C_a} s_\ell$ source pixels along its longer axis, compared against one merged token's footprint $p_{\mathrm{leaf}} := m_{\mathrm{merge}} p_{\mathrm{ViT}}$ (patch stride $p_{\mathrm{ViT}}$ times spatial merger $m_{\mathrm{merge}}$, e.g., $2{\times}14{=}28$\,px). Bottom-up average pooling over $L$ levels gives each cell's mean score $\bar{S}(v)$, assigning every descendant $v \in \mathcal{V}_\ell$ ($\ell \ge 1$) priority
\begin{equation}
\label{eq:trie_priority}
p_v^{(\ell)} = \bar{S}(v) - \ell\lambda_b + \eta_{\mathrm{tie}}(v),
\end{equation}
with tie-breaker $\eta_{\mathrm{tie}}(v)$ (Lemma~\ref{lem:compiler}, App.~\ref{app:proofs}). Any octave below native pitch ($s_{\mathrm{nat}}(\ell) < p_{\mathrm{leaf}}$) is masked to $p_v^{(\ell)} \leftarrow -\infty$ once shallower levels fill the budget ($N_0 b^{\ell-1} \ge K$): fixed-canvas batches stay reachable for all $K \in [N_0, N_{\max}]$, while zero-upscale crops with $K_{\mathrm{Nyq}} := \prod_{a=1}^D \lceil R_{\mathrm{orig},a}/p_{\mathrm{leaf}}\rceil < K$ stop cleanly at $K_{\mathrm{Nyq}}$ native tokens.

\noindent\textbf{Unified Tile-Retiring Rule.}
Instead of $+3$-sibling quadtree splits, Algorithm~\ref{alg:compiler} promotes descendants by~\eqref{eq:trie_priority} one token at a time and \textbf{retires a parent once covered}. Calling a cell covered when active or all $b$ children are covered (count $n_{\mathrm{cov}}(u)$), parent $u$ stays active as context while $1 \le n_{\mathrm{cov}}(u) \le b{-}2$ ($\Delta K{=}{+}1$ per isolated child); at $n_{\mathrm{cov}}(u){=}b{-}1$, \peektok{} swaps $u$ for its last uncovered child cost-free ($\Delta K{=}0$), retiring $u$ at $n_{\mathrm{cov}}(u){=}b$ ($\Delta K{=}{-}1$) before dropping middle tiles between a remaining active ancestor and descendant (\emph{$2$-layer halo}, App.~\ref{app:proofs}). Critical penalty $\lambda_{\mathrm{unif}} := b/(b-1)$ ($4/3$ in 2D, $2$ in 1D, $8/7$ in 3D) clears the $[0, 1]$ score span so shallower octaves outrank deeper ones, separating:
\begin{itemize}\setlength{\itemsep}{1pt}\setlength{\parskip}{0pt}\setlength{\topsep}{2pt}
  \item \textbf{Local zoom ($\lambda_b < \lambda_{\mathrm{unif}}$):} High-scoring branches zoom to fine leaves while parents cover background.
  \item \textbf{Even refinement ($\lambda_b \ge \lambda_{\mathrm{unif}}$):} Depth penalty forces breadth-first splits, recovering exact uniform grids.
\end{itemize}
Because parent retirement frees slots, Algorithm~\ref{alg:compiler} alternates \texttt{topk} refills with bottom-up retirement for $T$ sync-free GPU rounds (skipping $\Delta K{=}{-}1$ drops on $r{=}T$ for exact $K$).

\begin{lemma}[Static Cover, Sparse Capacity, and Uniform Recovery]
\label{lem:compiler}
Under priorities~\eqref{eq:trie_priority} with $K \in [N_0, N_{\max}]$, $\lambda_b > 0$, and deterministic tie-breaker $\eta_{\mathrm{tie}}(v) \in [0, \min(\tfrac{1}{4}\lambda_b, \tfrac{1}{2(b-1)}))$ (formal details and proof in App.~\ref{app:proofs}):

\noindent\textbf{(1) Static Cover, Convergence \& Capacity.} For any fixed round cap $T \ge 1$, Algorithm~\ref{alg:compiler} emits exact $[B, K, d]$ batches (patch dim $d$) of square tiles (widths $E_k \in \{s_0, \dots, s_L\}$) covering $100\%$ of the domain with zero holes. Uncapped updates terminate without cycles at a $2$-layer-halo fixed point (${\le}2$ active tiles per pixel), while retaining parents fits $(2^D{-}1)\times$ more isolated fine targets per octave than disjoint $b$-ary trees for $D \ge 2$ ($3\times$ in 2D, $7\times$ in 3D; reducing at $D{=}1, b{=}2$ to disjoint binary splits).

\noindent\textbf{(2) Uniform \& Dense Recovery.} For any $D \in \{1, 2, 3\}$ at $\lambda_b \ge \lambda_{\mathrm{unif}} = b/(b-1)$, any Nyquist-admissible octave budget $K = N_0 b^m \le K_{\mathrm{Nyq}}$ collapses to the exact uniform grid $\mathcal{V}_m$ (and $K = N_{\max}$ recovers dense $\mathcal{V}_L$ for any $\lambda_b > 0$). Dividing rotary coordinates by the finest active width $s_{\min} = \min_k E_k$ restores exact dense rotary phases (sub-Nyquist $\mathcal{V}_1$ collapse in App.~\ref{app:proofs}).
\end{lemma}

In short, one parameter-free rule guarantees hole-free $[B, K, d]$ batches, packs $3\times$--$7\times$ more sparse targets than disjoint trees, and recovers exact uniform grids.

\noindent\textbf{Tile Resampling, Static Batches, and Ordering.}
Each tile is area-resampled onto the patch grid; square tiles avoid the $2{:}1$ stretch that drops a frozen square-stem probe from $100.0\%$ to $45.6\%$ even with anisotropic RoPE (Table~\ref{tab:app_ar2_stretch}). Exact-$K$ batches run under CUDA graphs without ragged indexing~\citep{gargantini1982effective,karras2012maximizing,kwon2023vllm,dao2024flashattention2}, sorted in \texttt{morton}~\citep{morton1966computer} for windowed/rotary ViTs or \texttt{rowband} for pixel-unshuffle connectors (\S\ref{sec:cross_backbone}).

\subsection{Minimum-Stride Alignment and \texttt{Scale-M-RoPE}}
\label{sec:rope}

Frozen backbones expect integer positions on a uniform grid. Dividing centers $c_k$ by finest active width $s_{\min} = \min_k E_k$ ($\tilde{c}_k = c_k / s_{\min}$) places fine leaves on unit steps and maps any uniform octave $\mathcal{V}_m$ onto its pretrained grid (Lemma~\ref{lem:compiler}(2), \S\ref{sec:frozen_taxonomy}). For $m_{\mathrm{merge}}{\times}m_{\mathrm{merge}}$ mergers ($m_{\mathrm{merge}}{=}2$), sub-patches scale by $m_{\mathrm{merge}}/s_{\min}$ (App.~\ref{app:proofs}); absolute position embedding (APE) backbones pack \texttt{rowband} grids or sample 2D APE at $c_k$ (Apps.~\ref{app:crc_routers}, \ref{app:owlv2}).

Across multi-octave trees, point-sampled RoPE~\citep{su2024roformer,heo2024ropevit} aliases over wide coarse tiles. For rotary pair $j$ ($\theta_j$ on axis $a(j) \in [D]$, tile width $E_{a(j)} = E_k$), averaging $e^{i\theta_j x}$ over a tent of excess width $\tilde{E}_{a(j)} := \max(E_{a(j)}/s_{\min} - 1, 0)$ damps $\mathbf{r}_j = \gamma_j^{\mathrm{tent}}(R_{\theta_j \tilde{c}}\mathbf{q})_j$ without box-sinc sign flips~\citep{tie2026}, followed by subspace $\ell_2$ rescaling $\tilde{\mathbf{q}} = \Pi_{L_2}(\mathbf{r}; \mathbf{q})$ (and for keys $\mathbf{k}$; $\operatorname{sinc}(u) := \sin(u)/u$):
\begin{equation}
\label{eq:damping_kernels}
\gamma_j^{\mathrm{tent}}{=}\operatorname{sinc}^2\!\bigl(\tfrac{1}{4}\theta_j\tilde{E}_{a(j)}\bigr),\;
\Pi_{L_2}(\mathbf{r};\mathbf{q}){:=}\tfrac{\|\mathbf{q}\|_2\mathbf{r}}{\max(\|\mathbf{r}\|_2,\epsilon_0)}.
\end{equation}
Fine leaves ($\tilde{E}{=}0$) recover RoPE; Proposition~\ref{prop:rope} (App.~\ref{app:proofs}) proves norm and variance parity (\S\ref{sec:elastic_lora}).

\subsection{Analytical Operating Law and Mode Selector}
\label{sec:criteria}

When does zoom beat a uniform grid, and how should an unlabeled stream pick mode and budget? Consider a coarse-to-fine selector expanding $K_0$ of $N_0$ coarse cells into $K = K_0 b^L$ fine tokens ($\rho = K/N_{\max}$), where $N_+ = \rho_{\mathrm{fine}} N_0 \ge 1$ target cells draw i.i.d.\ $Z_i^+ \sim P_+$ (mean $\mu_+$) and $N_- = N_0 - N_+$ background cells draw i.i.d.\ $Z_j^- \sim P_-$ (mean $\mu_-$, std $\sigma_c$), with contrast $\cnrc := (\mu_+ - \mu_-)/\sigma_c$ and slack $\rho_{\mathrm{bg}} := (\rho - \rho_{\mathrm{fine}})/(1 - \rho_{\mathrm{fine}})$.

\begin{proposition}[Analytical Operating Law: Coverage and Break-Even]
\label{prop:criteria}
Split dense latency $t_{\mathrm{dense}} > 0$ into linear ($\alpha_{\mathrm{lin}} \in [0, 1]$) and quadratic ($\omega = 1{-}\alpha_{\mathrm{lin}}$) shares, with scorer latency $t_{\mathrm{score}} \ge 0$, fixed packing overhead $t_{\mathrm{fixed}} \ge 0$, and static-batch utilization $\kappa_{\mathrm{hw}} > 0$ (proof in App.~\ref{app:proofs}).

\noindent\textbf{(1) Coverage.} (a)~When target and background are indistinguishable at coarse scale ($D_{\mathrm{TV}}(P_+, P_-) = 0$), any index-symmetric selector picking $K_0 \le \rho N_0$ cells (uniform tie-break) satisfies $\mathbb{E}[\mathrm{Recall}] \le \rho$. (b)~Picking $K_0 = \lceil \rho N_0 \rceil$ for $\rho \in (\rho_{\mathrm{fine}}, 1)$ under $P_\pm = \mathcal{N}(\mu_\pm, \sigma_c^2)$ yields per-target miss probability (standard normal CDF $\Phi$)
\begin{equation}
\label{eq:cnr_gauss}
\limsup_{N_0 \to \infty} \mathbb{P}(\mathrm{miss}) \le \Phi\!\bigl(\Phi^{-1}(1 - \rho_{\mathrm{bg}}) - \cnrc\bigr).
\end{equation}
{\normalfont Miss rates thus vanish once coarse contrast $\cnrc$ clears the slack bar $\Phi^{-1}(1{-}\rho_{\mathrm{bg}})$, while zoom fails when contrast flattens ($\cnrc \to 0$) or targets fill the budget ($\rho_{\mathrm{bg}} \to 0$).}
\begin{table*}[t]
  \caption{\textbf{Zero-retraining \texttt{Qwen2.5-VL-7B} across full 4K--8K splits and unlabeled mixed streams} (full scorer/packing overhead included; bold: best per Panel~A budget tier and best non-ceiling zero-shot method in Panel~B; CIs in Table~\ref{tab:app_stats}). \textbf{A:} $1792^2$ 4K (\texttt{HR-4K}~\citep{hrbench2025}, \texttt{MME-RealWorld} [\texttt{MME-RW}]~\citep{zhang2025mmerealworld}, \texttt{RealWorldQA} [\texttt{RWQA}]), $2688^2$ 8K (\texttt{HR-8K}); $^\S$native $3584^2$/$5376^2$ ($L{=}4$, ${\le}18.3$\,GB); \texttt{p50}: 1-token MCQ ms (8K in parens). \textbf{B:} Identical zero-upscale native streams for all baselines ($N{=}791$ \& $2{,}191$; \texttt{DyFo}/\texttt{MultiBox}/\texttt{APT} on $791$; 4-split MCQ+ANLS \texttt{p50}; $556$-tok/$50{:}50$ in Table~\ref{tab:app_isobudget_556}).}
  \label{tab:frozen_vlm}
  \vskip 0.01in
  \centering
  \scriptsize
  \setlength{\tabcolsep}{4.0pt}
  \renewcommand{\arraystretch}{0.68}
  \begin{tabular*}{\textwidth}{@{\extracolsep{\fill}}l r c c c c c r@{}}
    \toprule
    \multicolumn{8}{@{}l}{\textbf{Panel A: Full-Split 4K--8K High-Resolution Scenes} ($1792^2$ 4K, $2688^2$ 8K; $^\S$native $3584^2$ 4K / $5376^2$ 8K, $L{=}4$)} \\
    \midrule
    Method & Tok (8K) & V* ($191$) & HR-4K ($800$) & MME-RW ($849$) & RWQA ($765$) & HR-8K ($800$) & p50 ms (8K) \\
    \midrule
    Dense-1792 (Dense-2688 on 8K) & 4,096 (9.2k) & 74.35 & 67.38 & 43.35 & 67.71 & 63.88 & 2,145 (5,250) \\
    Dense-3584 (Dense-5376 on 8K)$^\S$ & 16,384 (OOM) & 79.06 & 70.12 & --- & --- & OOM & 10,144 (OOM) \\
    \midrule
    Uniform-256 & 256 & 50.79 & 54.37 & 34.75 & 64.18 & 46.00 & \textbf{192 (181)} \\
    MultiBox-256 (1+2 crop) & 256 & 65.97 & 59.62 & 36.63 & 63.01 & 53.25 & 232 (319) \\
    QuietPrune-256 (intra-ViT) & 256 & 62.30 & 50.25 & 35.81 & 55.16 & 52.75 & 853 (1,123) \\
    FastV-256 (in-LLM) & 256 & 63.35 & 59.25 & 38.40 & 60.92 & 55.25 & 1,050 (2,525) \\
    VisionZip-256 (post-ViT) & 256 & \textbf{74.35} & 64.38 & \textbf{40.75} & 64.84 & \textbf{63.25} & 1,348 (3,752) \\
    \peektok{}-256 (\texttt{MC2-S0}, 0-train) & 256 & 70.68 & 64.50 & 39.22 & \textbf{67.19} & 56.25 & 226 (302) \\
    \textbf{\peektok{}-256 (\texttt{FPN-Dual})} & 256 & 71.73 & \textbf{67.12} & 38.99 & 66.93 & 60.25 & 237 (342) \\
    \midrule
    Uniform-576 (Native) & 576 & 61.26 & 56.00 & 38.99 & 64.05 & 50.88 & 302 (\textbf{362}) \\
    DyFo-512 (3-pass search, $B{=}1$) & 512 & 67.02 & 57.12 & --- & --- & --- & 535 \\
    FastV-530 (in-LLM) & 530 (1.3k) & 72.25 & 64.12 & 37.22 & 66.01 & 62.75 & 1,085 (2,769) \\
    VisionZip-530 (post-ViT) & 530 (1.3k) & \textbf{77.49} & 66.62 & 42.17 & 67.06 & 65.75 & 1,256 (3,988) \\
    \textbf{\peektok{} (Elastic, $1792^2$/$2688^2$)} & 571 (1.3k) & 71.73 & 68.50 & \textbf{43.11} & \textbf{68.37} & 63.38 & \textbf{279} (657) \\
    \cmidrule(lr){1-8}
    \textbf{\peektok{} (Elastic, Nat.\ $3584^2$/$5376^2$)$^\S$} & 596--626 (1.4k) & 76.44 & \textbf{70.75} & --- & --- & \textbf{66.38} & 378 (1,154) \\
  \end{tabular*}
  \vskip 0.01in
  \setlength{\tabcolsep}{3.3pt}
  \begin{tabular*}{\textwidth}{@{\extracolsep{\fill}}l r c c c c c c r@{}}
    \midrule
    \multicolumn{9}{@{}l}{\textbf{Panel B: Zero-Shot Unlabeled Mixed Streams} ($N{=}791$ per-task \& unsaturated $N{=}2{,}191$ pooled; zero-upscale native)} \\
    \midrule
    Method & Mean Tok & V* ($191$) & OCR ($200$) & DocVQA ($200$) & InfoVQA ($200$) & \textbf{4-VQA ($791$)} & \textbf{4-VQA (2.2k)} & p50 (ms) \\
    \midrule
    Dense-Native (cap $1792^2$, $0$ upscale) & 2,628 & 74.87 & 98.50 & 96.27 & 77.39 & 86.76 & 83.40 & 1,413 \\
    \midrule
    VisionZip-552 (Native, post-ViT) & 424 & \textbf{74.35} & 98.50 & 73.59 & 56.41 & 75.71 & 71.77 & 938 \\
    FastV-552 (Native, in-LLM) & 424 & 66.49 & 98.50 & 70.87 & 62.61 & 74.62 & 68.66 & 826 \\
    QuietPrune-552 (Native, intra-ViT) & 424 & 71.73 & \textbf{99.00} & 33.95 & 45.32 & 62.50 & 56.18 & 517 \\
    DyFo-512 (3-pass search, $B{=}1$) & 512 & 67.02 & 96.00 & 80.60 & 54.12 & 74.43 & --- & 550 \\
    MultiBox-552 (1+2 crop, same scorer) & 552 & 71.20 & 44.00 & 44.30 & 33.76 & 48.31 & --- & 375 \\
    APT-256 (blind pixel-entropy) & 256 & 45.55 & 96.50 & 21.72 & 32.16 & 48.98 & --- & \textbf{271} \\
    Uniform-576 (Native) & 433 & 61.26 & 98.50 & \textbf{90.49} & \textbf{69.89} & 80.03 & 74.98 & 302 \\
    \textbf{\peektok{}-256} (\texttt{FPN-Dual}, static batch) & 256 & 71.73 & 97.00 & 70.16 & 49.08 & 71.99 & 63.40 & 323 \\
    \textbf{\peektok{} (Elastic, \texttt{MC2-S0}, 0-train)} & 525 & 64.92 & \textbf{99.00} & 74.34 & 68.72 & 76.75 & 71.06 & 385 \\
    \textbf{\peektok{} (Elastic, \texttt{FPN-Dual})} & 556 & 70.68 & \textbf{99.00} & 85.18 & 69.74 & 81.15 & 76.29 & 411 \\
    \textbf{\peektok{} ($56$\,px octave, $N_{\max}/4$)} & 654 & 71.73 & 98.50 & 86.51 & 68.83 & \textbf{81.39} & \textbf{76.71} & 475 \\
    \bottomrule
  \end{tabular*}
\end{table*}

\noindent\textbf{(2) Break-Even.} Adaptive encoding accelerates dense iff $\rho < \rho^*$, where $\rho^*{=}0$ if $t_{\mathrm{score}}{+}t_{\mathrm{fixed}} \ge t_{\mathrm{dense}}$, else the unique positive root on $(0, \infty)$ clamped to $[0, 1]$ (Eq.~\eqref{eq:rho_star}) of
\begin{equation}
\label{eq:breakeven}
(t_{\mathrm{score}} + t_{\mathrm{fixed}}) + \kappa_{\mathrm{hw}}\, t_{\mathrm{dense}}(\alpha_{\mathrm{lin}}\rho + \omega\rho^2) = t_{\mathrm{dense}}.
\end{equation}
\end{proposition}

\noindent Pre-encoder routing thus speeds up large encoders where prefill outweighs scoring ($t_{\mathrm{dense}} \gg t_{\mathrm{score}} + t_{\mathrm{fixed}}$), but stalls on small encoders ($\rho^*{=}0$, \S\ref{sec:failure_audit}).

\noindent\textbf{Automatic Mode-and-Budget Selector.}
Proposition~\ref{prop:criteria} motivates two zero-tuning rules across all scorers (App.~\ref{app:proofs}):
\begin{enumerate}\setlength{\itemsep}{1pt}\setlength{\parskip}{0pt}\setlength{\topsep}{2pt}
  \item \textbf{Joint Contrast--Sparsity Switch:} On native grid $G_{\mathrm{nat}}$ (normalized $\hat{S}_{\mathrm{nat}}$), lag-$1$ correlation $r_1$ sets effective cells $N_{\mathrm{eff}} \approx |G_{\mathrm{nat}}|\frac{1-r_1}{1+r_1}$ and noise peak $\tau = \sqrt{2\ln N_{\mathrm{eff}}}$ (adjusted via zero-floor fraction $p_0$, App.~\ref{app:crc_routers}). Comparing peak $\widehat{\mathrm{CNR}}_c = (\max \hat{S}_{\mathrm{nat}} - \mu_S)/\sigma_S$ to $\tau$ sets
  \begin{equation}
  \label{eq:noise_switch}
  \lambda_b = \begin{cases} 1/N_0 & \text{if } \widehat{\mathrm{CNR}}_c > \tau, \\ b/(b-1) & \text{otherwise.} \end{cases}
  \end{equation}
  Because $\mu_S, \sigma_S$ span the full input, widespread targets raise both, capping $(\mu_+{-}\mu_S)/\sigma_S < \sqrt{(1{-}\rho_{\mathrm{fine}})/\rho_{\mathrm{fine}}}$ as $\cnrc \to \infty$ and vetoing zoom on flat contrast or coverage $> (1+\tau^2)^{-1}$ (App.~\ref{app:proofs}).
  \item \textbf{Three-Tier Elastic Budget:} Above-noise scores $S_+ = \max(\hat{S} - \mu_S - \sqrt{\ln N_0}\,\sigma_S, 0)$ estimate active area $\rho_{\mathrm{eff}} = \|S_+\|_1^2 / (N_{\max}\|S_+\|_2^2)$ ($1$ if $S_+{\equiv}0$). Setting $K_{\mathrm{req}} = \min(K_{\mathrm{Nyq}}, N_{\max})$ when $\widehat{\mathrm{CNR}}_c \le \tau$ and $\min(K_{\mathrm{Nyq}}, N_0 + \rho_{\mathrm{eff}}(N_{\max}{-}N_0))$ when ${>}\tau$, then snapping to three tiers yields \textbf{\peektok{} (Elastic)}:
  \begin{equation}
  \label{eq:dyadic_ladder}
  K^* \in \bigl\{N_0 b,\; 2 N_0 b,\; N_0 b^2\bigr\},
  \end{equation}
  bucketing fixed $1792^2$/$3584^2$ ($5376^2$) into static CUDA-graph shapes ($\{256,512,1024\}$; $\{576,1152,2304\}$) and $L{=}3$ native-aspect $B{=}1$ streams into relative tiers ($16\times,8\times,4\times$, capped by $K_{\mathrm{Nyq}}$); a native-octave cap sets $K{=}\max(N_0, \min(\lfloor N_{\max}/b\rfloor, K_{\mathrm{Nyq}}))$ with~\eqref{eq:noise_switch} (Table~\ref{tab:frozen_vlm}B).
\end{enumerate}

\noindent\textbf{Intuition across regimes.} Sparse peaks clear $\tau$ at small $\rho_{\mathrm{eff}}$ (zooming on $N_0 b$); dense inputs stay ${\le}\tau$ (even $N_0 b^2$ grid); small inputs halt at $K_{\mathrm{Nyq}}$.

\section{Inference and Serving on Frozen VLMs}
\label{sec:frozen}

\noindent\textbf{Setup and Core Finding.}
All runs share frozen \texttt{Qwen2.5-VL-7B} weights, prompts, and one $24$\,GB RTX~3090. Table~\ref{tab:frozen_vlm}A reports 1-token multiple-choice median (\texttt{p50}) latency ($3.5\times$ faster at $16$-token decode, App.~\ref{app:vlm_extended}); Table~\ref{tab:frozen_vlm}B mixes 1-token VQA and $24$-token document QA (App.~\ref{app:vlm_extended}). \peektok{} timings and memory include the $74.8\mathrm{M}$ \texttt{MC2-S0} ($+0.53\mathrm{M}$ \texttt{FPN-Dual}) scorer and packing (${\sim}40$--$45$\,ms) against \texttt{Dense}, \texttt{VisionZip}~\citep{yang2024visionzip}, \texttt{FastV}~\citep{chen2024fastv}, \texttt{QuietPrune}~\citep{quietprune2026}, \texttt{DyFo}~\citep{dyfo2025}, \texttt{APT}~\citep{apt2025}, \texttt{MultiBox}, and \texttt{Uniform} (Table~\ref{tab:app_baseline_parity}). Each baseline fails in one regime: uniform grids blur 4K/8K targets, post-/intra-ViT pruners hit prefill walls and break reading order, and entropy/crop search chases texture or stalls at $B{=}1$; only \peektok{} holds across regimes.

\begin{figure*}[t]
  \centering
  \includegraphics[width=0.98\textwidth]{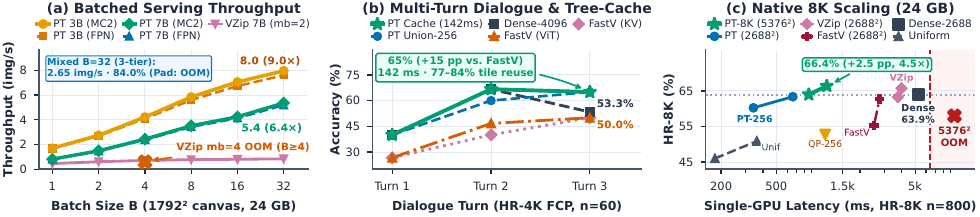}
  \caption{\textbf{Pre-encoder static packing unlocks batch-$32$ serving, cached dialogue, and native 8K scaling} on frozen \texttt{Qwen2.5-VL} ($24$\,GB): \textbf{(a)} homogeneous $[B, 256, d]$ throughput ($B{=}1..32$, $1792^2$) and mixed $B{=}32$ 3-tier ($2.65$\,img/s, $84.0\%$) vs.\ \texttt{VisionZip} (out of memory [OOM] at $B{\ge}4$ on \texttt{7B}; ViT micro-batch \texttt{mb=2} shown); \textbf{(b)} three-turn cross-entity shift (\texttt{HR-4K FCP}, $n{=}60$) with tree-node ViT caching ($142$\,ms Turn~3); \textbf{(c)} \texttt{HR-8K} ($n{=}800$, curves sweep low-to-high budgets), where native $5376^2$ ($66.4\%$) beats \texttt{Dense-2688} ($+2.5$\,pp, $4.5\times$ faster) and every $2688^2$ baseline while \texttt{Dense-5376} OOMs.}
  \label{fig:systems}
\end{figure*}

\subsection{High-Resolution Scenes and Mixed Streams}
\label{sec:frozen_primary}\label{sec:frozen_serving_crc}

\noindent\textbf{Scaling to Native 4K and 8K (Table~\ref{tab:frozen_vlm}A, Figure~\ref{fig:systems}c).}
At $1792^2$/$2688^2$, post-ViT \texttt{VisionZip} runs the full $4.1\mathrm{k}$--$9.2\mathrm{k}$-token ViT first ($4.5\times$--$11.0\times$ slower) to lead \texttt{V*Bench} (\texttt{V*}) and $2688^2$ \texttt{HR-8K}, while \peektok{} routes pre-ViT in ${\sim}40$\,ms. At $K{=}256$, \peektok{} leads \texttt{HR-4K} ($67.1\%$, $9.0\times$ faster than \texttt{Dense}) and \texttt{RealWorldQA}~\citep{xai2024realworldqa} ($67.2\%$ with $0$-train \texttt{MC2-S0}). Under~\eqref{eq:dyadic_ladder}, \textbf{\peektok{} (Elastic)} matches or beats \texttt{Dense-1792} ($-0.2$ to $+1.1$\,pp) and beats \texttt{VisionZip-530}/\texttt{FastV-530} (even at $K{=}1{,}024$, Table~\ref{tab:app_stats}) across \texttt{HR-4K}, \texttt{MME-RW}, and \texttt{RealWorldQA} $3.9\times$--$4.5\times$ faster ($7.7\times$--$8.0\times$ vs.\ \texttt{Dense}). Decoupling source resolution from ViT memory at $L{=}4$ ($3584^2$) lets static $K{=}512$ tie \texttt{VisionZip-530}'s $77.5\%$ on \texttt{V*} $3.4\times$ faster ($365$\,ms, Table~\ref{tab:app_stats}) and lets \textbf{Elastic} ($3584^2$) statistically tie $16.4\mathrm{k}$-token \texttt{Dense-3584} $26.8\times$ faster ($70.8\%$ vs.\ $70.1\%$ \texttt{HR-4K}, $p{=}0.73$, $+3.5$\,pp Fine-grained Cross-instance Perception [\texttt{FCP}]; $76.4\%$ vs.\ $79.1\%$ \texttt{V*}, $p{=}0.47$). At native $5376^2$, \peektok{} wins \texttt{HR-8K} outright (\textbf{$66.4\%$}, $16.4$\,GB) where \texttt{Dense-5376} runs out of memory (OOMs).

\noindent\textbf{Zero Double-Counting Under Spatial Overlap (Table~\ref{tab:ablations}).}
Coarse parents beside fine leaves cause zero hallucination or count inflation: \texttt{POPE}~\citep{li2023pope} affirmative rates match \texttt{Dense} ($39.5\%$ vs.\ $39.7\%$; \texttt{Disjoint}: $45.3\%$, $+5.7$\,pp, Table~\ref{tab:app_serving_twoturn_crc}A), and dense \texttt{PixMo-Count}~\citep{deitke2025molmo} mean absolute error (MAE) beats \texttt{Dense-1792} $7.4\times$ faster ($1.6$ vs.\ $1.7$; token-merging \texttt{VisionZip}: $4.8$). Because pooled parents blur fine detail, LLM attention routes queries to $28$\,px leaves ($67.2$--$70.9\%$) and reads parents as framing ($8.6$--$14.0\%$, trimmed from $13.7$--$17.0\%$ by the $2$-layer halo; App.~\ref{app:proofs}).

\noindent\textbf{Unlabeled Mixed Streams: Worst-Task Consistency (Table~\ref{tab:frozen_vlm}B, Figure~\ref{fig:hero}b).}
Real streams rarely label whether an input is a small crop, 4K scene, or dense page. Across identical zero-upscale streams of \texttt{V*}, \texttt{OCRBench}~\citep{liu2024ocrbench}, \texttt{DocVQA}~\citep{docvqa2021}, and \texttt{InfoVQA}~\citep{mathew2022infographicvqa} ($N{=}791$ and $2{,}191$), every baseline suffers a steep single-regime drop. Post-/intra-ViT pruners lose $22.7$--$62.3$\,pp on \texttt{DocVQA} ($1.3\times$--$2.3\times$ slower) by breaking multi-column reading order, whereas pre-encoder collapse keeps a contiguous page grid. \texttt{Uniform-576} runs faster ($302$ vs.\ $411$\,ms) and edges \peektok{} Elastic on \texttt{DocVQA} ($90.5\%$ vs.\ $85.2\%$, from $11.0\%$ header triggers), yet loses $13.6$\,pp on \texttt{V*}, while blind \texttt{APT-256} drops to $49.0\%$. Only \peektok{} keeps worst-task drop near $10$\,pp ($-9.8$\,pp at $N_{\max}/4$; $-11.1$\,pp \textbf{Elastic}), and $0$-train \textbf{\texttt{MC2-S0}} beats every pruner. Under matched $556$ tokens and per-image caps (Table~\ref{tab:app_isobudget_556}), \peektok{} posts the smallest worst-task drop, beats all pruners and per-image \texttt{Uniform} on 4-VQA, and stays within $0.4$--$0.9$\,pp of \texttt{VisionZip-738} on $50{:}50$ at $2.3\times$ speed (avoiding ragged $B{=}32$ OOMs).

\begin{table}[t]
  \caption{\textbf{Causal knockouts and overlap audit} (\texttt{Qwen2.5-VL-7B}, $K{=}256$, $1792^2$, $\tau_{\mathrm{root}}$, $800$-item \texttt{HR-4K}; CIs in Table~\ref{tab:app_stats}; \texttt{POPE} in Table~\ref{tab:app_serving_twoturn_crc}A). $^\star$Fixed zoom ($\lambda_b{=}1/64$, Row~2) on \texttt{V*}/\texttt{HR-4K}/\texttt{OCR}, switched on \texttt{DocVQA}; $^\dagger$unfloored fixed-zoom geometry (no switch/Nyquist).}
  \label{tab:ablations}
  \vskip 0.02in
  \centering
  \scriptsize
  \setlength{\tabcolsep}{1.2pt}
  \renewcommand{\arraystretch}{0.75}
  \begin{tabular}{@{}l c c c c r@{}}
    \toprule
    Ablation / Baseline ($K{=}256$) & V* & HR-4K & OCR & DocVQA & Max $\Delta$ \\
    \midrule
    \textbf{1.\ Full \peektok{}-256} (halo, switch) & 71.73 & \textbf{67.12} & \textbf{97.00} & \textbf{70.33} & --- \\
    2.\ Drop noise switch ($\lambda_b{=}1/64$) & 73.30 & 65.00 & \textbf{97.00} & 42.09 & $-28.2$ \\
    3.\ Drop $2$-layer halo ($4$-deep) & 73.30 & 66.38 & \textbf{97.00} & 68.10 & $-2.2$ \\
    4.\ Self-Routed VLM thumb. & 38.22 & 38.50 & 96.00 & 13.01 & $-57.3$ \\
    \midrule
    \multicolumn{6}{@{}l}{\emph{RoPE, Nyquist \& fixed-zoom geometry ($^\star$Row~2 on V*/HR/OCR; $^\dagger$unfloored):}} \\
    5.\ \texttt{Scale-M-RoPE} $\to$ \texttt{Point}$^\star$ & \textbf{74.35} & 64.12 & \textbf{97.00} & 69.23 & $-1.1$ \\
    6.\ \texttt{Disjoint} tree$^\dagger$ ($+5.7$ \texttt{POPE} Yes) & 70.16 & 63.38 & 28.50 & 32.09 & $-68.5$ \\
    7.\ Drop Source-Nyquist floor$^\star$ & 73.30 & 65.00 & 27.00 & 67.12 & $-70.0$ \\
    8.\ \texttt{MultiBox} (2-crop)$^\dagger$ & 63.35 & 60.88 & 45.50 & 41.03 & $-51.5$ \\
    9.\ \texttt{APT-256} (blind pixel-entropy) & 45.55 & 47.88 & 96.50 & 21.72 & $-48.6$ \\
    \midrule
    \multicolumn{6}{@{}l}{\emph{Stride norm.\ ($\lambda_b{=}4/3$, \texttt{OCR}):} Keep $s_{\min}$ \textbf{95.00\%} vs.\ 41.00\% ($-54.0$)} \\
    \multicolumn{6}{@{}l}{\emph{Overlap audit:} \texttt{POPE} Yes \textbf{39.5\%} (39.7\% Dense); \texttt{PixMo} MAE \textbf{1.63} (1.68 Dense)} \\
    \bottomrule
  \end{tabular}
\end{table}

\begin{figure*}[t]
  \centering
  \includegraphics[width=0.95\textwidth]{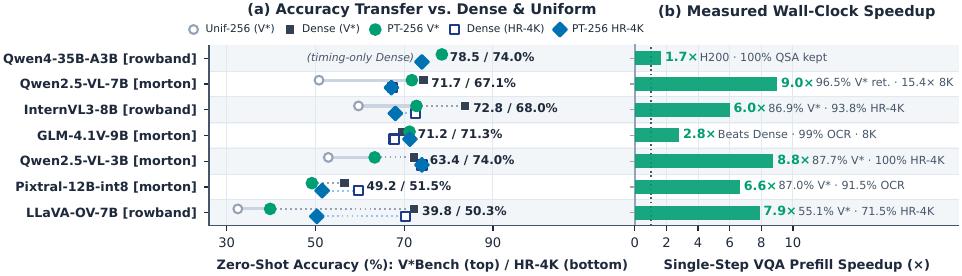}
  \caption{\textbf{One frozen $0.53\mathrm{M}$ \texttt{FPN-Dual} head transfers zero-shot across five native-/tile-grid VLM series (seven VLMs from six series tested}, Table~\ref{tab:app_cross_backbone}): \textbf{(a)} \peektok{}-256 retains $87$--$102\%$ of \texttt{Dense} \texttt{V*} (top) and $86$--$105\%$ of \texttt{Dense} \texttt{HR-4K} (bottom) on native-/tile-grid series ($55\%$ on AnyRes \texttt{LLaVA-OV}); \textbf{(b)} VQA prefill speedups reach $1.7\times$--$9.0\times$ (\texttt{GLM-4.1V-9B} beats \texttt{Dense} on 4K and runs 8K where \texttt{Dense} OOMs; \texttt{Qwen4-35B} Dense is timing/QSA-only on H200).}
  \label{fig:cross_backbone}
\end{figure*}

\subsection{Causal Knockouts, Serving, and Dialogue}
\label{sec:frozen_taxonomy}\label{sec:frozen_qwen4}

\noindent\textbf{Causal Knockouts (Table~\ref{tab:ablations}).}
Algorithm~\ref{alg:compiler} reaches the $2$-layer halo ($\le 2$ tiles/pixel) on $100\%$ of $1{,}591$ $L{=}3$ images in $4.2$--$5.3$ rounds (App.~\ref{app:proofs}). Dropping any safeguard breaks its target regime: removing switch~\eqref{eq:noise_switch} costs $28.2$\,pp on \texttt{DocVQA} ($p{<}10^{-12}$), dropping Source-Nyquist cuts upscaled \texttt{OCR} from $97.0\%$ to $27.0\%$, dropping the $2$-layer halo costs $2.0$--$2.2$\,pp on \texttt{POPE}/\texttt{DocVQA}, and unfloored \texttt{Disjoint} or \texttt{MultiBox} loses $29.3$--$38.2$\,pp on \texttt{DocVQA}. Replacing the external scorer with early-VLM thumbnail attention loses $28.6$--$57.3$\,pp; on 2D VLMs, \texttt{Scale-M-RoPE} ties $s_{\min}$ \texttt{Point-RoPE} ($p \ge 0.37$), whereas $s_{\min}$ drives uniform recovery ($95.0\%$ vs.\ $41.0\%$, $p{=}1.1{\times}10^{-16}$).

\noindent\textbf{Homogeneous and Mixed-Stream $B{=}32$ Serving (Figure~\ref{fig:systems}a).}
Static $[B, K, d]$ batches run $2.5\times$--$8.8\times$ faster \texttt{bf16} attention than variable-length kernels (App.~\ref{app:proofs}). At homogeneous $B{=}32$~\citep{kwon2023vllm} ($1792^2$, $24$\,GB), \texttt{VisionZip} OOMs at $B{\ge}4$ (\texttt{7B}; $0.83$\,img/s at $B{=}32$ with ViT micro-batch \texttt{mb=2}, Table~\ref{tab:app_serving_twoturn_crc}B), while \peektok{}-256 hits $5.2$--$5.4$\,img/s on \texttt{7B} (\textbf{$6.2\times$--$6.4\times$}) and $7.6$--$8.0$\,img/s on \texttt{3B} (\textbf{$8.6\times$--$9.0\times$}). On mixed $B{=}32$ streams (Table~\ref{tab:app_serving_twoturn_crc}B2), padded $[32, 1024]$ and ragged Elastic OOM, while~\eqref{eq:dyadic_ladder}'s three tiers sustain $\mathbf{2.65\,\mathrm{img/s}}$ ($\mathbf{3.2\times}$ vs.\ \texttt{VisionZip}) at $84.0\%$ ($83.4\%$ \texttt{Uniform-576}).

\noindent\textbf{Multi-Turn Dialogue and ViT Tree-Node Splicing (Figure~\ref{fig:systems}b).}
On 3-turn \texttt{HR-4K FCP} ($n{=}60$), caching all $4{,}096$ ViT tokens ($28$\,MB) for \texttt{FastV} stalls at $50.0\%$ ($1{,}583$\,ms total), whereas max-score union ($\max_t S_t$, $4$\,MB) hits \textbf{$65.0\%$} in $622$\,ms total ($+15.0$\,pp vs.\ \texttt{FastV}, $p{=}0.035$; $+11.7$\,pp vs.\ \texttt{Dense}). Because $77$--$84\%$ of tiles repeat across turns, keying a ViT cache by $(c_k, E_k, s_{\min})$ encodes only the $16$--$24\%$ new leaves as an isolated sub-pack without cross-tile ViT attention to cached tiles (refreshing if $s_{\min}$ deepens; $0.85$--$0.98$ cosine, App.~\ref{app:proofs}), cutting Turn~3 to $142$--$175$\,ms ($512$\,ms total; beating dense KV through $18$ turns at $8\times$--$16\times$ less KV memory, App.~\ref{app:vlm_extended}). Turn~1 parents anchor LLM context at $0.0$\,pp Turn-3 drop across \texttt{Qwen2.5-VL} ($65.0\%$), \texttt{GLM-4.1V} ($68.3\%$), and \texttt{InternVL3} ($71.7\%$); longer sessions need recency decay or elastic tiers once $K$ fills.

\section{Transfer, Adaptation, and 1D--3D Scaling}
\label{sec:boundaries}

\begin{table}[t]
  \caption{\textbf{Box-free 110-shot ($352$\,KB) query residual and $0$-query transfer} (square $1792^2$, $\tau_{\mathrm{root}} := \sqrt{2\ln N_0}$ isolates zoom; bold: $p{<}0.05$; native $\tau(N_{\mathrm{eff}}, p_0)$ in \S\ref{sec:query_adapt}; Table~\ref{tab:app_stats} CIs).}
  \label{tab:transfer_adapt}
  \vskip 0.01in
  \centering
  \scriptsize
  \setlength{\tabcolsep}{0.75pt}
  \renewcommand{\arraystretch}{0.72}
  \begin{tabular}{@{}l c c c c@{}}
    \toprule
    Benchmark ($n$) & \shortstack{Zero-Shot\\($K{=}256$)} & \shortstack{+110-QA\\($K{=}256$)} & \shortstack{Zero-Shot\\(Elast.,$\tau_{\mathrm{root}}$)} & \shortstack{+110-QA\\(Elast.,$\tau_{\mathrm{root}}$)} \\
    \midrule
    \texttt{DocVQA} ($200$) & 70.33 & \textbf{80.42} & 75.78 & \textbf{86.57} \\
    \texttt{ChartQA-test} ($298$) & 68.09 & 68.59 & 66.60 & 65.72 \\
    \texttt{InfoVQA} unseen ($300$) & 44.12 & 45.26 & 52.66 & \textbf{56.38} \\
    \texttt{ScreenSpot-Pro} 4K ($259$) & 26.25 & 25.48 & 34.75 & 34.36 \\
    \texttt{V*Bench} open-world ($191$) & 71.73 & 70.16 & 72.77 & 72.25 \\
    \texttt{HR-4K} / 4K-Text ($800$/$248$) & 67.12 & 66.62 & 69.38/79.84 & 68.75/79.44 \\
    \texttt{MME-RW} 5-dom.\ ($250$) & 41.60 & 41.60 & 51.60 & 52.40 \\
    \midrule
    \multicolumn{5}{@{}l}{\emph{Zero-upscale native large splits ($0/1{,}000$ strided train--eval \texttt{pHash}):}} \\
    \texttt{DocVQA-val} strided ($500$) & 67.17 & --- & 73.56 & \textbf{85.23} \\
    \texttt{InfoVQA-val} unseen ($500$) & 45.01 & --- & 63.17 & \textbf{70.65} \\
    \texttt{OCRBench} official ($1{,}000$) & 69.70 & --- & 79.90 & \textbf{81.90} \\
    \midrule
    \multicolumn{5}{@{}l}{\emph{Zero-shot transfer of \texttt{Qwen2.5}-trained residual ($0$ target queries, \texttt{DocVQA} $200$):}} \\
    \texttt{GLM-4.1V-9B} (2D-RoPE) & 52.37 & \textbf{62.22} & 69.99 & \textbf{85.54} \\
    \texttt{InternVL3-8B} (Thumb-Elast.) & 53.32 & \textbf{66.89} & 57.16 & \textbf{73.75} \\
    \bottomrule
  \end{tabular}
\end{table}

\subsection{Cross-Backbone Zero-Shot Transfer}
\label{sec:cross_backbone}

Because pre-encoder routing touches only input tiles and coordinates, one COCO-distilled $0.53\mathrm{M}$ \texttt{FPN-Dual} head~\citep{lin2014microsoft} (App.~\ref{app:crc_routers}) transfers zero-shot across five native-/tile-grid VLM series (seven VLMs from six series tested, Figure~\ref{fig:cross_backbone}, Table~\ref{tab:app_cross_backbone}), retaining $95.3$--$100.0\%$ \texttt{Dense-Native} \texttt{OCRBench} across all five tested non-AnyRes VLMs (four families; \texttt{Qwen4} Dense/OCR omitted). \texttt{Qwen4-35B-A3B}~\citep{qwen4_2026} (mixture-of-experts [MoE] with sparse attention [\texttt{QSA}], H200) keeps $100\%$ of \peektok{} tokens past \texttt{QSA} vs.\ $48.3\%$ dense ($1.7\times$ faster); \texttt{GLM-4.1V-9B}~\citep{glm4v2025} beats dense 4K ($102$--$105\%$) and runs 8K where dense OOMs. Lemma~\ref{lem:compiler}(2)'s $s_{\min}$ rescaling is equally decisive off-Qwen, lifting \texttt{OCRBench} $+35.0$\,pp on \texttt{GLM-4.1V-9B} and $+63.5$\,pp on \texttt{Pixtral-12B}~\citep{pixtral2024} ($0.0$\,pp \texttt{V*} drift, App.~\ref{app:vlm_extended}).

Where transfer weakens, connector layout explains why. On tile-position \texttt{InternVL3-8B}~\citep{internvl3_2025}, \texttt{rowband} ordering preserves pixel-unshuffle adjacency at $K{=}256$ ($87$--$94\%$ 4K, $100\%$ \texttt{OCR}), and reserving $256$ Elastic tokens ($K^*{>}256$) for a $448^2$ thumbnail lifts \texttt{DocVQA} from $42.5\%$ to $57.2\%$ zero-shot ($\mathbf{73.8\%}$ with \S\ref{sec:query_adapt}). Conversely, multi-crop AnyRes \texttt{LLaVA-OV-7B}~\citep{llavaov2024} ($55.1\%$ \texttt{V*}, $71.5\%$ \texttt{HR-4K}, $+9.3$\,pp over \texttt{Uniform}) expects fixed crop grids with newline tokens.

\subsection{Box-Free 110-Shot Query Adaptation}
\label{sec:query_adapt}

Bold titles on $10$\,pt pages can pull an open-world scorer onto headers (\S\ref{sec:frozen_primary}). Native-aspect $\tau(N_{\mathrm{eff}}, p_0)$ (App.~\ref{app:crc_routers}) already reaches $85.2\%$ zero-shot on \texttt{DocVQA} ($86.1\%$ with $+110$-QA; $+1.0$\,pp on $N{=}2{,}191$, Table~\ref{tab:frozen_vlm}B), yet tight budgets ($K{=}256$), coarse-root thresholds ($\tau_{\mathrm{root}} := \sqrt{2\ln N_0}$), and cross-VLM connectors need selective zoom. We adapt scoring from $110$ $(x, q, y^*)$ QA pairs ($0$ boxes, ${\sim}35$\,min), freezing \texttt{FPN-Dual}'s $64{\times}64$ pyramid $F_{\mathrm{pyr}}(x)$: occluding coarse tiles uses the VLM as its own spatial teacher (likelihood drops when the queried field is masked), training a zero-init $352$\,KB ($90\mathrm{K}$) query-FiLM residual orthogonal to open-world anchors ($0/2{,}448$ perceptual-hash [\texttt{pHash}] overlap, App.~\ref{app:crc_routers}).

Fixing square $1792^2$ and $\tau_{\mathrm{root}}$ isolates zoom from uniform fallback (zero-shot Elastic \texttt{DocVQA}: $85.2\%{\to}75.8\%$; Tables~\ref{tab:transfer_adapt}, \ref{tab:app_stats}), lifting \texttt{DocVQA} \textbf{$+10.8$--$11.7$\,pp} Elastic and \textbf{$+10.1$\,pp} at $K{=}256$ ($p{<}10^{-6}$), unseen \texttt{InfoVQA} \textbf{$+3.7$--$7.5$\,pp}, and $1\mathrm{k}$-item \texttt{OCRBench} \textbf{$+2.0$\,pp} ($p{=}0.0029$), holding \texttt{ChartQA}~\citep{masry2022chartqa} and \texttt{ScreenSpot-Pro} steady ($<0.9$\,pp; $94.2\%$ GUI recall, \S\ref{sec:failure_audit}). Modulating $F_{\mathrm{pyr}}(x)$ without an image-blind spatial bias preserves 4K accuracy ($p \ge 0.57$) and transfers zero-shot to \texttt{GLM-4.1V-9B} (\textbf{$+15.6$\,pp}) and \texttt{InternVL3-8B} (\textbf{$+13.6$--$16.6$\,pp}).

\begin{table}[t]
  \caption{\textbf{From-scratch 1D--3D scaling} ($3$ seeds, $6$ layers, width $192$, mean$\pm$SD; \texttt{Wave}: Rel-$L_2{\downarrow}$; \texttt{WT}: Whole-Tumor; \texttt{Lung}: $128^3$; shared ${\le}0.05\mathrm{M}$ scorer; \texttt{Conv3DUNet} [$87.5$/$40.1\%$] in App.~\ref{app:nyquist}). Bold: best reduced-$K$; $^a64^3$ $4\mathrm{k}$.}
  \label{tab:trainable_nd}
  \vskip 0.02in
  \centering
  \scriptsize
  \setlength{\tabcolsep}{1.7pt}
  \renewcommand{\arraystretch}{0.74}
  \begin{tabular}{@{}l c c c c@{}}
    \toprule
    Task ($K$) & \peektok{} & Disjoint & Uniform & Dense \\
    \midrule
    1D \texttt{Wave} ($64$) & $0.127{\pm}.015$ & $\mathbf{0.125{\pm}.018}$ & $0.773{\pm}.082$ & $0.067$ \\
    1D \texttt{Wave} ($128$) & $\mathbf{0.087{\pm}.016}$ & $0.094{\pm}.001$ & $0.251{\pm}.091$ & $0.067$ \\
    2D \texttt{Pet} Bnd.\ ($64$) & $\mathbf{19.5{\pm}2.3\%}$ & $0.7{\pm}0.4\%$ & $0.3{\pm}0.3\%$ & $22.0\%$ \\
    2D \texttt{Pet} Bnd.\ ($256$) & $\mathbf{28.1{\pm}0.8\%}$ & $22.9{\pm}3.9\%$ & $6.7{\pm}8.7\%$ & $22.0\%$ \\
    3D \texttt{BraTS} WT ($64$) & $\mathbf{61.3{\pm}2.0\%}$ & $57.1{\pm}3.3\%$ & $48.6{\pm}10.4\%$ & $65.2\%$ \\
    3D \texttt{Lung} ($255$) & $\mathbf{15.1{\pm}4.6\%}$ & $12.7{\pm}2.1\%$ & $4.8{\pm}0.3\%$ & $0.4\%^a$ \\
    3D \texttt{Nod/Ves} ($255$) & $\mathbf{85.5}$/\textbf{87.7\%} & $79.4$/$87.5\%$ & $84.9$/$86.8\%$ & $83.5$/$88.5\%$ \\
    \bottomrule
  \end{tabular}
\end{table}

\subsection{From-Scratch 1D--3D Scaling Probe}
\label{sec:elastic_lora}

Because Lemma~\ref{lem:compiler}'s target capacity scales as $(2^D{-}1)\times$ for $D \ge 2$, we train $6$-layer $192$-dim ViTs from scratch ($3$ seeds, Table~\ref{tab:trainable_nd}, App.~\ref{app:nyquist}), where \textbf{\peektok{} and \texttt{Disjoint} share the same ${\le}0.05\mathrm{M}$ conv scorer and supervision} (local energy or mask edges, $0$ extra labels/RL; $0$-param \texttt{Local-Variance}, App.~\ref{app:nyquist}). \textbf{(1)~1D:} At $b{=}2$, parent retirement reduces to disjoint binary splits ($0.127$ vs.\ $0.125$ at $K{=}64$, $6.1\times$ below \texttt{Uniform}), isolating \texttt{Scale-M-RoPE}'s $-12.6\%$ error cut over \texttt{Point-RoPE}. \textbf{(2)~2D:} At $3\times$ capacity ($K{=}64$), $+1$-token overlays gain $+18.8$\,pp Boundary Dice over \texttt{Disjoint} on \texttt{Oxford-IIIT Pet}~\citep{parkhi2012pet}. \textbf{(3)~3D:} At $7\times$ capacity, overlays beat \texttt{Disjoint} by $+4.2$\,pp on \texttt{MSD}~\citep{antonelli2022msd} \texttt{BraTS} \texttt{WT} ($+12.7$\,pp vs.\ \texttt{Uniform}, $+2.3$\,pp \texttt{MeanDice} from \texttt{Scale-M-RoPE}), triple \texttt{Uniform}'s $128^3$ \texttt{Lung} Dice ($9.7\times$--$11.3\times$ faster than $128^3$ \texttt{Dense}; imbalance stalls $64^3$ \texttt{Dense} at $0.4\%$), and match \texttt{Dense} on \texttt{Nodule}/\texttt{VesselMNIST3D}~\citep{yang2023medmnist} at $16\times$ fewer tokens, while \texttt{Conv3DUNet}s~\citep{cicek2016unet3d} lead small-sample 3D via full-grid skips.

\section{Boundaries, Related Work, and Conclusion}
\label{sec:failure_audit}\label{sec:related_conclusion}

\noindent\textbf{Empirical Operating Boundaries.}
Proposition~\ref{prop:criteria} predicts two frozen-backbone limits (Apps.~\ref{app:diagnostics}, \ref{app:owlv2}).
\textbf{(1)~4K GUI icons:} On \texttt{ScreenSpot-Pro}~\citep{li2025screenspotpro} ($n{=}259$), \texttt{FPN-Dual} misses CAD/IDE icons at $K{=}256$ ($27.0\%$ recall, $26.3\%$ acc.); Elastic ($86.1\%$ recall, $34.8\%$) and $+110$-QA ($94.2\%$, $34.4\%$, $405$\,ms) locate them $5.0\times$ faster yet plateau at \texttt{Dense-1792} ($34.8\%$, $2{,}019$\,ms; \texttt{Dense-2688}: $26.6\%$), hitting the VLM icon ceiling.
\textbf{(2)~Small-ViT break-even ($\rho^*{=}0$):} On $86\mathrm{M}$ \texttt{OWLv2}~\citep{minderer2023owlv2}, \peektok{} keeps $96.7\%$ of dense small-object $\mathrm{AP}_S$ at $4.5\times$ fewer tokens ($3.0\times$ faster ViT), yet scoring/packing ($39.1$\,ms) exceeds the $36.1$\,ms dense ViT ($24.2$\,ms gain;~\eqref{eq:breakeven}).

\noindent\textbf{Post- and Intra-ViT Compression.}
Learned resamplers (\texttt{Perceiver}, \texttt{Q-Former}~\citep{alayrac2022flamingo,li2023blip2}), in-LLM pruners (\texttt{FastV}, \texttt{SparseVLM}, \texttt{PyramidDrop}~\citep{chen2024fastv,zhang2025sparsevlm,xing2025pyramiddrop}), selectors (\texttt{VisionZip}, \texttt{DivPrune}~\citep{yang2024visionzip,divprune2025};~\citet{wen2025rightproblem}), \texttt{MatryoVid}~\citep{han2026matryovid}, and intra-ViT reducers (\texttt{DynamicViT}, \texttt{EViT}, \texttt{ToMe}, \texttt{QuietPrune}~\citep{rao2021dynamicvit,liang2022evit,bolya2023tome,quietprune2026}) run dense ViT layers first, stalling $B{=}32$, OOMing at 8K, and losing multi-turn tiles; \peektok{} summarizes pre-ViT.

\noindent\textbf{Pre-Encoder Search and Adaptive Trees.}
Pre-encoder work spans: (i)~serial glimpse/crop search (\texttt{RAM}, \texttt{CF-ViT}, \texttt{V*}, \texttt{DyFo}~\citep{mnih2014recurrent,chen2023cfvit,wu2024vstar,dyfo2025}), stalling at $B{=}1$; (ii)~blind entropy splitting (\texttt{APT}~\citep{apt2025}); (iii)~fixed-scale grids (\texttt{FlexiViT}, \texttt{NaViT}~\citep{flexivit2023,dehghani2023navit}); and (iv)~disjoint/RL trees (\texttt{Quadformer}, \texttt{AMR-Transformer}, \texttt{QuadTok}, \texttt{SPLIT}~\citep{quadformer2023,amrtransformer2025,quadtok2026,split2026}), needing retraining/RL and breaking caching. Extending tree approximation~\citep{devore1998nonlinear,binev2004adaptive}, \peektok{} unites square overlays, CNR switching, $s_{\min}$ alignment, and \texttt{Scale-M-RoPE}~\citep{su2024roformer,heo2024ropevit,tie2026} across VLMs and 1D--3D.

\noindent\textbf{Conclusion.}
High-resolution perception need not force a choice between dense prefill walls and single-regime shortcuts. Moving allocation before the encoder, and separating \emph{where to look} from \emph{how to spend tokens}, lets one parameter-free nested overlay rule adapt across small crops, sparse 4K--8K scenes, and dense pages on frozen VLMs. Packing mixed-scale square tiles into static batches unlocks batch-32 serving, approximate multi-turn tile reuse, self-taught adaptation from $110$ box-free QA pairs, and 1D--3D Transformer scaling from scratch, while our operating law predicts when external scoring breaks even. Extending pre-encoder nested packing to streaming video and larger scientific volumes is a natural next step. Code, evaluation scripts, and the $0.53\mathrm{M}$ \texttt{FPN-Dual} checkpoint will be released upon publication.\label{end:mainbody}

\clearpage
\section*{Impact Statement}

High-resolution scenes, dense documents, and volumetric medical scans place heavy compute, memory, and energy demands on multimodal Transformers. Allocating tokens across scales before the vision encoder runs, without retraining the underlying model, lowers the compute and energy footprint of high-resolution inference and makes ultra-high-resolution perception practical on consumer-grade, memory-constrained hardware. At the same time, any pre-encoder selection step can overlook faint or unlocalized details that lack coarse visual contrast (such as subtle lesions in medical imaging or dense fine print under tight token budgets), and faster small-target perception in high-resolution imagery carries standard dual-use surveillance risks. In safety-critical clinical, autonomous, or legal settings, deployments should monitor coarse contrast confidence ($\widehat{\mathrm{CNR}}_c$), fall back to full native-resolution dense processing ($K = N_{\max}$) or human review whenever visual contrast is uncertain, and respect the operating boundaries characterized in Section~\ref{sec:failure_audit}.

\section*{AI Disclosure Statement}

Generative AI assistants were used during this project for exploratory prototyping, code refactoring, plotting script preparation, and editorial polishing of manuscript drafts. All mathematical derivations, algorithmic specifications, benchmark evaluations, statistical hypothesis tests, citations, and scientific claims were independently written or audited, executed, and verified by the authors, who take full responsibility for the accuracy and integrity of this work.

\bibliography{references}
\bibliographystyle{icml2027}

\newpage
\appendix
\makeatletter\@addtoreset{table}{section}\@addtoreset{figure}{section}\@addtoreset{proposition}{section}\makeatother
\renewcommand{\thetable}{\thesection\arabic{table}}
\renewcommand{\theHtable}{\thesection\arabic{table}}
\renewcommand{\thefigure}{\thesection\arabic{figure}}
\renewcommand{\theHfigure}{\thesection\arabic{figure}}
\renewcommand{\theproposition}{\thesection\arabic{proposition}}
\renewcommand{\theHproposition}{\thesection\arabic{proposition}}
\onecolumn
\renewcommand{\topfraction}{0.92}
\renewcommand{\bottomfraction}{0.88}
\renewcommand{\textfraction}{0.06}
\renewcommand{\floatpagefraction}{0.82}
\setcounter{topnumber}{4}
\setcounter{bottomnumber}{3}
\setcounter{totalnumber}{6}
\makeatletter\@clubpenalty=10000\clubpenalty=10000\widowpenalty=10000\makeatother
\section{Complete Proofs, \texttt{Scale-M-RoPE} Diagnostics, and GPU Microbenchmarks}
\label{app:proofs}\label{app:rope}

\subsection{Proof of Lemma~\ref{lem:compiler} (Exact Budget, Nested Overlay Cover, and Uniform/Dense Recovery)}

Consider a $D$-dimensional dyadic hierarchy ($b = 2^D$) of depth $L \ge 1$ over canvas $\Omega$ of side $C_a$ ($a \in \{1,\dots,D\}$), with $N_0$ coarse roots in $\mathcal{V}_0$ of isotropic side $s_0$, octave-$\ell$ cells $\mathcal{V}_\ell$ of isotropic side $s_\ell = s_0 2^{-\ell}$ ($|\mathcal{V}_\ell| = N_0 b^\ell$), and $N_{\max} = N_0 b^L$ finest cells in $\mathcal{V}_L$. For each descendant $v \in \mathcal{V}_\ell$ ($\ell \in \{1,\dots,L\}$), let $\bar{S}(v) \in [0, 1]$ denote the mean normalized saliency over $\Omega_v$ computed via $L$ bottom-up $\texttt{avgpool}_b$ passes, and assign priority
\[
p_v^{(\ell)} = \bar{S}(v) - \ell\lambda_b + \eta_{\mathrm{tie}}(v), \qquad \eta_{\mathrm{tie}}(v) \in \Bigl[0,\, \min\!\Bigl(\tfrac{1}{4}\lambda_b,\, \tfrac{1}{2(b-1)}\Bigr)\Bigr)
\]
(implemented deterministically via $\eta_{\mathrm{tie}}(v) = 10^{-4}\min(\lambda_b, 0.05)\cdot\mathrm{idx}(v)/|\mathcal{V}_\ell| < 5\times 10^{-6}$), subject to the zero-parameter \textbf{Source-Nyquist admissibility floor}: any octave $\ell \ge 1$ whose shallower level already satisfies $N_0 b^{\ell - 1} \ge K$ is masked ($p_v^{(\ell)} \leftarrow -\infty$) whenever every axis of its native-pixel footprint falls below one emitted token leaf $p_{\mathrm{leaf}} := m_{\mathrm{merge}}\, p_{\mathrm{ViT}}$,
\[
s_{\mathrm{nat}}(\ell) = \max_{1 \le a \le D} \frac{R_{\mathrm{orig},a}}{C_a}\, s_\ell < p_{\mathrm{leaf}}
\quad\Bigl(\text{reducing to } \max_a R_{\mathrm{orig},a}\frac{s_\ell}{C} < p_{\mathrm{leaf}} \text{ when } C_a \equiv C\Bigr).
\]

\paragraph{Part~(1): Exact Static Budget $K$, $100\%$ Hole-Free $1{:}1$ Cover, Overlap Bounds ($L{+}1$-deep vs.\ $2$-Layer Halo), and $(2^D{-}1)\times$ Sparse Capacity.}
Initialize active cells $\mathcal{A} \leftarrow \mathcal{V}_0$ and excluded set $\mathcal{X} \leftarrow \mathcal{V}_0$ for target budget $N_0 \le K \le N_{\max}$ (if $K = N_0$, returning $\mathcal{V}_0$ immediately satisfies all claims). Every cell $v \in \bigcup_{\ell=0}^L \mathcal{V}_\ell$ has equal side $s_\ell$ across all $D$ axes ($1{:}1$ square/cubic support), and at initialization $\bigsqcup_{r \in \mathcal{V}_0} \Omega_r = \Omega$ covers $100\%$ of the domain without holes.

In each vectorized round $r \in \{1,\dots,T\}$ for a fixed sync-free round schedule $T = \min(4L{+}6,\; \max(4, \lceil\log_2(K - N_0 + 1)\rceil + 3)) = O(L)$ (e.g., $T \le 18$ for $L{=}3$, zero host--GPU synchronization), the refill step selects the $\Delta_r = K - |\mathcal{A}| \ge 0$ highest-priority admissible candidates from $(\bigcup_{\ell=1}^L \mathcal{V}_\ell) \setminus \mathcal{X}$ via one static batched \texttt{topk}, adding them to $\mathcal{A}$ and $\mathcal{X}$. Bottom-up parent eviction then recomputes subtree full-coverage indicators $\mathrm{cov}(v) \in \{0,1\}$ \emph{statelessly} from the current $\mathcal{A}$ (starting from $\mathrm{cov}(w) = \mathbf{1}\{w \in \mathcal{A}\}$ on $\mathcal{V}_L$, cascaded $L$ times across $\ell = L, \dots, 1$) and covered-child counts $c(u) \equiv n_{\mathrm{cov}}(u) = \sum_{w \in \mathcal{C}(u)} \mathrm{cov}(w) \in \{0,\dots,b\}$ for each parent $u \in \mathcal{V}_{\ell-1}$:
\begin{enumerate}
  \item \emph{Sparse $\Delta K = +1$ overlay ($1 \le c(u) \le b - 2$):} $u$ remains active alongside its active descendants; each added $1{:}1$ child increments $|\mathcal{A}|$ by $\Delta K = +1$ while $\Omega_u$ maintains full background coverage over uncovered siblings.
  \item \emph{Zero-cost $(b{-}1)$ sibling swap ($c(u) = b - 1$, $\Delta K = 0$):} When $u \in \mathcal{A}$ and $b - 1$ of its children are covered, \peektok{} \emph{unconditionally} promotes the unique uncovered sibling $w^* \in \mathcal{C}(u)$ into $\mathcal{A} \cap \mathcal{V}_\ell$ and records $w^* \in \mathcal{X}$ (overriding $w^* \in \mathcal{X}$ if $w^*$ was evicted in an earlier round; $+1$ token, preserving $\mathcal{A} \subseteq \mathcal{X}$). It simultaneously evicts $u$ from $\mathcal{A} \cap \mathcal{V}_{\ell-1}$ ($-1$ token, recording $u \in \mathcal{X}$) and sets $\mathrm{cov}(u) = 1$, preserving token count ($\Delta K = 0$) and replacing $\Omega_u$ by $\bigsqcup_{w \in \mathcal{C}(u)} \Omega_w = \Omega_u$.
  \item \emph{Full-cover parent eviction ($c(u) = b$, $\Delta K = -1$):} On rounds $1 \le r < T$, if $u \in \mathcal{A}$ has all $b$ children covered in the current sweep, $\bigcup_{w \in \mathcal{C}(u)} \Omega_w = \Omega_u$ is $100\%$ covered by finer active cells; evicting $u$ frees $1$ redundant token slot while setting $\mathrm{cov}(u) = \mathbf{1}\{u \in \mathcal{A} \lor c(u){=}b\} = 1$ for the remainder of that sweep and recording $u \in \mathcal{X}$.
  \item \emph{Optional $2$-layer halo middle-tile eviction ($\Delta K = -1$):} On rounds $1 \le r < T$, after the bottom-up sweep, any intermediate active cell $v \in \mathcal{A} \cap \mathcal{V}_\ell$ ($1 \le \ell \le L{-}1$) that simultaneously has an active ancestor $a \in \mathcal{A} \cap \mathcal{V}_{0:\ell-1}$ ($\Omega_v \subset \Omega_a$) and an active descendant $z \in \mathcal{A} \cap \mathcal{V}_{\ell+1:L}$ ($\Omega_z \subset \Omega_v$) is evicted from $\mathcal{A}$ and recorded in $\mathcal{X}$. Because $\Omega_v \subset \Omega_a$ remains covered by active $a$, removing $v$ preserves $100\%$ hole-free coverage while freeing $1$ token slot for refill in round $r+1$.
\end{enumerate}
\emph{Interaction of Rules 2--4 at depth $L \ge 3$ and finite termination.} Suppose for $L \ge 3$ that root $r_0 \in \mathcal{V}_0$, child $u_1 \in \mathcal{V}_1$, all $b$ grandchildren $w_{1..b} \in \mathcal{C}(u_1) \subset \mathcal{V}_2$, and great-grandchild $d_1 \in \mathcal{C}(w_b) \subset \mathcal{V}_3$ are active in round $r$. Rule~3 evicts $u_1$, after which Rule~4 evicts $w_b$ between active $r_0$ and $d_1$, leaving $\Omega_{w_b} \setminus \Omega_{d_1}$ covered solely by $r_0$. Because round $r+1$ recomputes $\mathrm{cov}$ statelessly from $\mathcal{A}$, $\mathrm{cov}(w_b) = 0 \implies c(u_1) = b{-}1$ with $u_1 \notin \mathcal{A} \implies \mathrm{cov}(u_1) = 0$, so $r_0$ cannot evict prematurely via Rule~3 and create a hole; if the other $b{-}1$ children of $r_0$ become covered ($c(r_0) = b{-}1$), Rule~2 unconditionally re-promotes $u_1$ into $\mathcal{A}$ while evicting $r_0$ ($\Delta K = 0$), restoring full coverage over $\Omega_{u_1}$. Thus by structural induction from $\ell = L$ down to $0$, $\bigcup_{v \in \mathcal{A}} \Omega_v = \Omega$ ($100\%$ hole-free $1{:}1$ cover) and $1 \le \mathrm{cov}(x) \le L{+}1$ hold after every step. Furthermore, the uncapped update sequence cannot cycle: $|\mathcal{X}| \le |\mathcal{V}_{0:L}| = O(N_{\max})$ is non-decreasing across \texttt{topk} refills (which sample strictly from $\mathcal{V}_{1:L} \setminus \mathcal{X}$), and whenever $|\mathcal{X}|$ is stationary, every Rule~2 re-promotion of an $\mathcal{X}$-cell at octave $\ell$ strictly evicts an active parent at octave $\ell{-}1$, strictly increasing the finite depth potential $\Psi(\mathcal{A}) = \sum_{v \in \mathcal{A}} \ell(v) \le K L$ while Rules~3--4 strictly decrease $|\mathcal{A}|$, guaranteeing convergence to a fixed point with $1 \le \mathrm{cov}(x) \le 2$ in $O(N_{\max})$ rounds. Under any fixed sync-free loop cap $T \ge 1$ ($T = O(L)$ in practice), Shallow-Feasibility keeps all octaves up to the first capacity $\ge K$ unmasked so admissible candidates never underflow $K$, and disabling $\Delta K = -1$ drops (Rules~3--4) on the final pass $r = T$ while retaining $\Delta K = 0$ swaps guarantees $|\mathcal{A}| = K$ identically across all $B$ batch items in static $[B, K, d]$ tensors ($1 \le \mathrm{cov}(x) \le L{+}1$ in the worst case, and $1 \le \mathrm{cov}(x) \le 2$ whenever Rule~4 reaches its fixed point by round $T{-}1$).

\emph{Isolated fine-target capacity and disjoint $c \ge 1$ special case.} Under $(b{-}1)$ eviction, adding an isolated fine $1{:}1$ cell ($1 \le c \le b - 2$) costs $\Delta K = +1$ token ($L$ extra tokens to telescope across $L$ octaves onto a single point target, and $+1$ marginal token per additional isolated fine leaf). Conversely, evicting active parents on the first selected child ($c \ge 1$) recovers a classical \emph{disjoint} $b$-ary tree, where every split must instantiate all $b$ siblings at net cost $\Delta K = b - 1 = 2^D - 1$ ($L(2^D - 1)$ extra tokens per isolated depth-$L$ target). Eliminating the $2^D - 1$ unselected-sibling tax therefore multiplies isolated fine-target capacity by $(2^D - 1)\times$ for $D \ge 2$ ($3\times$ in 2D, $7\times$ in 3D) at fixed budget $K$, while at $D = 1$ ($b = 2 \implies b - 1 = 1$) Rule~2 triggers immediately on the first selected half-interval, reducing to an exact disjoint binary tree ($1\times$ capacity). In the disjoint $c \ge 1$ ablation special case (disjoint-tree partitioner), bottom-up $\texttt{maxpool}_b$ enforces $\tilde{p}_u^{(\ell)} \ge \tilde{p}_v^{(\ell+1)}$ for every parent $u \in \mathcal{V}_\ell$ and child $v \in \mathcal{C}(u)$, so $|\eta_{\mathrm{tie}}(u) - \eta_{\mathrm{tie}}(v)| < \lambda_b/4$ yields
\[
\hat{p}_u^{(\ell)} - \hat{p}_v^{(\ell+1)} = (\tilde{p}_u^{(\ell)} - \tilde{p}_v^{(\ell+1)}) + \lambda_b + (\eta_{\mathrm{tie}}(u) - \eta_{\mathrm{tie}}(v)) > \frac{3}{4}\lambda_b > 0,
\]
ensuring that one batched $\texttt{topk}(M)$ over internal nodes $\bigcup_{\ell=0}^{L-1}\mathcal{V}_\ell$ is strictly downward-closed ($A_v = 1 \implies A_u = 1$) and emits a disjoint cover of size $K_{\mathrm{eff}} = N_0 + (b - 1)M$ in $O(1)$ \texttt{topk} launches (likewise holding in the $\eta_{\mathrm{tie}} \to 0^+$ limit under monotone parent clamping $\min(p_v, p_{\mathrm{parent}}) - \lambda_b$; notably, replacing $\texttt{maxpool}_b$ with raw $\texttt{avgpool}_b$ inside this disjoint-tree ablation breaks downward-closure and drops \texttt{V*Bench} to $48.69\%$, whereas \peektok{}'s nested overlay operates directly on bottom-up $\texttt{avgpool}_b$ without downward-closed \texttt{topk}).

\paragraph{Part~(2): Exact Uniform-Grid Collapse (1D--3D), Sub-Nyquist Auto-Collapse, Dense Recovery, and $s_{\min}$ Phase Parity.}
Suppose either $\hat{S} \equiv c$ with any $\lambda_b > 0$, or $\hat{S} \in [0, 1]^{N_{\max}}$ is arbitrary with $\lambda_b \ge \lambda_{\mathrm{unif}} := b/(b-1)$ for any dimension $D \in \{1, 2, 3\}$ ($b = 2^D \in \{2, 4, 8\}$). For any $u \in \mathcal{V}_\ell$ and $w \in \mathcal{V}_{\ell+1}$ ($\ell \ge 1$), $\bar{S}(u) - \bar{S}(w) \ge -1$ (or $0$ when $\hat{S} \equiv c$) and $|\eta_{\mathrm{tie}}(u) - \eta_{\mathrm{tie}}(w)| < \min(\frac{1}{4}\lambda_b, \frac{1}{2(b-1)})$ give
\[
p_u^{(\ell)} - p_w^{(\ell+1)} = \bigl(\bar{S}(u) - \bar{S}(w)\bigr) + \lambda_b + \bigl(\eta_{\mathrm{tie}}(u) - \eta_{\mathrm{tie}}(w)\bigr) > -1 + \frac{b}{b - 1} - \frac{1}{2(b - 1)} = \frac{1}{2(b - 1)} > 0
\]
(and $> \frac{3}{4}\lambda_b > 0$ when $\hat{S} \equiv c$). Hence \emph{every} octave-$\ell$ node globally outranks \emph{every} octave-$(\ell{+}1)$ node across 1D, 2D, and 3D.

\emph{Uniform grid collapse ($\lambda_b \ge \lambda_{\mathrm{unif}}$).} In the even-refinement fast-path (Algorithm~\ref{alg:compiler} line~4), averaging child priorities over each internal node $u \in \bigcup_{\ell=0}^{L-1}\mathcal{V}_\ell$ preserves strict breadth-first octave dominance $\mathcal{V}_0 > \mathcal{V}_1 > \dots > \mathcal{V}_{L-1}$. Selecting the top $M = \lfloor (K - N_0)/(b - 1) \rfloor$ internal nodes across levels $0 \dots L{-}1$ is therefore strictly downward-closed for any multi-octave budget $K \in [N_0, N_{\max}]$. It produces a disjoint cover with $\mathrm{cov}(x) \equiv 1$ when $(K - N_0) \bmod (b - 1) = 0$ (plus at most $b - 2$ remainder overlay leaves otherwise) and collapses identically to the \emph{exact disjoint uniform grid} $\mathcal{A} = \mathcal{V}_m$ whenever $K = N_0 b^m$ ($m \in \{0, \dots, L\}$ with octave $m$ Nyquist-admissible). Equivalently, iterative refill-and-evict populates $\mathcal{V}_1, \dots, \mathcal{V}_m$ in strict breadth-first order and converges within $2m \le T$ rounds to $\mathcal{A} = \mathcal{V}_m$.

\emph{Sub-Nyquist auto-collapse and dense recovery.} On sub-Nyquist crops where $s_{\mathrm{nat}}(2) < p_{\mathrm{leaf}}$ at budget $K = N_0 b$ (e.g., $K = 256 = 64 \times 4$ on small crops), Source-Nyquist masks all octaves $\ell \ge 2$, leaving exactly $|\mathcal{V}_1| = N_0 b = K$ admissible descendants. Refilling selects all of $\mathcal{V}_1$ and evicts $\mathcal{V}_0$, automatically collapsing to the exact disjoint uniform grid $\mathcal{V}_1$ for \emph{any} $\lambda_b > 0$. Similarly, at $K = N_{\max} = N_0 b^L$ (when all $L$ octaves are admissible), selecting all $N_{\max}$ finest cells in $\mathcal{V}_L$ covers $c = b$ children of every coarse node in $\bigcup_{\ell=0}^{L-1}\mathcal{V}_\ell$, evicting all coarse octaves and recovering the exact dense grid $\mathcal{A} = \mathcal{V}_L$ for any $\lambda_b > 0$.

\emph{Rotary phase parity under $s_{\min}$ normalization and $m_{\mathrm{merge}}{>}1$ sub-patch offsets.} On any uniform grid $\mathcal{V}_m$, constant leaf extent $E_k \equiv s_m$ gives $s_{\min} = \min_k E_k = s_m$ and excess extent $\tilde{E}_k = 0$, so \texttt{Scale-M-RoPE} damping reduces to $\gamma_j \equiv 1$. Dividing spatial coordinates by $s_{\min}$ maps merged-token centroids onto consecutive unit integers. On encoders with an $m_{\mathrm{merge}} \times m_{\mathrm{merge}}$ spatial patch merger, each tile $(c_k, E_k)$ expands into $m_{\mathrm{merge}}^2$ pre-merger ViT sub-patches centered at $c_{k,\alpha} = c_k + \delta_\alpha E_k$ for $\delta_\alpha \in \bigl(\{\tfrac{2r + 1 - m_{\mathrm{merge}}}{2 m_{\mathrm{merge}}}\}_{r=0}^{m_{\mathrm{merge}}-1}\bigr)^2$ ($\delta_\alpha \in \{-\tfrac{1}{4}, +\tfrac{1}{4}\}^2$ at $m_{\mathrm{merge}} = 2$ on \texttt{Qwen2.5-VL}) and divided by fine sub-patch stride $s_{\min}/m_{\mathrm{merge}}$, yielding $\tilde{c}_{k,\alpha} = m_{\mathrm{merge}}(c_k + \delta_\alpha E_k)/s_{\min}$. Because each sub-patch width $E_k/m_{\mathrm{merge}}$ spans $(E_k/m_{\mathrm{merge}})/(s_{\min}/m_{\mathrm{merge}}) = E_k/s_{\min}$ fine sub-patch steps, all sub-patches share excess extent $\tilde{E}_k = \max(E_k/s_{\min} - 1, 0)$; at $E_k \equiv s_m$ this places all pre-merger patches on consecutive unit-integer steps, restoring exact native dense rotary phases.\hfill$\square$

\noindent\textbf{Empirical Fixed-Point Verification ($N{=}1{,}591$).}
Across $1{,}591$ real images ($800$ \texttt{HR-4K} plus $791$ 4-VQA), Algorithm~\ref{alg:compiler} reaches an exact fixed point ($\Delta_r{=}0$) with global $\mathrm{cov}(x) \le 2$ on $\mathbf{100.0\%}$ of $L{=}3$ runs at $K \in \{256, 512, 768\}$ and $L{=}4$ runs at $K{=}256$ ($99.75\%$ at $L{=}4, K{=}512$) in $4.2$--$5.3$ mean rounds ($\mathrm{p99} \le 9$ vs.\ schedule cap $T{=}18$).

\subsection{Proposition~\ref{prop:rope}, Proof, and \texttt{Scale-M-RoPE} / Patch-Stem Diagnostics}

\begin{proposition}[Non-Negative Damping and Subspace $\ell_2$ Norm Conservation]
\label{prop:rope}
Consider rotary head subspace $\mathbf{q}, \mathbf{k} \in \mathbb{R}^{d_{\mathrm{rot}}}$ ($d_{\mathrm{rot}} = 2d_{\mathrm{pairs}} \le d_{\mathrm{head}}$, leaving the $d_{\mathrm{head}} - d_{\mathrm{rot}}$ unrotated channels untouched on partial-RoPE models such as \texttt{Qwen4} with $25\%$ rotary channels), inverse frequencies $\theta_j$ on spatial axes $a(j)$, and excess extent $\tilde{E}_{a(j)} := \max(E_{a(j)}/s_{\min} - 1, 0)$. Define tent damping $\gamma_j^{\mathrm{tent}} = \operatorname{sinc}^2(\tfrac{1}{4}\theta_j \tilde{E}_{a(j)}) \in [0, 1]$ as in~\eqref{eq:damping_kernels} (or variance-matched Gaussian damping $\gamma_j^{\mathrm{gauss}} = \exp(-\tfrac{1}{24}(\theta_j \tilde{E}_{a(j)})^2) \in (0, 1]$, matching a uniform box's second moment $\tilde{E}^2/12$ vs.\ the tent's $\tilde{E}^2/24$), damped rotary vector $\mathbf{r}$ with $j$-th 2D pair $\mathbf{r}_j := \gamma_j (R_{\theta_j \tilde{c}}\mathbf{q})_j$, and subspace $\ell_2$ norm conservation~\eqref{eq:damping_kernels} $\tilde{\mathbf{q}} = \Pi_{L_2}(\mathbf{r}; \mathbf{q}) := \frac{\|\mathbf{q}\|_2}{\max(\|\mathbf{r}\|_2, \epsilon_0)}\,\mathbf{r}$ ($\epsilon_0 > 0$):
\textbf{(1)} $\gamma_j^{\mathrm{tent}}, \gamma_j^{\mathrm{gauss}} \ge 0$ globally, eliminating \texttt{Box-sinc} sign inversions~\citep{tie2026}, and $\Pi_{L_2}$ guarantees $\|\tilde{\mathbf{q}}\|_2 = \|\mathbf{q}\|_2$ and $\|\tilde{\mathbf{k}}\|_2 = \|\mathbf{k}\|_2$ whenever $\|\mathbf{r}\|_2 \ge \epsilon_0$ across arbitrary extent ratios while maintaining exact identity over unrotated channels and at $\tilde{E}{=}0$.
\textbf{(2)} For independent $\mathcal{N}(0, 1)$ $\mathbf{q}, \mathbf{k} \in \mathbb{R}^{2d_{\mathrm{pairs}}}$ with $\sum_j \gamma_j^2 > 0$ and concentration factor $\mathcal{V}(\gamma) := d_{\mathrm{pairs}} (\sum_j \gamma_j^4) / (\sum_j \gamma_j^2)^2 \in [1, d_{\mathrm{pairs}}]$, in the $\epsilon_0 \to 0^+$ limit fine--coarse logit variance matches undamped RoPE \emph{exactly} ($\mathrm{Var}(\mathbf{q}^\top \tilde{\mathbf{k}}) / \mathrm{Var}(\mathbf{q}^\top \mathbf{k}) = 1$). At fixed extent ratio $\tilde{E}$ (bounded $\max_j \gamma_j^2 / \bar{\gamma}^2$), equal-scale coarse--coarse variance ($\gamma^{(q)}{=}\gamma^{(k)}{=}\gamma$) scales as $\mathrm{Var}(\tilde{\mathbf{q}}^\top \tilde{\mathbf{k}})/\mathrm{Var}(\mathbf{q}^\top \mathbf{k}) = \mathcal{V}(\gamma)(1 + O(\mathcal{V}(\gamma)/d_{\mathrm{pairs}}))$, and uniformly over $\gamma \in [0, 1]^{d_{\mathrm{pairs}}}$ with remainder $O(\sqrt{\mathcal{V}(\gamma)/d_{\mathrm{pairs}}})$ (for unequal coarse scales, $\mathcal{V}(\gamma)$ generalizes to $d_{\mathrm{pairs}}\sum_j (\gamma_j^{(q)}\gamma_j^{(k)})^2 / ((\sum_j (\gamma_j^{(q)})^2)(\sum_j (\gamma_j^{(k)})^2))$).
\end{proposition}

\emph{Proof.} Convolving a uniform kernel on $[-\tilde{E}_{a(j)}/4, \tilde{E}_{a(j)}/4]$ with itself yields the symmetric triangular tent density on $[-\tilde{E}_{a(j)}/2, \tilde{E}_{a(j)}/2]$, whose Fourier transform (using unnormalized $\operatorname{sinc}(x) := \sin(x)/x$) is $\gamma_j^{\mathrm{tent}} = \operatorname{sinc}^2(\theta_j \tilde{E}_{a(j)}/4) \in [0, 1]$, strictly non-negative for all $\theta_j, \tilde{E}_{a(j)}$; similarly $\gamma_j^{\mathrm{gauss}} > 0$. Applying $\Pi_{L_2}$ across $d_{\mathrm{rot}}$ when $\|\mathbf{r}\|_2 \ge \epsilon_0$ immediately yields $\|\tilde{\mathbf{q}}\|_2 = \|\mathbf{q}\|_2$ and $\|\tilde{\mathbf{k}}\|_2 = \|\mathbf{k}\|_2$. For independent $\mathcal{N}(0, 1)$ vectors $\mathbf{q}, \mathbf{k} \in \mathbb{R}^{2d_{\mathrm{pairs}}}$, rotation invariance and independence of $\mathbf{q}$ from $\tilde{\mathbf{k}}$ give $\mathbb{E}[\mathbf{q}^\top\tilde{\mathbf{k}}] = 0$, so conditioning on $\tilde{\mathbf{k}}$ in the fine--coarse case ($\tilde{\mathbf{q}} = \mathbf{q}$ undamped) yields $\mathrm{Var}(\mathbf{q}^\top\tilde{\mathbf{k}}) = \mathbb{E}[(\mathbf{q}^\top\tilde{\mathbf{k}})^2] = \mathbb{E}[\mathbf{q}^\top \tilde{\mathbf{k}}\tilde{\mathbf{k}}^\top \mathbf{q}] = \mathbb{E}[\|\tilde{\mathbf{k}}\|_2^2] = \mathbb{E}[\|\mathbf{k}\|_2^2] = \mathrm{Var}(\mathbf{q}^\top\mathbf{k})$ with exact ratio~$1$. For the coarse--coarse case, setting $S_{2k} = \sum_j \gamma_j^{2k}$ and expanding around $\mathbb{E}[\|\mathbf{r}_q\|_2^2] = 2S_2$ (including $\mathrm{Var}(\|\mathbf{r}_q\|_2^2/(2S_2)) = \mathcal{V}(\gamma)/d_{\mathrm{pairs}}$ and numerator--denominator covariance $-S_6/(S_2 S_4)$, where $S_6/(S_2 S_4) \le \max_j \gamma_j^2/S_2 \le \sqrt{\mathcal{V}(\gamma)/d_{\mathrm{pairs}}}$ and $= O(\mathcal{V}(\gamma)/d_{\mathrm{pairs}})$ at fixed $\tilde{E}$) gives the stated coarse--coarse expansion with $1 \le \mathcal{V}(\gamma) \le d_{\mathrm{pairs}}$ by Cauchy--Schwarz.\hfill$\square$

\begin{figure}[!htbp]
  \centering
  \includegraphics[width=0.46\textwidth]{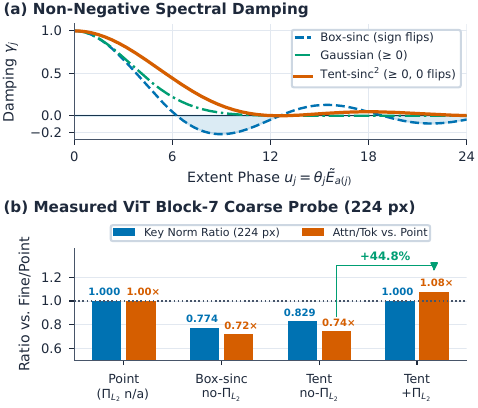}
  \caption{\texttt{Scale-M-RoPE} $+\Pi_{L_2}$ prevents phase flips and coarse key-norm collapse: \textbf{(a)} \texttt{Tent-sinc}$^2$ eliminates \texttt{Box-sinc} sign inversions; \textbf{(b)} $\Pi_{L_2}$ restores exact $1.00\times$ ViT Block-7 key norms and $+44.8\%$ coarse attention on frozen \texttt{Qwen2.5-VL-7B}.}
  \label{fig:app_scale_mrope}
\end{figure}

\noindent\textbf{Internal Key-Norm Audit and Why $2{:}1$ $k$-d Leaves Stretch Frozen Square Patch Stems.}
Probing ViT Block-7 and LLM Layer-0 inside frozen \texttt{Qwen2.5-VL-7B} (Figure~\ref{fig:app_scale_mrope}, Table~\ref{tab:app_alg1}, $n{=}100$) clarifies how damping and norm conservation interact. Without $\Pi_{L_2}$, \texttt{Box-sinc} and \texttt{Tent} shrink $224$\,px coarse key norms to $0.774\times$ and $0.829\times$, cutting coarse attention mass by $25.7\%$. Restoring $\Pi_{L_2}$ returns coarse key norms to $1.0000\times$ ($+44.8\%$ coarse attention) while removing \texttt{Point-RoPE}'s $2.2\times$ LLM Layer-0 coarse attention-sink bias. Independently, omitting $s_{\min}$ stride rescaling in even refinement ($\lambda_b{=}4/3$) collapses \texttt{OCRBench} ($n{=}100$) from $95.0\%$ to $41.0\%$ ($p{=}1.1{\times}10^{-16}$).

Table~\ref{tab:app_ar2_stretch} shows why binary $k$-d trees, which add one token per split via alternating $2{:}1$ rectangular cuts, degrade frozen square-pretrained patch stems without stem retraining. Resampling image patches at $2{:}1$ or $4{:}1$ aspect ratios before a square-pretrained \texttt{DINOv2-S/14}~\citep{oquab2024dinov2} stem drops feature cosine similarity from $1.000$ to $0.818$ and $0.597$. On a $1{:}1$-pretrained ViT probe, $1{:}2$ rectangular leaves drop accuracy from $100.0\%$ to $45.6\%$ with $0.0$\,pp recovery from aspect-adjusted RoPE, whereas splitting into square $1{:}1$ sub-tiles restores $100.0\%$.

\begin{table}[!htbp]
  \centering
  \caption{ViT Block-7 and LLM Layer-0 internal key-norm and attention-mass probe on frozen \texttt{Qwen2.5-VL-7B} ($n{=}100$, $224$\,px coarse tokens).}
  \label{tab:app_alg1}
  \vskip 0.04in
  \scriptsize
  \setlength{\tabcolsep}{3.5pt}
  \begin{tabular}{@{}l c c c@{}}
    \toprule
    RoPE Internal Probe Arm ($n{=}100$, $224$\,px tokens) & ViT Block-7 Key Norm & ViT Block-7 Attn / Tok & LLM Layer-0 Attn / Tok \\
    \midrule
    \texttt{Point-RoPE} & $1.0000\times$ & $0.003160$ & $6.9{\times}10^{-5}$ ($2.2\times$ sink bias) \\
    \texttt{Box-sinc} (no $\Pi_{L_2}$) & $0.7740\times$ & $0.002278$ ($-27.9\%$) & $3.6{\times}10^{-5}$ ($-47.8\%$) \\
    \texttt{Tent-sinc}$^2$ (no $\Pi_{L_2}$) & $0.8292\times$ & $0.002347$ ($-25.7\%$) & $4.5{\times}10^{-5}$ ($-34.8\%$) \\
    \textbf{\texttt{Tent-sinc}$^2$ ($+\Pi_{L_2}$, \texttt{Scale-M-RoPE})} & $\mathbf{1.0000\times}$ & $\mathbf{0.003399}$ ($\mathbf{+44.8\%}$ vs.\ no-$\Pi_{L_2}$) & $\mathbf{3.7{\times}10^{-5}}$ (equalized w/ $28$\,px) \\
    \bottomrule
  \end{tabular}
\end{table}

\begin{table}[!htbp]
  \centering
  \caption{Frozen \texttt{Conv2d} patch-stem vs.\ anisotropic \texttt{Scale-M-RoPE} causal probe showing how $2{:}1$ $k$-d leaves degrade square-pretrained patch stems while $1{:}1$ tokens preserve stem representations.}
  \label{tab:app_ar2_stretch}
  \vskip 0.04in
  \scriptsize
  \setlength{\tabcolsep}{4.0pt}
  \begin{tabular}{@{}l c c c c@{}}
    \toprule
    \textbf{A.\ Frozen \texttt{DINOv2-S/14} Cosine Sim.} & $1{:}1$ Native & $2{:}1$ Horiz.\ Squash & $1{:}2$ Vert.\ Squash & $4{:}1$ Horiz.\ Squash \\
    \midrule
    Natural Scenes (\texttt{V*Bench}, $n{=}100$) & $\mathbf{1.0000}$ & $0.8183$ & $0.8601$ & $0.5974$ \\
    Document Text (\texttt{DocVQA}, $n{=}100$) & $\mathbf{1.0000}$ & $0.9186$ & $0.8793$ & $0.8126$ \\
    \midrule
    \textbf{B.\ $1{:}1$-Pretrained ViT Causal Probe} & Native $1{:}1$ ($8{\times}8$) & Squashed $1{:}2$ (\texttt{Point}) & Squashed $1{:}2$ (\texttt{Aniso-RoPE}) & \textbf{$1{:}1$ Sub-Tile Split ($2{\times}8^2$)} \\
    \midrule
    Classification Accuracy (\%) & $\mathbf{100.00\%}$ & $45.63\%$ & $45.63\%$ ($\mathbf{+0.00\,\mathrm{pp}}$) & $\mathbf{100.00\%}$ ($\mathbf{+54.37\,\mathrm{pp}}$) \\
    \bottomrule
  \end{tabular}
\end{table}

\noindent\textbf{Coarse-Parent vs.\ Fine-Leaf LLM Attention De-Duplication.}
To verify why keeping a coarse parent active simultaneously with its overlaid $28$\,px child leaves causes zero hallucination or count inflation, we measure last-prompt-token visual attention mass across all $28$ \texttt{Qwen2.5-VL-7B} layers under \texttt{Scale-M-RoPE} ($K{=}256$). Across \texttt{PixMo-Count} ($n{=}100$ dense scenes), \texttt{V*Bench} ($n{=}191$), and balanced \texttt{POPE} ($n{=}200$), fine $28$\,px leaves capture $67.20\%$, $67.36\%$, and $70.93\%$ of visual attention mass, whereas overlapped coarse parents carry only $13.98\%$, $9.09\%$, and $8.55\%$ as global frame context (trimmed from $17.02\%$, $14.02\%$, and $13.67\%$ under unpruned $4$-deep stacking by the $2$-layer halo; $45.66\%$ leaf vs.\ $12.76\%$ overlapped-parent mass at sub-budget $K{=}128$ \texttt{POPE}).

\noindent\textbf{Multi-Turn ViT Tree-Node Splicing Across Windowed and Pure Global Backbones.}
Encoding only the $15.9\%$ (Turn~2) and $23.5\%$ (Turn~3) newly zoomed leaves in isolation omits cross-tile interaction with cached context inside ViT global self-attention layers. Across $n{=}60$ three-turn \texttt{HR-4K FCP} dialogues, $(c_k, E_k, s_{\min})$-keyed tree-node ViT caching incurs $0.00$\,pp Turn-3 VQA degradation across both windowed and $24/24$-layer pure-global ViTs while pinning $8\times$--$16\times$ less visual KV memory per session than dense KV reuse. Specifically, \texttt{Qwen2.5-VL-7B} ($28$ windowed $+$ $4$ global) reaches $40.0\%\to 66.7\%\to 65.0\%$ vs.\ $40.0\%\to 60.0\%\to 65.0\%$ full re-encoding ($161.2$/$141.9$\,ms Turn~2/3); pure-global $2\mathrm{D}$-RoPE \texttt{GLM-4.1V-9B} matches $20.0\%\to 40.0\%\to 68.3\%$ item-for-item ($0/60$ Turn~2/3 disagreements, $191.9$/$175.1$ vs.\ $226.8$/$223.9$\,ms, $0.957$/$0.975$ full-pack cosine); and pure-global tile-position \texttt{InternVL3-8B} reaches $40.0\%\to 53.3\%\to 71.7\%$ vs.\ $40.0\%\to 46.7\%\to 71.7\%$ ($0/60$ Turn~3 disagreements, $150.0$/$143.1$ vs.\ $158.4$/$155.8$\,ms, $0.970$/$0.971$ full-pack cosine). Isolating feature fidelity strictly on newly spliced leaves vs.\ cached tiles (Turns~2$\to$3) shows why global ViTs tolerate isolated sub-pack encoding even better than chunk-windowed ViTs: on $28$-windowed \texttt{Qwen2.5-VL} (whose $8$-leaf Morton window boundaries shift on small sub-packs), new-leaf cosine is $0.526{\to}0.738$ (reused: $0.798{\to}0.916$; full-pack: $0.852{\to}0.926$), whereas a weight-matched $32/32$-global counterfactual raises new-leaf cosine to $0.576{\to}0.767$ (reused: $0.926{\to}0.964$; full-pack: $0.951{\to}0.960$; $0.442{\to}0.673$ new-leaf and $0.930{\to}0.936$ full-pack on $27/27$-global \texttt{SigLIP2-SO400M}). Whichever majority subset dominates a turn stays at $0.95$--$0.98$ cosine while Turn~1's retained coarse parents supply global context inside the LLM. Finally, when Turn~1 uses an even $56$\,px grid ($s_{\min}{=}56$) and Turn~2 zooms to $28$\,px ($s_{\min}{=}28$), naive $s_{\min}$-unaware reuse drops shared-$56$\,px cosine to $0.9135$ ($0.9327$ under fixed-$28$\,px ViT coordinates), whereas keying the cache by $(c_k, E_k, s_{\min})$ refreshes coarse tiles at most once upon $s_{\min}$ refinement and maintains $1.0000$ scale-matched parity thereafter.

\subsection{Proof of Proposition~\ref{prop:criteria} (Analytical Operating Law)}

\paragraph{Part~(1): Coverage Condition.}
Let $N_0$ be the number of coarse macro-cells, partitioned into $N_+ \ge 1$ target-overlapping macro-cells $\mathcal{I}_+$ (volume fraction $\rho_{\mathrm{fine}} = N_+/N_0 \in (0, 1)$) with i.i.d.\ coarse scores $Z_i^+ \sim P_+$ and $N_- = N_0 - N_+ = (1{-}\rho_{\mathrm{fine}})N_0$ background macro-cells $\mathcal{I}_-$ with i.i.d.\ coarse scores $Z_j^- \sim P_-$.

\emph{(a) Zero-contrast ceiling ($D_{\mathrm{TV}}(P_+, P_-) = 0$).}
When $D_{\mathrm{TV}}(P_+, P_-) = 0$, $P_+ = P_-$, so $(Z_1, \dots, Z_{N_0})$ is exchangeable across target and background cells. Any index-symmetric coarse scorer selecting $K_0 \le \rho N_0$ cells (breaking ties uniformly at random) assigns marginal probability $\mathbb{P}(v \text{ selected}) = K_0 / N_0 \le \rho$ to every $v \in \mathcal{I}_+ \cup \mathcal{I}_-$. By linearity of expectation, $\mathbb{E}[\mathrm{Recall}] = \frac{1}{N_+} \sum_{i \in \mathcal{I}_+} \mathbb{P}(i \text{ selected}) = K_0 / N_0 \le \rho$.

\emph{(b) Gaussian asymptote and finite-sample two-term bound.}
Assume $\rho \in (\rho_{\mathrm{fine}}, 1)$ with $\rho_{\mathrm{bg}} = (\rho - \rho_{\mathrm{fine}})/(1 - \rho_{\mathrm{fine}}) \in (0, 1)$. Fix any target macro-cell $i^+ \in \mathcal{I}_+$. For $i^+$ to be missed among the top $K_0 = \lceil \rho N_0 \rceil$ macro-cells, at least $K_0$ other cells must satisfy $Z_v \ge Z_{i^+}$. Since at most $N_+ - 1$ other cells lie in $\mathcal{I}_+$, at least $K_0 - (N_+ - 1) > \rho N_0 - N_+ = \rho_{\mathrm{bg}} N_-$ background cells $j^- \in \mathcal{I}_-$ must satisfy $Z_{j^-} \ge Z_{i^+}$.

In the asymptotic Gaussian regime ($P_\pm = \mathcal{N}(\mu_\pm, \sigma_c^2)$), let $\hat{q}_{1-\rho_{\mathrm{bg}}}^-$ be the empirical $(1 - \rho_{\mathrm{bg}})$-quantile of $\{Z_j^-\}_{j \in \mathcal{I}_-}$. By Glivenko--Cantelli convergence, $\hat{q}_{1-\rho_{\mathrm{bg}}}^- \xrightarrow{p} t_\infty := \mu_- + \sigma_c \Phi^{-1}(1 - \rho_{\mathrm{bg}})$ as $N_0 \to \infty$ at fixed $(\rho_{\mathrm{fine}}, \rho)$. Because missing $i^+$ requires $Z_{i^+} \le \hat{q}_{1-\rho_{\mathrm{bg}}}^-$, taking $N_0 \to \infty$ gives $\limsup_{N_0 \to \infty} \mathbb{P}(\text{miss } i^+) \le \mathbb{P}(Z_{i^+} \le t_\infty) = \Phi(\Phi^{-1}(1 - \rho_{\mathrm{bg}}) - \cnrc)$, proving the asymptotic Gaussian miss bound~\eqref{eq:cnr_gauss} of Proposition~\ref{prop:criteria}(1).

At finite $N_-$, for any scalar threshold $t \in \mathbb{R}$, the pigeonhole requirement implies
\[
\{\text{miss } i^+\} \;\subseteq\; \{Z_{i^+} \le t\} \;\cup\; \left\{\sum_{j \in \mathcal{I}_-} \mathbf{1}\{Z_j^- \ge t\} \ge \rho_{\mathrm{bg}} N_-\right\}.
\]
Choosing $t := \mu_- + \sigma_c\bigl(\Phi^{-1}(1 - \rho_{\mathrm{bg}}) + \varepsilon\bigr)$ for $\varepsilon > 0$ yields $\mu_+ - t = \sigma_c[\cnrc - (\Phi^{-1}(1 - \rho_{\mathrm{bg}}) + \varepsilon)]$. Since $Z_{i^+} - \mu_+$ is $\sigma_c$-sub-Gaussian, the Chernoff bound gives $\mathbb{P}(Z_{i^+} \le t) \le \exp(-\frac{1}{2}[\cnrc - (\Phi^{-1}(1 - \rho_{\mathrm{bg}}) + \varepsilon)]_+^2)$. For independent $\mathcal{N}(\mu_-, \sigma_c^2)$ background scores, each $\mathbf{1}\{Z_j^- \ge t\}$ is Bernoulli with mean $p_t = 1 - \Phi(\Phi^{-1}(1 - \rho_{\mathrm{bg}}) + \varepsilon) = \rho_{\mathrm{bg}} - \delta(\varepsilon)$, where $\delta(\varepsilon) = \Phi(\Phi^{-1}(1-\rho_{\mathrm{bg}}) + \varepsilon) - (1-\rho_{\mathrm{bg}}) > 0$. Applying Hoeffding's inequality over $N_-$ cells and a union bound yields the finite-sample two-term bound:
\begin{equation}
\label{eq:cnr_law}
\mathbb{P}(\mathrm{miss}) \le \exp\!\bigl(-2 N_- \delta(\varepsilon)^2\bigr) + \exp\!\Bigl(-\tfrac{1}{2}\bigl[\cnrc - \bigl(\Phi^{-1}(1{-}\rho_{\mathrm{bg}}) + \varepsilon\bigr)\bigr]_+^2\Bigr).
\end{equation}
Under spatial correlation, ergodic quantile convergence preserves the asymptotic Gaussian miss bound, while substituting the lag-$1$ AR(1) effective cell count $N_{\mathrm{eff}} \le N_-$ for $N_-$ in~\eqref{eq:cnr_law} provides a finite-sample effective-sample-size approximation.

\paragraph{Part~(2): Break-Even Condition.}
Adaptive execution time is $t_{\mathrm{adapt}}(\rho) = (t_{\mathrm{score}} + t_{\mathrm{fixed}}) + \kappa_{\mathrm{hw}}\,t_{\mathrm{dense}}(\alpha_{\mathrm{lin}}\rho + \omega\rho^2)$ with $\alpha_{\mathrm{lin}} + \omega = 1$. Requiring $t_{\mathrm{adapt}}(\rho) < t_{\mathrm{dense}}$ yields the break-even inequality of Proposition~\ref{prop:criteria}(2). If $t_{\mathrm{score}} + t_{\mathrm{fixed}} \ge t_{\mathrm{dense}}$, the inequality fails for all $\rho \ge 0$ ($\rho^* = 0$). Otherwise, setting $\Delta_{\mathrm{net}} := \bigl(t_{\mathrm{dense}} - (t_{\mathrm{score}} + t_{\mathrm{fixed}})\bigr)/(\kappa_{\mathrm{hw}} t_{\mathrm{dense}}) > 0$ gives $\omega\rho^2 + \alpha_{\mathrm{lin}}\rho - \Delta_{\mathrm{net}} < 0$; solving its unique positive root (reducing to $\min(1, \Delta_{\mathrm{net}}/\alpha_{\mathrm{lin}})$ when $\omega = 0$) and clamping to $[0, 1]$ yields
\begin{equation}
\label{eq:rho_star}
\rho^* = \min\!\left(1,\; \frac{-\alpha_{\mathrm{lin}} + \sqrt{\alpha_{\mathrm{lin}}^2 + 4\omega\Delta_{\mathrm{net}}}}{2\omega}\right),
\end{equation}
completing the proof of~\eqref{eq:rho_star} for Proposition~\ref{prop:criteria}(2). Moreover, under the two-component mixture $S \sim \rho_{\mathrm{fine}}P_+ + (1{-}\rho_{\mathrm{fine}})P_-$ with $\mu_S = \mu_- + \rho_{\mathrm{fine}}(\mu_+{-}\mu_-)$ and pooled variance $\sigma_S^2 = \sigma_c^2 + \rho_{\mathrm{fine}}(1{-}\rho_{\mathrm{fine}})(\mu_+{-}\mu_-)^2 = \sigma_c^2[1 + \rho_{\mathrm{fine}}(1{-}\rho_{\mathrm{fine}})\cnrc^2]$, the normalized target mean satisfies
\[
\frac{\mu_+ - \mu_S}{\sigma_S} = \frac{(1 - \rho_{\mathrm{fine}})\,\cnrc}{\sqrt{1 + \rho_{\mathrm{fine}}(1 - \rho_{\mathrm{fine}})\,\cnrc^2}} \;\xrightarrow{\cnrc \to \infty}\; \sqrt{\frac{1 - \rho_{\mathrm{fine}}}{\rho_{\mathrm{fine}}}},
\]
so for homoscedastic equal-mean targets ($(\max S - \mu_+)/\sigma_S = O_p(\sqrt{\ln N_{\mathrm{eff}}}/\cnrc) \to 0$), comparing $\widehat{\mathrm{CNR}}_c$ against $\tau$ in~\eqref{eq:noise_switch} enforces an implicit target-sparsity ceiling $\rho_{\mathrm{fine}} < (1 + \tau^2)^{-1}$ in the high-contrast limit.\hfill$\square$

\subsection{Dyadic Elastic Support Estimator and GPU Implementation}
\noindent\textbf{Elastic Support Estimator and Fixed-Fraction Native Budgets.}
For unlabeled single-query streams (\textbf{\peektok{} (Elastic)}, \S\ref{sec:criteria}), because $r_1$, $\widehat{\mathrm{CNR}}_c$, and $z$-standardized thresholds are positively affine-invariant, they evaluate identically on raw $S_{\mathrm{nat}}$ or min-max normalized $\hat{S}_{\mathrm{nat}} \in [0, 1]^{|G_{\mathrm{nat}}|}$ (upsampled to $\hat{S} \in [0, 1]^{N_{\max}}$). We compute above-noise scores $S_+ = \max(\hat{S} - \mu_S - \sqrt{\ln N_0}\,\sigma_S,\, 0)$, estimate the active spatial support fraction via the inverse participation ratio $\rho_{\mathrm{eff}} = \|S_+\|_1^2 / (N_{\max}\|S_+\|_2^2)$ (falling back to $1$ when $\|S_+\|_2 = 0$, where $\widehat{\mathrm{CNR}}_c \le \tau$ already selects $N_{\max}$), and cap requested tokens by native sensor resolution $K_{\mathrm{Nyq}} = \prod_{a=1}^D \lceil R_{\mathrm{orig},a} / p_{\mathrm{leaf}} \rceil$:
\[
K_{\mathrm{req}} = \min\!\Bigl(K_{\mathrm{Nyq}},\; N_{\max}\;\text{if }\widehat{\mathrm{CNR}}_c \le \tau\;\text{else } N_0 + \rho_{\mathrm{eff}}(N_{\max} - N_0)\Bigr).
\]
We then snap $K_{\mathrm{req}}$ by geometric midpoints onto the three root-relative octave buckets $K^* \in \{N_0 b, 2 N_0 b, N_0 b^2\}$ in~\eqref{eq:dyadic_ladder} (equaling $\{N_{\max}/b^2, 2 N_{\max}/b^2, N_{\max}/b\}$ at $L{=}3$, while holding $\{256, 512, 1024\}$ on $L{=}4$ $3584^2$ [$N_0{=}64$] and $\{576, 1152, 2304\}$ on $L{=}4$ $5376^2$ [$N_0{=}144$]). When a fixed-fraction budget is requested on a native-aspect dyadic canvas (such as $\alpha{=}\frac{1}{4}$ for \textbf{\peektok{} ($56$\,px octave, $N_{\max}/4$)} in Table~\ref{tab:frozen_vlm}B), \peektok{} sets $K = \max(N_0, \min(\lfloor \alpha N_{\max}\rfloor, K_{\mathrm{Nyq}}))$ while keeping Eq.~\eqref{eq:noise_switch}'s noise switch active ($\lambda_b{=}1/N_0$ if $\widehat{\mathrm{CNR}}_c > \tau$, else $b/(b{-}1)$).

\noindent\textbf{GPU Partitioner and Attention Microbenchmarks.}
On a single GPU, sync-free tile selection runs in $\mathbf{0.37\,\mathrm{ms}/\mathrm{image}}$ at $B{=}32$ ($11.9\,\mathrm{ms}$/batch, $0.043$\,GB GPU memory), and end-to-end tile resampling plus packing ($1792^2 \to K{=}256$) takes $12.5\,\mathrm{ms}$ in $82\,\mathrm{MB}$ GPU memory. Benchmarked against a compiled C++/CUDA jagged \texttt{NestedTensor} FlashAttention-2 \texttt{varlen} scaled dot-product attention (SDPA) kernel~\citep{dao2024flashattention2} in \texttt{bf16} (\texttt{Qwen2.5-VL} ViT head geometry $H{=}16, d_h{=}80$, dyadic ragged mix $\{K/2, K, 2K\}$), static $[B, K, d]$ batches run $\mathbf{8.4\times}$ faster ($0.143$ vs.\ $1.197\,\mathrm{ms}$; $\mathbf{8.8\times}$ at $0.137\,\mathrm{ms}$ with \texttt{CUDAGraph}) at $B{=}16, K{=}256$, $\mathbf{5.2\times}$ faster ($\mathbf{5.5\times}$ with \texttt{CUDAGraph}) at $B{=}32, K{=}256$, and $\mathbf{2.2\times}$ faster ($\mathbf{2.5\times}$ with \texttt{CUDAGraph}) at $B{=}32, K{=}512$.

\clearpage
\section{Frozen-VLM Protocol, Baseline Parity, \texttt{POPE} Audit, and Batched Serving}
\label{app:vlm_extended}\label{app:verified_tables}

\noindent\textbf{Hardware and Zero-OOM $2688^2$ Harness.}
Single-GPU timings and accuracies run on uncontested RTX~3090 nodes capped at $210$\,W ($10$ warmup $+$ $50$ CUDA-synced runs on Panel~A; $3$ warmup $+$ $30$--$40$ timed items/split on Panel~B; one H200 hosts \texttt{Qwen4-35B-A3B} at $2048^2$), excluding weight loading and reporting median \texttt{p50} latency and peak GPU memory (\texttt{Dense}: $17.7$/$18.5$/$18.1$\,GB at $1792^2$/$2688^2$/$3584^2$, freeing pixel/leaf tensors before the LLM forward at $3584^2$; OOM ${>}24$\,GB solely at $36{,}864$-token native $5376^2$ \texttt{Dense-5376} and $B{\ge}4$ post-ViT batching). To run all post-/in-LLM/intra-ViT pruners at $2688^2$ ($9{,}216$ input tokens) with \textbf{zero baseline OOMs} inside $24$\,GB, our harness chunks attention queries (\texttt{chunk\_q}$=128$ when $\mathrm{seq\_len} > 16{,}384$, cutting transient \texttt{VisionZip} softmax buffers from $2.42$\,GB to $0.60$\,GB) and passes \texttt{mask\_4d}$=$\texttt{None} at $B{=}1$ so FlashAttention-2~\citep{dao2024flashattention2} \texttt{is\_causal} stays active in \texttt{FastV} Layer~2 (\texttt{VisionZip}: $17.15$\,GB; \texttt{FastV}: $17.24$\,GB; \texttt{QuietPrune-256}: $19.44$\,GB).

\noindent\textbf{Prompts, Metrics, and Baseline Implementations.}
All baselines share identical frozen HF weights and chat prompts (\texttt{<|im\_start|>user}, \texttt{<|vision\_start|> [tokens] <|vision\_end|>}, question $+$ choices, \texttt{<|im\_end|> <|im\_start|>assistant}). Multiple-choice tasks score next-token log-probabilities over \{\texttt{A}--\texttt{D}\} (\{\texttt{Yes},\texttt{No}\} on \texttt{POPE}~\citep{li2023pope}); \texttt{DocVQA}/\texttt{InfoVQA} use greedy decoding (\texttt{max\_new\_tokens}$=24$, Average Normalized Levenshtein Similarity [\texttt{ANLS}]); \texttt{ChartQA}~\citep{masry2022chartqa} uses relaxed match; and \texttt{GLM-4.1V-9B-Thinking} appends \texttt{<think>}$\backslash$\texttt{n</think>}$\backslash$\texttt{n<answer>}$\backslash$\texttt{n<|begin\_of\_box|>} for direct option scoring. Subsampled splits take deterministic leading prefixes \texttt{[:n]} (balanced $n/2$ Fine-grained Single-instance [\texttt{FSP}] $+$ $n/2$ \texttt{FCP} on \texttt{HR-Bench}). \texttt{Uniform-256} uses built-in $256$-token downscaling; \texttt{MultiBox-256} pairs \texttt{FPN-Dual} with one $8{\times}8$ global grid plus two non-maximum suppression (NMS) $8{\times}12$ crops ($K{=}256$); and \texttt{Self-Routed VLM thumb.}\ (Table~\ref{tab:ablations}) builds a $16{\times}16$ prompt-attention map for \peektok{}-256 from a $448^2$ ($256$-token) pass through \texttt{Qwen2.5-VL} ViT $+$ LLM Layers~1--2 (Tables~\ref{tab:app_repro}--\ref{tab:app_baseline_parity}).

\begin{table}[!htbp]
  \centering
  \caption{Consolidated \peektok{} partitioner defaults, scorer distillation, 1D--3D training hyperparameters, and hardware protocol.}
  \label{tab:app_repro}
  \vskip 0.04in
  \scriptsize
  \setlength{\tabcolsep}{4.0pt}
  \begin{tabular}{@{} >{\raggedright\arraybackslash}p{1.35in} >{\raggedright\arraybackslash}p{5.05in} @{}}
    \toprule
    Component & Verified Configuration / Compute \\
    \midrule
    \peektok{} Partitioner &
    Nested $1{:}1$ overlay ($b{=}2^D$, bottom-up $\texttt{avgpool}_b$), coarse roots $N_0 \le K$ ($64$ on $1792^2 / 3584^2 / 1024^2$, $144$ on $2688^2 / 5376^2$, $16$ on $2048^2 / 256^2$, $8$ on $64^3 / 128^3$), octaves $L \in \{2,3,4\}$, switch $\lambda_b \in \{1/N_0, b/(b{-}1)\}$ at $\tau(N_{\mathrm{eff}}, p_0)$ ($\tau_{\mathrm{root}} := \sqrt{2\ln N_0}$ held fixed in Tables~\ref{tab:ablations}--\ref{tab:transfer_adapt} single-factor ablations), \texttt{Source-Nyquist} $s_{\mathrm{nat}}(\ell) \ge p_{\mathrm{leaf}}{=}m_{\mathrm{merge}}p_{\mathrm{ViT}}$ (for $N_0 b^{\ell-1} \ge K$), \texttt{Scale-M-RoPE} ($\mathrm{Tent\text{-}sinc}^2{+}\Pi_{L_2}$, $s_{\min}{=}\min_k E_k$, $\epsilon_0{=}10^{-6}$); default $2$-layer halo (ablated vs.\ $4$-deep in Tables~\ref{tab:ablations}, \ref{tab:app_serving_twoturn_crc}A, \ref{tab:owlv2}, App.~\ref{app:nyquist}). \\
    \texttt{FPN-Dual} Scorer &
    $534{,}084$ trainable params over $74.8\mathrm{M}$ frozen \texttt{MC2-S0} trunk (FPN width $128$); dual-scale $1024^2{+}256^2$ pass emitting a $64{\times}64$ map (${\sim}45$\,ms RTX~3090). Distilled once ($\gamma{=}2.0, \tau_{\mathrm{KL}}{=}1.0, w_{\mathrm{bce}}{=}0.5$; \texttt{AdamW}~\citep{loshchilov2019adamw}, $\mathrm{lr}{=}10^{-3}$, $\mathrm{wd}{=}10^{-4}$, $12$\,ep, $B{=}32$) on $8{,}000$ \texttt{coco\_train2017} ($0$ val overlap; ${\sim}25$\,min on $1{\times}$ RTX~3090). \\
    From-Scratch 1D--3D ViTs &
    $6$-layer $192$-dim $6$-head 1D--3D ViT + ${\le}0.05\mathrm{M}$ stop-gradient conv scorer (\texttt{AdamW}, $\mathrm{lr}{=}8{\times}10^{-4}$, $\mathrm{wd}{=}10^{-2}$, cosine schedule to $10^{-6}$, \texttt{bf16} AMP, grad clip $1.0$, warmup $\lfloor\mathrm{ep}/5\rfloor$, $20$\,ep default [$40$\,ep 1D \texttt{Dense}], $B{=}16$ on 1D/2D/\texttt{MedMNIST}, $B{=}8$ on $64^3$ and $B{=}4$ on $128^3$ \texttt{MSD}; aux scorer KL weight $0.15$ reg.\ / $0.25$ cls.\ \& seg.; continuous coordinate-query \texttt{Scale-M-RoPE} cross-attention decoder for dense 1D--3D). Scorer targets: $|X{-}\operatorname{AvgPool}(X)|$ on 1D/2D regression ($0.75$/$0.25$ with $\|z_k{-}z_{\mathrm{mean}}\|_2$ on 2D PDE OOD), $0.65\,w_{\mathrm{pool}}{+}0.35\,\|\hat{z}_k{-}\bar{z}\|_2$ (attention-pool weights $w_{\mathrm{pool}}$) on 3D classification, and pooled training mask/edge $0.70\,\mathrm{fg}{+}0.30\,\mathrm{edge}$ on 2D/3D segmentation; sparse 3D loss $0.35\,\mathcal{L}_{\mathrm{bal\_ce}} + 0.35\,\mathcal{L}_{\mathrm{bal\_dice}} + 0.30\,\mathcal{L}_{\mathrm{ht\_dice}}$; seeds $\{42,43,44\}$. \\
    Checkpoints \& Release &
    Frozen HF weights: \texttt{Qwen/Qwen2.5-VL-7B-Instruct} / \texttt{3B-Instruct}, \texttt{Qwen/Qwen4-35B-A3B}, \texttt{THUDM/GLM-4.1V-9B-Thinking}, \texttt{OpenGVLab/InternVL3-8B-hf}, \texttt{mistral-community/pixtral-12b}, \texttt{llava-hf/llava-onevision-qwen2-7b-ov-hf}, \texttt{google/owlv2-base-patch16-ensemble}, and \texttt{MobileCLIP2-S0} (\texttt{dfndr2b}). Full code, provenance-stamped runners, and the $0.53\mathrm{M}$ \texttt{FPN-Dual} checkpoint will be released publicly upon publication. \\
    Hardware \& Timing &
    RTX~3090 ($210$\,W cap; $10$ warmup + $50$ CUDA-synced runs, median \texttt{p50}); $1{\times}$~H200 ($700$\,W, \texttt{Qwen4-35B-A3B}). \\
    \bottomrule
  \end{tabular}
\end{table}

\begin{table}[!htbp]
  \centering
  \caption{Published baseline parity audit comparing our matched-harness reproductions against official literature benchmarks.}
  \label{tab:app_baseline_parity}
  \vskip 0.04in
  \scriptsize
  \setlength{\tabcolsep}{2.6pt}
  \begin{tabular}{@{}l l c c >{\raggedright\arraybackslash}p{1.52in}@{}}
    \toprule
    Model / Baseline & Benchmark ($n$) & Published Ref. & Our Repro. & Parity Verdict \& Note \\
    \midrule
    \texttt{Qwen2.5-VL-7B} (\texttt{Dense}) & \texttt{V*Bench} ($191$) & ${\sim}76$--$78\%$~\citep{bai2025qwen25vl} & $74.35\%$ & Matched ($1792^2$, $4{,}096$ tok vs.\ ${\le}16\mathrm{K}$ dynamic); \peektok{}-$768$ hits $\mathbf{75.39\%}$ ($77.49\%$ fixed zoom). \\
    \texttt{Qwen2.5-VL-7B} (\texttt{Dense}) & \texttt{HR-Bench 4K} ($800$) & $68.8$--$71.0\%$~\citep{hrbench2025} & $67.38\%$ ($70.12\%$ 4K) & Full $n{=}800$ matched split; \peektok{} hits $\mathbf{68.50\%}$ ($1792^2$) and $\mathbf{70.75\%}$ ($3584^2$). \\
    \texttt{Qwen2.5-VL-7B} (\texttt{Dense}) & \texttt{RealWorldQA} ($765$) & $68.5\%$~\citep{bai2025qwen25vl} & $67.71\%$ ($68.50\%$ on $200$) & Exact match; \peektok{} Elastic hits $\mathbf{68.37\%}$ ($67.19\%$ \texttt{MC2-S0-256}). \\
    \texttt{Qwen2.5-VL-7B} (\texttt{Dense}) & \texttt{POPE} ($300$) & $86.0$--$87.5\%$ & $86.33\%$ ($84.8$ F1) & Exact match (${<}0.5$\,pp); \peektok{}-$256$ reaches $85.50\%$ ($39.5\%$ \texttt{Yes}). \\
    \texttt{VisionZip}~\citep{yang2024visionzip} & \texttt{V*} / \texttt{HR-4K} ($K{=}256$) & $94$--$99\%$ of \texttt{Dense} & $74.35\%$ / $64.38\%$ & Exact match ($100\%$ / $95.5\%$ of \texttt{Dense}); \peektok{}-256 beats \texttt{VisionZip} on \texttt{HR-4K} ($+2.7$\,pp, $5.7\times$ faster). \\
    \texttt{FastV}~\citep{chen2024fastv} & \texttt{V*} / \texttt{HR-4K} ($K{=}256$) & $-8$ to $-15$\,pp (${\ge}90\%$ drop) & $63.35\%$ / $59.25\%$ & Matches official Layer-2 drop at $93.75\%$ pruning ($4{,}096{\to}256$). \\
    \texttt{QuietPrune}~\citep{quietprune2026} & \texttt{InternVL3-8B} ($50\%$) & $99.3/96.1\%$ RA & $100/95.9\%$ RA & Parity (retained acc.\ [RA]: $85.7\%$ \texttt{AI2D}, $63.0\%$ \texttt{MMStar}, $80.3\%$ \texttt{OCR}, $37.7\%$ layer reduction [LR]); \texttt{7B} ($50\%$) hits $77.5\%$ \texttt{V*} / $82.1\%$ \texttt{DocVQA}. \\
    \texttt{OWLv2-Base-P16}~\citep{minderer2023owlv2} & COCO $1024^2$ ($250$) & $46$--$51$ $\mathrm{AP}_{50}$, $15$--$18$ $\mathrm{AP}_S$ & $48.97$ / $16.49$ & Exact match; \peektok{}-$901$ retains $\mathbf{96.7\%}$ of \texttt{Dense} $\mathrm{AP}_S$ ($15.94$). \\
    \texttt{MedMNIST v2} 3D~\citep{yang2023medmnist} & \texttt{NoduleMNIST3D} & $84.4$--$84.9\%$ (ResNet3D) & $84.93\%$ / $\mathbf{85.52\%}$ & Exact match ($3$-seed $K{=}255$: \peektok{} $\mathbf{85.52{\pm}2.25\%}$ vs.\ \texttt{Uniform} $84.93\%$, \texttt{Dense} $83.47\%$). \\
    \bottomrule
  \end{tabular}
\end{table}

\noindent\textbf{\texttt{FastV} Implementation Audit, Budget Scaling, and \texttt{POPE} Double-Counting Check.}
Following FlashAttention-compatible \texttt{FastV}~\citep{chen2024fastv}, our Layer-2 baseline runs LLM Layers~$1$--$2$ over all $4{,}096$ visual tokens, ranks them by head-averaged Layer-2 attention from the final prompt token (expanding \texttt{Qwen2.5-VL}'s $4$ grouped-query attention [\texttt{GQA}] key heads $7\times$ across all $28$ query heads in a lightweight pre-hook so FlashAttention~\citep{dao2024flashattention2}/SDPA stays active), and slices hidden states and 3D \texttt{M-RoPE} positions in-place before Layer~3. Even so, under $16$-token generation ($1792^2$), \texttt{FastV-256} must still pay $808.1\,\mathrm{ms}$ of dense ViT encoding plus two dense LLM layers ($1{,}532.4\,\mathrm{ms}$ total, $17.7\,\mathrm{GB}$ GPU memory), whereas \peektok{}-256 finishes in $719.3\,\mathrm{ms}$ ($45.6\,\mathrm{ms}$ ViT, $17.1\,\mathrm{GB}$; $2.1\times$ faster than \texttt{FastV} and $3.5\times$ faster than $2{,}531.5\,\mathrm{ms}$ \texttt{Dense-1792}).

\begin{figure}[!htbp]
  \centering
  \includegraphics[width=0.88\textwidth]{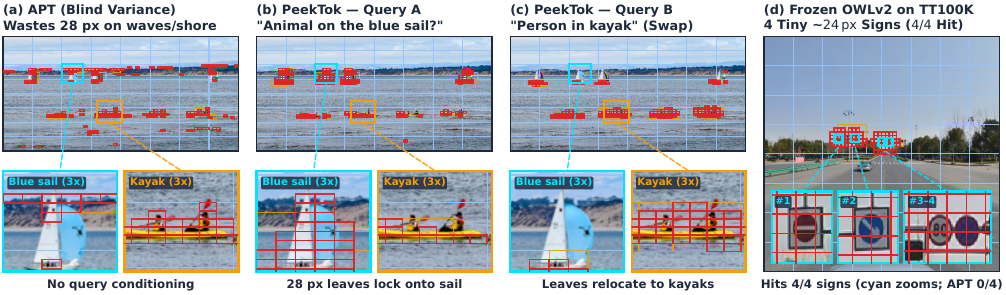}
  \caption{Causal query-conditioned nested overlay tiling vs.\ blind pixel-entropy/variance splitting (\texttt{APT}~\citep{apt2025}), with $3\times$ zoomed insets below \textbf{(a)--(c)} showing the blue sail (cyan) and central kayak (amber). \textbf{(a)} At $1792^2$ ($K{=}256$), \texttt{APT} expends $28$\,px leaves on textured waves and shoreline while missing the blue sail. \textbf{(b)--(c)} Holding the image fixed, \peektok{} (\texttt{FPN-Dual}, $K{=}256$) shifts $28$\,px $1{:}1$ leaves from the blue sail under Query~A to the foreground kayaks under Query~B (\texttt{Query-Swap}) without $3$-empty-sibling quadtree bloat. \textbf{(d)} On $2048^2$ \texttt{TT100K}~\citep{zhu2016tt100k} with frozen \texttt{OWLv2}, zero-shot \peektok{} places $16$\,px leaves on $4/4$ ${\sim}24$\,px overhead traffic signs ($0/4$ for \texttt{APT}).}
  \label{fig:app_causal}
\end{figure}

Sweeping fixed-zoom budgets $K \in \{128, 192, 256, 384, 512, 768\}$ ($\lambda_b{=}1/64$) on \texttt{V*Bench} ($n{=}191$) scales accuracy $66.0\% \to 70.2\% \to 73.3\% \to 72.8\% \to 73.8\% \to 77.5\%$, covering $93.7\%$ of target boxes at $K{=}768$ ($+3.6$\,pp over \texttt{Disjoint}-768, $p{=}0.034$); downscaling \texttt{V*} inputs to $224^2$/$448^2$/$896^2$/native~$4\mathrm{K}$ at $K{=}256$ confirms \texttt{Source-Nyquist} gains $+2.6$/$+3.7$\,pp at $224^2$/$448^2$ ($49.7\%$/$62.8\%$ vs.\ $47.1\%$/$59.2\%$; \texttt{Uniform-256}: $49.2\%$/$53.4\%$/$51.8\%$/$51.8\%$) with $0.0$\,pp cost at $896^2$/$4\mathrm{K}$ ($71.7\%$/$73.3\%$). Table~\ref{tab:app_serving_twoturn_crc} audits \texttt{POPE} affirmative double-counting (Panel~A) and batch-$32$ serving (Panels~B--B2), and Figure~\ref{fig:app_causal} contrasts query-conditioned overlays against blind pixel entropy (\texttt{APT}~\citep{apt2025}).

\begin{table}[!htbp]
  \centering
  \caption{\textbf{Panel~A:} \texttt{POPE} affirmative hallucination / double-counting audit on \texttt{Qwen2.5-VL-7B} ($K{=}256$, balanced $n{=}300$/$200$ [GT \texttt{Yes} $= 50.0\%$] and matched leading-prefix $n{=}200$). \textbf{Panel~B:} $24$\,GB homogeneous static $[B, 256, d]$ batched serving ($B{=}1..32$, $1792^2$, $32$-token decode, img/s and batch p50 ms; \texttt{mb2}/\texttt{mb4}: ViT micro-batch size $2$/$4$) and \textbf{Panel~B2:} heterogeneous mixed 4-VQA $B{=}32$ serving ($16$-token decode).}
  \label{tab:app_pope_crossarch}\label{tab:app_serving_twoturn_crc}
  \vskip 0.04in
  \scriptsize
  \setlength{\tabcolsep}{2.8pt}
  \begin{tabular}{@{}l c c c c c c@{}}
    \toprule
    \textbf{Panel A: \texttt{POPE} Audit (\texttt{7B})} & Tok & Acc (\%) & F1 / Prec / Rec & \textbf{Pred.\ \texttt{Yes} (\%)} & \multicolumn{2}{c}{Verdict vs.\ \texttt{Dense}} \\
    \midrule
    \texttt{Dense-1792} (bal.\ $300$ / pref.\ $200$) & $4{,}096$ & $86.33 / 86.50$ & $84.8 / 95.8 / 76.0$ & $39.67 / 44.00$ & \multicolumn{2}{c}{Reference ceiling} \\
    \texttt{Disjoint} ($1$-pass, bal.\ $300 / 200$) & $256$ & $84.67 / 83.50$ & $83.9 / 88.2 / 80.0$ & $45.33 / 47.50$ & \multicolumn{2}{c}{$+3.5$--$5.7$\,pp higher \texttt{Yes}} \\
    \peektok{} w/o Nyquist (bal.\ $300 / 200$) & $256$ & $80.33 / 79.00$ & $78.9 / 85.3 / 73.3$ & $43.00 / 44.00$ & \multicolumn{2}{c}{Lower \texttt{Yes} than \texttt{Disjoint}} \\
    \peektok{}-256 ($4$-deep, bal.\ $200$) & $256$ & $83.50$ & --- & $37.50$ & \multicolumn{2}{c}{$-2.0$\,pp acc.\ vs.\ $2$-layer halo} \\
    \textbf{\peektok{}-256} (halo, bal.\ $200$ / pref.\ $200$) & $256$ & $\mathbf{85.50 / 85.50}$ & --- & $\mathbf{39.50 / 43.50}$ & \multicolumn{2}{c}{\textbf{0 double-count ($\Delta{=}{-}0.2 / {-}0.5$)}} \\
    \midrule
    \textbf{Panel B: Batched Serving ($K{=}256$)} & $B{=}1$ & $B{=}4$ & $B{=}8$ & $B{=}16$ & $B{=}32$ (Peak Mem.) & $B{=}32$ Speedup \\
    \midrule
    \texttt{7B} \texttt{VisionZip-mb4} & $0.45$ ($2233$) & OOM & OOM & OOM & OOM (${>}24$\,GB) & --- \\
    \texttt{7B} \texttt{VisionZip-mb2} & $0.45$ ($2212$) & $0.70$ ($5682$) & $0.77$ ($10402$) & $0.80$ ($20042$) & $0.83$ ($38432$, $21.6$\,GB) & $1.00\times$ \\
    \texttt{7B} \textbf{\peektok{} (\texttt{FPN-Dual})} & $0.80$ ($1251$) & $2.38$ ($1682$) & $3.42$ ($2337$) & $4.13$ ($3876$) & $\mathbf{5.20}$ ($6160$, $22.3$\,GB) & $\mathbf{6.24\times}$ \\
    \texttt{7B} \textbf{\peektok{} (\texttt{MC2-S0})} & $0.81$ ($1235$) & $2.43$ ($1645$) & $3.51$ ($2277$) & $4.24$ ($3771$) & $\mathbf{5.36}$ ($5968$, $21.2$\,GB) & $\mathbf{6.44\times}$ \\
    \texttt{3B} \texttt{VisionZip-mb2} & $0.70$ ($1435$) & $0.86$ ($4636$) & $0.88$ ($9142$) & $0.88$ ($18260$) & $0.88$ ($36284$, $12.6$\,GB) & $1.00\times$ \\
    \texttt{3B} \textbf{\peektok{} (\texttt{FPN-Dual})} & $1.67$ ($599$) & $4.10$ ($977$) & $5.60$ ($1429$) & $6.74$ ($2375$) & $\mathbf{7.61}$ ($4208$, $13.3$\,GB) & $\mathbf{8.62\times}$ \\
    \texttt{3B} \textbf{\peektok{} (\texttt{MC2-S0})} & $1.69$ ($590$) & $4.22$ ($948$) & $5.85$ ($1369$) & $7.06$ ($2265$) & $\mathbf{7.97}$ ($4017$, $12.2$\,GB) & $\mathbf{9.03\times}$ \\
    \midrule
    \multicolumn{4}{@{}l}{\textbf{Panel B2: Mixed 4-VQA $B{=}32$ Serving (\texttt{7B}, $32$-item batch: $8{\times}$ \texttt{V*}/\texttt{OCR}/\texttt{Doc}/\texttt{Info}, $16$-tok)}} & \textbf{img/s} & \textbf{Batch ms, Mem., Acc.} & \textbf{Speedup} \\
    \midrule
    \multicolumn{4}{@{}l}{\texttt{7B} \texttt{VisionZip-mb4} / \texttt{VisionZip-mb2} ($1792^2$, $K{=}256$)} & OOM / $0.83$ & ($38367$, $21.6$\,GB) & $1.00\times$ \\
    \multicolumn{4}{@{}l}{\texttt{7B} \texttt{Uniform-576} ($672^2$, $[32, 576, d]$, $0$\,ms scorer)} & $3.52$ & ($9085$, $21.3$\,GB, $83.4\%$) & $4.23\times$ \\
    \multicolumn{4}{@{}l}{\texttt{7B} \peektok{} Elastic Padded ($1792^2$, $[32, 1024, d]$)} & OOM & (${>}24$\,GB) & --- \\
    \multicolumn{4}{@{}l}{\texttt{7B} \peektok{} Ragged Elastic (Native unbucketed, $465$t, $92.8\%$ $B{=}1$)} & OOM & (ViT $3303$, $23.4$\,GB; LLM ${>}24$\,GB) & --- \\
    \multicolumn{4}{@{}l}{\texttt{7B} \textbf{\peektok{} Bucketed Elastic} ($1792^2$, $[17,256]{+}[15,1024]$, $616$t; ViT-graph $2.72$)} & $\mathbf{2.65}$ & ($12070$, $22.3$\,GB, $84.0\%$) & $\mathbf{3.18\times}$ \\
    \multicolumn{4}{@{}l}{\texttt{7B} \textbf{\peektok{} Static $[32, 256]$} ($1792^2$, \texttt{FPN-Dual})} & $\mathbf{5.96}$ & ($5365$, $22.3$\,GB) & $\mathbf{7.15\times}$ \\
    \bottomrule
  \end{tabular}
\end{table}

\noindent\textbf{Multi-Turn Dialogue Construction and Tree-Node Caching Amortization.}
Two-turn object shifts ($n{=}100$, \texttt{V*Bench}) pair distinct questions sharing an image when available and pad remaining items with a deterministic Turn-1 4-way tone/brightness MCQ computed on a $24{\times}24$ patch (on a $128^2$ downscale) in the corner opposite the Turn-2 target bounding box, forcing an opposite-corner focus shift; three-turn \texttt{HR-4K FCP} ($n{=}60$, leading prefix) asks the opposite-corner tone/brightness MCQ on Turn~1, the diagonally opposite corner ($180^\circ$-rotated canvas) on Turn~2, and the original \texttt{HR-4K FCP} cross-instance query on Turn~3.
On two-turn object shifts ($n{=}100$, \texttt{Qwen2.5-VL-7B}), union re-encoding ($S_{\mathrm{cum}}{=}\max(S_{t_1},S_{t_2})$, $K{=}256$) reaches $\mathbf{71.0\%}$ Turn-2 accuracy in $467.5\,\mathrm{ms}$ ($108.8\,\mathrm{MB}$ KV; Turn-2-only: $65.0\%$), beating \texttt{FastV} Reused KV ($58.0\%$, $\mathbf{+13.0\,\mathrm{pp}}$, $1{,}119.1\,\mathrm{ms}$) at half \texttt{Dense} KV memory ($79.0\%$, $2{,}165.0\,\mathrm{ms}$, $235.7\,\mathrm{MB}$). On three-turn \texttt{HR-4K FCP} ($n{=}60$, Fig.~\ref{fig:systems}b), \peektok{} \texttt{Union-256} ($4.0\,\mathrm{MB}$ \texttt{FPN} cache) climbs $40.0{\to}60.0{\to}\mathbf{65.0\%}$ ($\mathbf{622.0\,\mathrm{ms}}$) vs.\ \texttt{Dense} KV ($53.3\%$, $2{,}289.5\,\mathrm{ms}$), \texttt{FastV} Reused KV ($50.0\%$, $1{,}198.7\,\mathrm{ms}$, $p{=}0.049$), and cached-$4{,}096$ post-ViT \texttt{FastV} ($28.0\,\mathrm{MB}$, $50.0\%$, $1{,}582.7\,\mathrm{ms}$, $p{=}0.035$; staying faster through $14$ turns, uncached break-even $M{=}15$ from $223.5{+}198.5(M{-}1)$ vs.\ $2{,}173.5{+}58.0(M{-}1)\,\mathrm{ms}$). Reusing cached ViT features for the $84.1\%$ (Turn~2) and $76.5\%$ (Turn~3) unchanged tiles, encoding only the $16$--$23\%$ new leaves at $s_{\min}{=}28$\,px, and re-prefilling the compact $K{=}256$ visual tokens in the LLM ($66.7\%$/$65.0\%$) cuts Turn-2/3 latency to $161.2$/$141.9\,\mathrm{ms}$ ($511.8\,\mathrm{ms}$ total), staying faster than dense KV reuse through $18$ turns (break-even $M{=}19$) at $8\times$--$16\times$ lower KV memory.

\begin{table}[!htbp]
  \centering
  \caption{Zero-retraining transfer across seven VLMs from six series (five native-/tile-grid series plus AnyRes \texttt{LLaVA-OV}) with Dense ceilings and retention (companion to Figure~\ref{fig:cross_backbone}; frozen \texttt{FPN-Dual}, $K{=}256$; bold: ${\ge}100\%$ Dense retention; \texttt{V*} $n{=}191$, \texttt{OCR} $n{=}200$, matched \texttt{HR-4K} $n{=}400$ balanced $200$\,\texttt{FSP}$+200$\,\texttt{FCP} on non-\texttt{7B} rows and full $n{=}800$ on \texttt{7B}; $^\dagger$\texttt{3B} also reaches $63.8\%$ on full $n{=}800$; \texttt{OCR} reports zero-upscale \texttt{Dense-Native} ceilings, with forced-square $1792^2$ Dense shown as $^\ddagger$ where upscaling small crops degrades Dense; \texttt{Qwen4-35B} runs on one H200 with $50$-pass Dense latency/QSA-gate profiling; full-split Dense accuracy and OCR sweeps omitted due to H200 compute allocation).}
  \label{tab:app_cross_backbone}
  \vskip 0.04in
  \scriptsize
  \setlength{\tabcolsep}{2.4pt}
  \begin{tabular}{@{}l l c c c c c r@{}}
    \toprule
    Backbone & Order & \peektok{} V* / Dense & V* Ret. & \peektok{} HR-4K / Dense & HR Ret. & \peektok{} OCR / Dense-Nat. & Speedup \\
    \midrule
    \texttt{Qwen2.5-VL-7B} & \texttt{morton} & 71.7 / 74.4 & 96.5\% & 67.1 / 67.4 & 99.6\% & 97.0 / 98.5 (72.5$^\ddagger$) & $9.0\times$ ($15.4\times$ 8K) \\
    \texttt{Qwen2.5-VL-3B} & \texttt{morton} & 63.4 / 72.3 & 87.7\% & \textbf{74.0}$^\dagger$ / 74.0 & \textbf{100.0\%} & 95.5 / 97.5 (63.0$^\ddagger$) & $8.8\times$ \\
    \texttt{Qwen4-35B-A3B} & \texttt{rowband} & 78.5 / --- & --- & 74.0 / --- & --- & --- & $1.66\times$ (H200) \\
    \texttt{GLM-4.1V-9B} & \texttt{morton} & \textbf{71.2} / 69.6 & \textbf{102.3\%} & \textbf{71.3} / 67.8 & \textbf{105.2\%} & 99.0 / 100.0 (96.0$^\ddagger$) & $2.8\times$ (59\% 8K acc.) \\
    \texttt{Pixtral-12B-int8} & \texttt{morton} & 49.2 / 56.5 & 87.0\% & 51.5 / 59.8 & 86.2\% & 91.5 / 96.0 (78.5$^\ddagger$) & $6.6\times$ \\
    \texttt{InternVL3-8B} & \texttt{rowband} & 72.8 / 83.8 & 86.9\% & 68.0 / 72.5 & 93.8\% & \textbf{100.0} / 100.0 (46.0$^\ddagger$) & $6.0\times$ \\
    \texttt{LLaVA-OV-7B} & \texttt{rowband} & 39.8 / 72.3 & 55.1\% & 50.3 / 70.3 & 71.5\% & 74.0 / 98.5 & $7.9\times$ \\
    \bottomrule
  \end{tabular}
\end{table}

\begin{table}[!htbp]
  \centering
  \caption{Realized-$556$-token and per-image $K_i^*$ mixed-stream fairness audit on zero-upscale \texttt{Qwen2.5-VL-7B} ($N{=}791$, companion to Table~\ref{tab:frozen_vlm}B). \texttt{4-VQA (3:1)} averages \texttt{V*} ($25\%$) with three text/document splits ($75\%$); \texttt{50:50} weights 4K scenes (\texttt{V*}) equally against the 3-document mean; \texttt{Worst Drop} measures worst per-split deficit vs.\ \texttt{Dense-Native} ($74.87, 98.50, 96.27, 77.39$).}
  \label{tab:app_isobudget_556}
  \vskip 0.04in
  \scriptsize
  \setlength{\tabcolsep}{2.4pt}
  \begin{tabular}{@{}l c c c c c c c c r@{}}
    \toprule
    Mixed-Stream Control ($N{=}791$) & Real.\ Tok & V* & OCR & DocVQA & InfoVQA & \textbf{4-VQA (3:1)} & \textbf{50:50} & Worst Drop & p50 \\
    \midrule
    \textbf{\peektok{} (Elastic, \texttt{FPN-Dual}, 3 tiers)} & $555.7$ & 70.68 & \textbf{99.00} & 85.18 & 69.74 & 81.15 & 77.66 & $-11.1$\,pp & 411\,ms \\
    \textbf{\peektok{} ($56$\,px octave, $N_{\max}/4$)} & $653.5$ & 71.73 & 98.50 & 86.51 & 68.83 & 81.39 & 78.17 & $\mathbf{-9.8}$\,\textbf{pp} & 475\,ms \\
    \midrule
    \texttt{Uniform} (per-image $K_i \le K_i^{\mathrm{\peektok}}$) & $494.7$ & 50.26 & 98.50 & 91.34 & 71.55 & 77.91 & 68.69 & $-24.6$\,pp & \textbf{312\,ms} \\
    \texttt{VisionZip} (per-image $K_i = K_i^{\mathrm{\peektok}}$) & $508.7$ & 72.77 & 98.50 & 82.66 & 66.03 & 79.99 & 77.58 & $-13.6$\,pp & 878\,ms \\
    \texttt{FastV} (per-image $K_i = K_i^{\mathrm{\peektok}}$) & $508.7$ & 53.93 & 98.50 & 79.67 & 67.25 & 74.84 & 67.87 & $-20.9$\,pp & 754\,ms \\
    \texttt{VisionZip-738} (stream-matched $556$ tok) & $555.5$ & \textbf{74.87} & 98.50 & 83.60 & 64.51 & 80.37 & \textbf{78.54} & $-12.9$\,pp & ${\sim}950$\,ms \\
    \texttt{FastV-738} (stream-matched $556$ tok) & $555.5$ & 65.45 & 98.50 & 81.85 & 66.26 & 78.02 & 73.83 & $-14.4$\,pp & ${\sim}840$\,ms \\
    \texttt{VisionZip-784} / \texttt{FastV-784} ($+32$ tok) & $587.9$ & 73.82/66.49 & 98.50 & 85.30/82.96 & 63.92/68.08 & 80.39/79.01 & 78.19/74.84 & $-13.5$/$-13.3$ & ${>}850$\,ms \\
    \texttt{Uniform-772} (ragged, $746$ \texttt{V*} tok, $B{=}32$ OOM) & $557.5$ & 63.35 & 98.50 & \textbf{95.22} & \textbf{71.82} & \textbf{82.22} & 75.93 & $-11.5$\,pp & 343\,ms \\
    \bottomrule
  \end{tabular}
\end{table}

\begin{table}[!htbp]
  \centering
  \caption{Statistical uncertainty ledger ($10{,}000$-resample paired bootstrap $95\%$ CIs and two-sided exact McNemar/paired-sign $p$-values) and secondary budget controls accompanying Tables~\ref{tab:frozen_vlm}--\ref{tab:transfer_adapt} and~\ref{tab:app_cross_backbone}.}
  \label{tab:app_stats}
  \vskip 0.04in
  \scriptsize
  \setlength{\tabcolsep}{2.2pt}
  \begin{tabular}{@{}l l c c@{}}
    \toprule
    Table / Benchmark & Arm or Paired Comparison & Point Estimate / $\Delta$ & $95\%$ Bootstrap CI / McNemar $p$ \\
    \midrule
    Table~\ref{tab:frozen_vlm}A (\texttt{HR-4K}, $800$) & \textbf{\peektok{} $L{=}4$ vs.\ \texttt{Dense-3584}} & $70.75$ vs.\ $70.12\%$ ($+0.62$) & $[-2.25, +3.50]$ ($p{=}0.731$; \texttt{FCP} $+3.5$\,pp) \\
    Table~\ref{tab:frozen_vlm}A (\texttt{V*}, $191$) & \textbf{\peektok{} $L{=}4$ vs.\ \texttt{Dense-3584}} & $76.44$ vs.\ $79.06\%$ ($-2.62$) & $[-8.38, +3.14]$ ($p{=}0.473$; $26.8\times$) \\
    Table~\ref{tab:frozen_vlm}A ($L{=}4$ static) & \peektok{} ($K{=}512$ 4K / $K{=}576$ 8K) & $77.49$ \texttt{V*}, $69.50$ \texttt{HR} / $64.00$ & $365$\,ms ($27.8\times$ vs.\ \texttt{Dense-3584}) \\
    Table~\ref{tab:frozen_vlm}A ($K{=}1{,}024$) & \texttt{VZ-1024} (\texttt{V*|HR|MME|RW}) & $77.0|66.6|42.1|67.8$ (\texttt{FV}: $68.3|40.9$) & \peektok{} ($571$t) leads \texttt{HR/MME/RW} \\
    Table~\ref{tab:frozen_vlm}A (\texttt{HR-4K}, $800$) & \peektok{}-256 vs.\ \texttt{Dense/FastV/Unif} & $-0.25$ / $+7.88$ / $+12.75$\,pp & $p{=}0.930$ / $2.5{\times}10^{-6}$ / $2.8{\times}10^{-15}$ \\
    Table~\ref{tab:frozen_vlm}B (4-VQA, $791$) & \textbf{\peektok{} ($56$\,px / Elast.\ $\tau(N_{\mathrm{eff}},p_0)$)} & $81.39$ / $81.15\%$ (\texttt{MC2}: $76.75$) & $[78.9, 83.9]$ / $[78.6, 83.6]$ ($+1.12$ \texttt{Unif}) \\
    Table~\ref{tab:frozen_vlm}B ($\Delta$, $791$) & Elastic vs.\ \texttt{VZ} / \texttt{FV} / \texttt{QP}-552 & $+5.44$ / $+6.53$ / $+18.65$\,pp & $p{<}10^{-6}$ / ${<}10^{-6}$ / ${<}10^{-25}$ (\texttt{V*} $p{=}0.005$) \\
    Table~\ref{tab:frozen_vlm}B ($K{=}256$, $791$) & \peektok{}-256 vs.\ \texttt{Unif/VZ/FV/QP}-256 & $71.99$ vs.\ $70.2/62.7/60.8/52.4$ & $+9.28$ to $+22.99$\,pp (\texttt{APT} $49.0$, $p{<}10^{-6}$) \\
    Table~\ref{tab:frozen_vlm}B (4-VQA, $791$) & \textbf{\peektok{} (Elast.+110-QA, $\tau_{\mathrm{root}}$)} & $81.14\%$ ($77.25\%$ on $2.2\mathrm{k}$) & $[78.6, 83.7]$ ($+3.85$\,pp, $p{=}1.1{\times}10^{-5}$) \\
    \midrule
    Table~\ref{tab:ablations} (\texttt{HR-4K}, $800$) & \textbf{Full \peektok{}-256} vs.\ Drop switch & $+2.12$ (\texttt{Doc} $+28.24$)\,pp & $p{=}0.071$ (\texttt{Doc} $p{<}10^{-12}$) \\
    Table~\ref{tab:ablations} (\texttt{HR-4K}, $800$) & \textbf{Full \peektok{}-256} vs.\ Drop halo & $+0.75$ (\texttt{Doc} $+2.23$)\,pp & $p{=}0.488$ (\texttt{Doc} $p_{\mathrm{boot}}{=}0.093$) \\
    Table~\ref{tab:ablations} (\texttt{V*/HR/Doc}) & \textbf{Full \peektok{}-256} vs.\ VLM thumb. & $+33.5$ / $+28.6$ / $+57.3$\,pp & $p{=}3{\times}10^{-12}$ / $3{\times}10^{-41}$ / ${<}10^{-25}$ \\
    Table~\ref{tab:ablations} (\texttt{DocVQA}, $200$) & \textbf{Full \peektok{}-256} vs.\ \texttt{Disj.}/\texttt{MultiBox} & $+38.24$ / $+29.30$\,pp & $p{<}10^{-16}$ / $p{<}10^{-10}$ \\
    Table~\ref{tab:ablations} (\texttt{OCR}, $100$) & Keep vs.\ Drop $s_{\min}$ ($\lambda_b{=}4/3$) & $95.00\%$ vs.\ $41.00\%$ ($+54.0$) & $p{=}1.1{\times}10^{-16}$ \\
    Table~\ref{tab:ablations} (\texttt{V*/HR/OCR/Doc}) & \texttt{Scale-M-RoPE} vs.\ $s_{\min}$ \texttt{Point} & $-1.1$/$+0.9$/$0.0$/$+1.1$\,pp & $p{=}0.63$ / $0.37$ / $1.00$ / $0.80$ \\
    \midrule
    Table~\ref{tab:transfer_adapt} (\texttt{DocVQA}, $200$) & Elast./Static $+$\texttt{110-QA} vs.\ Zero & $+10.79$ / $+10.09$\,pp & $[+6.5, +15.2]$ / $[+5.7, +14.7]$ ($p{\le}4{\times}10^{-6}$) \\
    Table~\ref{tab:transfer_adapt} (\texttt{InfoVQA}, $300$) & Elast./Static $+$\texttt{110-QA} (unseen) & $+3.72$ / $+1.14$\,pp & $[+0.4, +7.1]$ ($p_{\mathrm{boot}}{=}0.028$) / $[-1.0, +3.3]$ \\
    Table~\ref{tab:transfer_adapt} (\texttt{Chart} / \texttt{GUI}) & Elastic $+$\texttt{110-QA} ($298$ / $259$) & $-0.87$ / $-0.39$\,pp & $[-3.8, +2.1]$ / $[-3.5, +2.7]$ (leaf $86.1{\to}94.2\%$) \\
    Table~\ref{tab:transfer_adapt} (4K drift) & \texttt{V*} / \texttt{HR-4K} / 4K-Text $+$\texttt{110-QA} & $-0.52$ / $-0.62$ / $-0.40$\,pp & $[-3.1, +2.1]$ / $p{=}0.57$ / $p{=}1.00$ \\
    Cross-VLM (\texttt{GLM}/\texttt{IVL3}) & \texttt{GLM} Elast.\ / \texttt{IVL3} $256$ \& Elast. & $+15.55$ / $+13.57$ \& $+16.59$ & $[+10.7,+20.7]$ / $[+9.2,+18.2]$ ($p{<}10^{-6}$) \\
    \midrule
    Table~\ref{tab:app_cross_backbone} (Dense \texttt{V*}, $191$) & \texttt{Qwen3B}/\texttt{IVL3}/\texttt{GLM}/\texttt{Pixtral}/\texttt{LLaVA} & $72.3$/$83.8$/$69.6$/$56.5$/$72.3\%$ & $\pm 6.5$/$5.0$/$6.5$/$7.1$/$6.3$\,pp \\
    Fig.~\ref{fig:systems}b (3-turn, $n{=}60$) & \peektok{} vs.\ \texttt{FastV} (ViT/KV) / \texttt{Dense} & $65.0$ vs.\ $50.0$/$50.0$/$53.3\%$ & $[+3.3, +26.7]$ ($p{=}0.035$/$0.049$) \\
    \bottomrule
  \end{tabular}
\end{table}

\noindent\textbf{Counting (\texttt{PixMo-Count}), Cross-Backbone $s_{\min}$ Parity, and Full-Split Audits.}
On $100$ dense and $100$ sparse counting scenes (\texttt{Qwen2.5-VL-7B}), \textbf{\peektok{}-256} achieves $\mathbf{1.63}$ MAE on dense counts in $277$\,ms ($7.4\times$ faster than \texttt{Dense-1792}'s $1.68$ MAE in $2{,}057$\,ms; \texttt{VisionZip-256}: $4.75$ MAE) and $0.35$ MAE on sparse counts ($0.31$ Elastic). On non-Qwen 2D-RoPE backbones (Table~\ref{tab:app_cross_backbone}), Lemma~\ref{lem:compiler}(2)'s $s_{\min}$ rescaling lifts \texttt{OCRBench} by $+35.0$\,pp on \texttt{GLM-4.1V-9B} ($64.0{\to}99.0\%$) and $+63.5$\,pp on \texttt{Pixtral-12B}~\citep{pixtral2024} ($28.0{\to}91.5\%$) with $0.0$\,pp \texttt{V*} drift. Five full/stratified split audits and a full-split \texttt{DyFo} search audit confirm zero prefix bias ($0/2{,}448$ train--eval \texttt{pHash} overlap, App.~\ref{app:crc_routers}):
\begin{itemize}
  \item \textbf{Full $N{=}800$ \texttt{HR-Bench 8K}:} \texttt{Dense-2688} hits $63.88\%$ ($5{,}250$\,ms, $18.5$\,GB; \texttt{Dense-5376} OOMs). At $2688^2$, \peektok{} reaches $60.25\%$ ($K{=}256$, $342$\,ms) and $63.38\%$ Elastic ($657$\,ms, $8.0\times$ faster; vs.\ \texttt{VisionZip} [\texttt{VZ}]-$1259$ $65.75\%$ in $3{,}988$\,ms, \texttt{VZ-256} $63.25\%$ in $3{,}752$\,ms, \texttt{FastV} [\texttt{FV}]-$1259$ $62.75\%$ in $2{,}769$\,ms, \texttt{FV-256} $55.25\%$, \texttt{MultiBox-256} $53.25\%$, \texttt{QuietPrune} [\texttt{QP}]-$256$ $52.75\%$, \texttt{Uniform-576} $50.88\%$), while $L{=}4$ native $5376^2$ hits $\mathbf{64.00\%}$ ($K{=}576$) and $\mathbf{66.38\%}$ Elastic ($1{,}154$\,ms, $16.4$\,GB), leading all methods.
  \item \textbf{Stratified $N{=}849$ \texttt{MME-RealWorld} ($5$ domains, $1792^2$):} \textbf{\peektok{} (Elastic)} leads Tier~3 at $\mathbf{43.11\%}$ ($656$ split tok; $558$\,ms incl.\ CPU 4K image decode \& 5-option prompt, vs.\ $279$\,ms pre-decoded GPU \texttt{p50} in Table~\ref{tab:frozen_vlm}A), ahead of \texttt{VisionZip-530} ($42.17\%$), \texttt{VisionZip-1024} ($42.05\%$), \texttt{FastV-1024} ($40.87\%$), \texttt{VisionZip-256} ($40.75\%$), \peektok{}-256 \texttt{MC2-S0} ($39.22\%$), \peektok{}-256 \texttt{FPN-Dual} / \texttt{Uniform-576} ($38.99\%$), \texttt{FastV-256} ($38.40\%$), \texttt{FastV-530} ($37.22\%$), \texttt{MultiBox-256} ($36.63\%$), \texttt{QuietPrune-256} ($35.81\%$), and \texttt{Uniform-256} ($34.75\%$).
  \item \textbf{Full $N{=}765$ \texttt{RealWorldQA} ($1792^2$):} \textbf{\peektok{} (Elastic)} ranks first overall at $\mathbf{68.37\%}$ (ahead of \texttt{VisionZip-1024} $67.84\%$, \texttt{Dense-1792} $67.71\%$, \texttt{VisionZip-530}/\texttt{FastV-1024} $67.06\%$, \texttt{FastV-530} $66.01\%$, \texttt{Uniform-576} $64.05\%$), while $0$-train \textbf{\peektok{}-256 (\texttt{MC2-S0})} ($\mathbf{67.19\%}$) and \textbf{\peektok{}-256 (\texttt{FPN-Dual})} ($66.93\%$) lead Tier~2 ahead of \texttt{VisionZip-256} ($64.84\%$), \texttt{Uniform-256} ($64.18\%$), \texttt{MultiBox-256} ($63.01\%$), \texttt{FastV-256} ($60.92\%$), and \texttt{QuietPrune-256} ($55.16\%$).
  \item \textbf{Full $N{=}1{,}000$ official open-ended \texttt{OCRBench}~\citep{liu2024ocrbench}:} Zero-upscale \texttt{Dense-Native} scores $83.60\%$ (vs.\ $53.90\%$ forced-square $1792^2$, $-29.7$\,pp), and \textbf{\peektok{} (Elastic + 110-QA)} ($\mathbf{81.90\%}$) beats \texttt{Uniform-576} ($80.50\%$), \peektok{} ($56$\,px octave) ($80.30\%$), \peektok{} (Elastic) ($80.20\%$), $0$-train \texttt{MC2-S0} ($78.90\%$), \texttt{VisionZip-552} ($78.80\%$), \texttt{FastV-552} ($78.70\%$), and \texttt{QuietPrune-552} ($72.60\%$).
  \item \textbf{Unsaturated $N{=}2{,}191$ 4-VQA stream} (\texttt{V*} $191$ $+$ open \texttt{OCRBench} $1{,}000$ $+$ strided $n{=}500$ \texttt{DocVQA-val} $+$ strided $n{=}500$ unseen \texttt{InfoVQA-val}): Zero-shot \textbf{\peektok{} ($56$\,px octave)} ($\mathbf{76.71\%}$) and \textbf{\peektok{} (Elastic, \texttt{FPN-Dual})} ($\mathbf{76.29\%}$; $+110$-QA reaches $\mathbf{77.25\%}$) outperform \texttt{Uniform-576} ($74.98\%$), \texttt{VisionZip-552} ($71.77\%$), $0$-train \textbf{\peektok{} (Elastic, \texttt{MC2-S0})} ($71.06\%$), \texttt{FastV-552} ($68.66\%$), and \texttt{QuietPrune-552} ($56.18\%$) below \texttt{Dense-Native} ($83.40\%$).
  \item \textbf{Three-pass visual search (\texttt{DyFo}~\citep{dyfo2025}, $512$ tok, $B{=}1$):} Scores $67.02\%$ on \texttt{V*} ($496$\,ms), $57.12\%$ on full \texttt{HR-4K} ($535$\,ms, $-11.4$\,pp below \peektok{} Elastic at $1.9\times$ latency), and $74.43\%$ on 4-VQA ($550$\,ms, $-6.7$\,pp below zero-shot \peektok{} Elastic).
\end{itemize}

\clearpage
\section{Scorer Accounting, Censored-Gaussian Calibration, and Adaptation Audit}
\label{app:crc_routers}

\noindent\textbf{Scorer Accounting, \texttt{FPN-Dual} Architecture, Distillation Objective, and Scorer Agnosticism.}
\peektok{} decouples \emph{where to look} from \emph{how to partition}, accepting any spatial score map $S(x, q) \in \mathbb{R}^{B \times N_{\max}}$. For zero-training VLM scoring, \texttt{MC2-S0}~\citep{mobileclip2_2025} ($74.8\mathrm{M}$ frozen parameters, $0.00\mathrm{M}$ trained) encodes the primary question ($P{=}1$ in single-turn VQA, or splits multi-entity/multi-turn prompts into $P \le 6$ stopword-stripped clauses $\{\hat{e}_p\}_{p=1}^P \subset \mathbb{S}^{511}$), subtracts a generic background anchor $\hat{e}_{\mathrm{bg}} \in \mathbb{S}^{511}$ (mean of three background prompts), and takes $\max_{p \le P} z_{\mathrm{spatial}}(\mathrm{ReLU}(\langle \hat{v}(u), \hat{e}_p\rangle - \langle \hat{v}(u), \hat{e}_{\mathrm{bg}}\rangle))$ over stride-$32$ visual features $\hat{v}$ (where $z_{\mathrm{spatial}}(M) := (M - \mu_M)/\sigma_M$ standardizes each clause map spatially). Box recall scales monotonically with crop resolution ($N{=}591$, \texttt{Qwen2.5-VL-7B}): $28{\times}28$ \texttt{MC2-S0} ($75.65\%$ \texttt{V*} box recall) $\to$ $512^2$ \texttt{MC2-5crop} ($83.77\%$) $\to$ $1024^2$ \texttt{MC2-5crop} ($90.31\%$). Holding zero-training scorers fixed across $N{=}591$ ($K{=}256$), \peektok{} lifts \texttt{MC2-S0} by $\mathbf{+23.52\,\mathrm{pp}}$ over disjoint quadtrees ($50.42\%{\to}\mathbf{73.94\%}$, $p{<}10^{-30}$) and vision-only \texttt{APT}~\citep{apt2025} pixel entropy by $\mathbf{+24.53\,\mathrm{pp}}$ ($32.15\%{\to}\mathbf{56.68\%}$, $p{<}10^{-29}$).

To obtain $1024^2$ recall in one single-pass head ($38.8\,\mathrm{ms}$ H200 / $42.2\,\mathrm{ms}$ RTX~3090), \texttt{FPN-Dual} attaches $534{,}084$ trainable parameters over the frozen $74.8\mathrm{M}$ \texttt{MC2-S0} \texttt{FastViT} trunk ($75.3\mathrm{M}$ total) and is distilled once on $8{,}000$ \texttt{coco\_train2017}~\citep{lin2014microsoft} image--query pairs ($4{,}000$ \texttt{RefCOCO+} referring expressions $+$ $4{,}000$ smallest-instance $<2\%$-area category prompts; strictly $0/5{,}000$ \texttt{val2017} and $0$ \texttt{V*Bench} overlap) using \emph{zero bounding-box loss}:
\begin{enumerate}
  \item \emph{Zero-Box Multi-Crop Teacher ($T \in \mathbb{R}_{\ge 0}^{64 \times 64}$):} For each $(x, q)$, frozen \texttt{MC2-5crop} at $1024^2$ stitches $0.35 \cdot M_{\mathrm{global}}(1024^2) + 0.65 \cdot M_{\mathrm{quads}}(4{\times}1024^2)$ of background-subtracted ReLU cosine similarity across clauses $\{\hat{e}_p\}_{p=1}^P$.
  \item \emph{Dual-Scale Feature Fusion \& FiLM-FPN Head~\citep{lin2017fpn,perez2018film} ($534{,}084$ params):} Frozen \texttt{MC2-S0} encodes a $1024^2$ local pass $(s_{8,l} \in \mathbb{R}^{128\times 128^2},\, s_{16,l} \in \mathbb{R}^{256\times 64^2},\, s_{32,l} \in \mathbb{R}^{512\times 32^2},\, \hat{v}_l \in \mathbb{R}^{512\times 32^2})$ and a $256^2$ global pass $(s_{32,g}, \hat{v}_g \in \mathbb{R}^{512\times 8^2})$. Two learnable scalars ($\alpha$ init $0.5$, $\alpha_{\mathrm{vis}}$ init $0.35$) fuse global context into $s_{32} = s_{32,l} + \alpha\,\mathrm{Up}_{32}(s_{32,g})$ and $\hat{v} = \mathrm{Norm}(\hat{v}_l + \alpha_{\mathrm{vis}}\,\mathrm{Up}_{32}(\hat{v}_g))$. Top-down $1{\times}1$ lateral convolutions ($128/256/512{\to}128$: $16{,}512{+}32{,}896{+}65{,}664$ params) plus a $3{\times}3$ conv$+$GELU ($147{,}584$ params) upsample/downsample to the $64{\times}64$ pyramid $F_{\mathrm{pyr}}(x) \in \mathbb{R}^{128\times 64\times 64}$. Each unit clause $\hat{e}_p$ predicts FiLM parameters $(\gamma_p, \beta_p) = W_{\mathrm{film}}\hat{e}_p + b_{\mathrm{film}} \in \mathbb{R}^{256}$ ($131{,}328$ params) and key $\hat{k}_p = \mathrm{Norm}(W_k\hat{e}_p + b_k) \in \mathbb{R}^{128}$ ($65{,}664$ params), forming $M_p = F_{\mathrm{pyr}}(x)\odot(1 + \gamma_p) + \beta_p$ and cosine map $C_p = \langle\mathrm{Norm}(F_{\mathrm{pyr}}(x)), \hat{k}_p\rangle \in \mathbb{R}^{1\times 64\times 64}$. Over concatenated $[M_p; C_p] \in \mathbb{R}^{129\times 64\times 64}$, a $3{\times}3 \to \mathrm{GELU} \to 1{\times}1$ conv head ($129{\to}64{\to}1$: $74{,}368{+}65$ params, zero-initialized $1{\times}1$ output layer) adds a spatial residual onto scaled zero-shot logits $\beta_0\,\mathrm{Up}_{64}(\langle\hat{v}, \hat{e}_p - \hat{e}_{\mathrm{bg}}\rangle)$ ($\beta_0$ init $10.0$, $1$ param; $\hat{L}_p \in \mathbb{R}^{64\times 64}$, aggregated via $\max_p z_{\mathrm{spatial}}(\hat{L}_p)$ for $P{>}1$ and min-max normalized to $S \in [0, 1]^{64\times 64}$).
  \item \emph{Proportional KL $+$ Soft-BCE Objective ($\gamma{=}2.0, \tau_{\mathrm{KL}}{=}1.0, w_{\mathrm{bce}}{=}0.5$):} Subtracting the per-image median floor $\tilde{T}_u = \max(T_u - (\mathrm{median}(T) + 0.01), 0)$ preserves secondary sparse peaks under power-sharpened target distribution $q_u = (\tilde{T}_u^\gamma + 10^{-6})/\sum_v(\tilde{T}_v^\gamma + 10^{-6})$ and soft binary target $y_u = \min(1, \tilde{T}_u / \max(\max_v \tilde{T}_v, 0.15))$:
  \begin{equation}
  \label{eq:fpn_distill_loss}
  \mathcal{L}_{\mathrm{distill}}(\hat{L}, T; \gamma, \tau_{\mathrm{KL}}, w_{\mathrm{bce}}) = D_{\mathrm{KL}}\!\bigl(q \,\big\|\, \mathrm{softmax}(\hat{L}/\tau_{\mathrm{KL}})\bigr) + w_{\mathrm{bce}}\,\mathrm{BCEWithLogits}(\hat{L}, y),
  \end{equation}
  trained for $12$ epochs with \texttt{AdamW} ($\mathrm{lr}{=}10^{-3}$, $\mathrm{wd}{=}10^{-4}$, cosine decay, $B{=}32$, ${\sim}25$\,min on $1{\times}$ RTX~3090) and frozen across all downstream VLMs and \texttt{OWLv2}.
\end{enumerate}

\noindent\textbf{Censored-Gaussian Calibration Across Unclipped and Rectified Scorers.}
On the scorer's native output grid $G_{\mathrm{nat}}$ with centered scores $\tilde{S} = S_{\mathrm{nat}} - \mu(S_{\mathrm{nat}})$, we compute the axis-averaged lag-$1$ spatial autocorrelation $r_1 = \mathrm{clip}\!\bigl(\frac{1}{D}\sum_{a=1}^D \mathrm{mean}(\tilde{S}_{-\mathrm{last},a}\tilde{S}_{-\mathrm{first},a}) / \mathrm{mean}(\tilde{S}^2),\, 0,\, 0.995\bigr)$ ($0$ if $\mathrm{mean}(\tilde{S}^2) \le 10^{-11}$; positively affine-invariant across raw $S_{\mathrm{nat}}$ and min-max normalized $\hat{S}_{\mathrm{nat}} \in [0, 1]$). Let $n_0 = \sum_{u \in G_{\mathrm{nat}}} \mathbf{1}\{\hat{S}_{\mathrm{nat}}(u) \le \epsilon\}$ ($\epsilon{=}10^{-4}$) and $p_0 = \min(0.98, n_0 / |G_{\mathrm{nat}}|)$ for $n_0 > 1$ ($p_0 := 0$ when $n_0 \le 1$, as on unclipped \texttt{FPN-Dual}; $p_0 \in [0.24, 0.69]$ on rectified \texttt{MC2-S0}). Modeling censored Gaussian background $Y = (Z - c)_+$ at quantile $c = \Phi^{-1}(p_0)$ ($q_0 = 1 - p_0$) yields $\mu(p_0) = \phi(c) - c q_0$ and $\sigma^2(p_0) = (1 + c^2) q_0 - c\phi(c) - \mu(p_0)^2$, mapping $\tau_0 = \sqrt{2\ln N_{\mathrm{eff}}}$ to
\[
N_{\mathrm{eff}} = \mathrm{clip}\!\left(|G_{\mathrm{nat}}|\frac{1-r_1}{1+r_1},\, \min(N_0, |G_{\mathrm{nat}}|),\, |G_{\mathrm{nat}}|\right),
\qquad
\tau(N_{\mathrm{eff}}, p_0) = \frac{(\tau_0 - c) - \mu(p_0)}{\sigma(p_0)} \quad (p_0 \in (0, 0.98]),
\]
with continuous limit $\tau(N_{\mathrm{eff}}, 0) = \tau_0$ ($c + \mu(p_0) \le 2.061 < \sqrt{2\ln 9} \le \tau_0$ for $p_0 \le 0.98, N_{\mathrm{eff}} \ge 9$, ensuring $\tau > 0$).

On $28{\times}28$ Gaussian noise fields ($N{=}784, p_0{=}0.5, c{=}0$), finite-sample Gumbel offset places the pre-$\mathrm{ReLU}$ mean peak at $3.175$ ($\approx 0.45$ below $\tau_0(784){=}3.651$, so $\tau_0$ acts as a parameter-free ${\sim}90$--$95\%$ upper-tail specificity bound). $\mathrm{ReLU}$ shrinks standard deviation to $\sigma_{\mathrm{ReLU}} = \sqrt{\tfrac{1}{2} - \tfrac{1}{2\pi}} \approx 0.5838$ ($\mu_{\mathrm{ReLU}} \approx 0.3989$), inflating empirical $\widehat{\mathrm{CNR}}_c$ from $3.175$ to $4.762$ (matching $(3.175 - \mu_{\mathrm{ReLU}})/\sigma_{\mathrm{ReLU}} = 4.756$ to $0.006$) and explaining why post-$\mathrm{ReLU}$ \texttt{MC2-S0} ($p_0{=}0.453$, mean $\widehat{\mathrm{CNR}}_c{=}4.464$ on \texttt{DocVQA}) triggers $87.0\%$ false zoom under $\tau_0$. With zero scorer-specific thresholds, $\tau(N_{\mathrm{eff}}, p_0)$ preserves \texttt{FPN-Dual} specificity ($67.0\%$ \texttt{V*} / $59.0\%$ \texttt{HR-4K} zoom; $11.0\%$/$3.0\%$ \texttt{DocVQA}/\texttt{InfoVQA} false zoom) while cutting \texttt{MC2-S0} false zoom on \texttt{DocVQA}/\texttt{InfoVQA} from $87.0\%$/$76.0\%$ to $23.0\%$/$16.0\%$ (beating manual $N_0$ root-pooling's $34.0\%$/$31.5\%$). End-to-end on $N{=}791$ ($N{=}2{,}191$), this lifts zero-shot \texttt{FPN-Dual} to $81.15\%$ ($76.29\%$, $+1.12$ to $+1.31$\,pp above \texttt{Uniform-576}) and $0$-train \texttt{MC2-S0} from $61.84\%$ ($69.99\%$ uncensored) to $76.75\%$ ($71.06\%$ on $N{=}2{,}191$, $+2.40$/$+14.88$\,pp over \texttt{FastV-552}/\texttt{QuietPrune-552}, beating both \texttt{VisionZip-552} and \texttt{FastV-552} on $N{=}791$).

\noindent\textbf{Box-Free Query Residual Architecture, Counterfactual Objective, and \texttt{pHash} Leakage Audit.}
Post-hoc image heuristics fail to fix the remaining $11.0\%$ header-triggered document pages without hurting sparse 4K targets (joint support gating changes 4-VQA by $-0.02$\,pp because header $\rho_{\mathrm{eff}}{=}0.039 \approx 0.031$ on \texttt{V*}; sub-leaf pixel energy overlaps at $0.055$ \texttt{DocVQA} vs.\ $0.067$ \texttt{V*}; and single-bin luminance flags risk disabling zoom on flat 4K desktop GUIs).
For optional domain specialization (\S\ref{sec:query_adapt}, Table~\ref{tab:transfer_adapt}), we freeze $100\%$ of \texttt{FPN-Dual} (including the $64{\times}64$ visual spatial pyramid $F_{\mathrm{pyr}}(x)$) and attach a zero-initialized $90{,}112$-parameter ($352$\,KB in \texttt{fp32}) orthogonal text-FiLM adapter. Let $V_r \in \mathbb{R}^{r \times 512}$ ($r{=}24$) hold the top-$r$ right singular vectors of unit CLIP query embeddings extracted from $80$ open-world \texttt{RealWorldQA} anchor prompts, defining orthogonal complement projector $P_\perp = I_{512} - V_r^\top V_r$. For any unit clause $\hat{e}_p \in \mathbb{S}^{511}$, let $e_\perp = P_\perp \hat{e}_p$ and norm gate $g = \min(1, \|e_\perp\|_2)$. Two bias-free bottleneck MLPs ($h{=}64$, zero-initialized output matrices $W_2^{\mathrm{f}}, W_2^{\mathrm{k}}$) parameterize
\begin{equation}
\label{eq:orth_adapter}
(\Delta\gamma_p, \Delta\beta_p) = g\,W_2^{\mathrm{f}}\,\mathrm{GELU}(W_1^{\mathrm{f}} e_\perp) \in \mathbb{R}^{256}, \qquad \Delta k_p = g\,W_2^{\mathrm{k}}\,\mathrm{GELU}(W_1^{\mathrm{k}} e_\perp) \in \mathbb{R}^{128},
\end{equation}
totaling $(512{\times}64 + 64{\times}256) + (512{\times}64 + 64{\times}128) = 49{,}152 + 40{,}960 = \mathbf{90{,}112}$ trainable parameters. Because $(\gamma_p{+}\Delta\gamma_p, \beta_p{+}\Delta\beta_p)$ and $\mathrm{Norm}(W_k\hat{e}_p{+}b_k{+}\Delta k_p)$ still modulate and match against the visual pyramid $F_{\mathrm{pyr}}(x)$ before \texttt{FPN-Dual}'s frozen conv head, the resulting map $S(x, q)$ remains spatially conditioned on local visual features in $x$ rather than adding an image-independent spatial bias.

Supervision uses zero bounding boxes. Starting from $120$ official \texttt{train}-split $(x, q, y^*)$ triplets ($40$ \texttt{DocVQA-train}, $40$ \texttt{ChartQA-train}, $40$ \texttt{WaveUI-train}), $64$-bit \texttt{pHash} deduplication (Hamming threshold $10$) against the evaluation images keeps $116$ disjoint items. On each item, we encode $K{=}256$ uniform tiles $V_0 \in \mathbb{R}^{256 \times d}$ on frozen \texttt{Qwen2.5-VL-7B} and compute baseline answer negative log-likelihood $\ell_0 = -\log p_{\mathrm{VLM}}(y^* \mid V_0, q)$, discarding items with $|y^*|{>}24$ tokens or unsolvable $\ell_0{>}4.5$. We then run a two-stage counterfactual sweep replacing masked regions by the mean visual token $\bar{v}$: (1) mask each of the $16$ $4{\times}4$ macro-quadrants $Q_m$ to obtain $\Delta_m^{(1)} = \max(0, \ell(V_{-Q_m}) - \ell_0)$; (2) refine the top-$4$ macro-quadrants at $8{\times}8$ root resolution $(r,c)$, setting $G_{r,c} = \max(0, \ell(V_{-(r,c)}) - \ell_0)$ ($0.25\,\Delta_m^{(1)}$ outside top-$4$; $33$ passes/item), bilinearly upsampled and min-max normalized to $T_{\mathrm{cf}} \in [0, 1]^{64\times 64}$ ($110$ non-degenerate maps, ${\sim}35$\,min one-time preprocessing on one RTX~3090). We optimize~\eqref{eq:orth_adapter} for $120$ \texttt{AdamW} steps ($\mathrm{lr}{=}3{\times}10^{-4}$, $\mathrm{wd}{=}10^{-3}$, minibatches of $8$ task $+$ $8$ anchor items) under~\eqref{eq:fpn_distill_loss} with $\mathcal{L}_{\mathrm{distill}}(\hat{L}, T_{\mathrm{cf}}; 2.0, 0.35, 0.25) + 16.0\,\mathrm{MSE}(\hat{L}_{\mathrm{anc}}, \hat{L}_{\mathrm{anc}}^{(0)})$, where $\hat{L}_{\mathrm{anc}}^{(0)}$ denotes frozen step-$0$ anchor logits.

We audit train--eval separation via $64$-bit perceptual hashing (\texttt{pHash}, Hamming threshold $10$): overlap is strictly $\mathbf{0/2{,}448}$ across all audited evaluation splits ($200$ prefix $+$ $500$ strided \texttt{DocVQA-val}, $298$ \texttt{ChartQA} after excluding $2$ train-matching images, $300$ prefix $+$ $500$ strided unseen \texttt{InfoVQA-val}, $259$ \texttt{ScreenSpot-Pro} 4K, $191$ \texttt{V*}, and $200$ \texttt{OCRBench}; minimum observed Hamming distance $\mathbf{12}$ across all pairs). Furthermore, evaluating $+110$-QA across full $n{=}800$ \texttt{HR-Bench 4K} ($400$ \texttt{FSP} $+$ $400$ \texttt{FCP}) and $5$-domain stratified \texttt{MME-RealWorld-Lite} ($n{=}250$, $50$/domain) confirms zero 4K scene-text zoom collapse: because~\eqref{eq:orth_adapter} modulates $F_{\mathrm{pyr}}(x)$ rather than adding an image-blind spatial prior, \texttt{HR-4K} zoom rate shifts only modestly ($65.0\%{\to}58.0\%$ overall; $71.0\%{\to}62.9\%$ across the $n{=}248$ 4K scene-text/sign queries), preserving Elastic accuracy on \texttt{HR-4K} ($69.38\%$ vs.\ $68.75\%$, $p{=}0.57$), 4K scene-text queries ($79.84\%$ vs.\ $79.44\%$, $p{=}1.00$; \texttt{FSP} $78.25\%$ vs.\ $78.25\%$, \texttt{FCP} $60.50\%$ vs.\ $59.25\%$), and \texttt{MME-RW} ($51.60\%$ vs.\ $52.40\%$, $p{=}0.73$).

To test cross-VLM transfer without overfitting, we deploy the \texttt{Qwen2.5-VL-7B}-trained $352$\,KB residual \emph{zero-shot} onto two distinct VLM families on \texttt{pHash}-clean \texttt{DocVQA} ($n{=}200$) and \texttt{V*Bench} ($n{=}191$, $1792^2$). On 2D-RoPE \texttt{GLM-4.1V-9B}, it lifts Elastic \texttt{DocVQA} by $\mathbf{+15.55\,\mathrm{pp}}$ ($69.99\%{\to}85.54\%$, $95\%$ CI $[+10.7, +20.7]$, $p{<}10^{-6}$) and $K{=}256$ by $\mathbf{+9.85\,\mathrm{pp}}$ ($52.37\%{\to}62.22\%$, $p{=}0.0066$; \texttt{V*} $-1.05$\,pp, $p{=}0.69$). On tile-position \texttt{InternVL3-8B}, it lifts single-tile $K{=}256$ \texttt{DocVQA} by $\mathbf{+13.57\,\mathrm{pp}}$ ($53.32\%{\to}66.89\%$, $p{<}10^{-6}$) and unchunked $[1, K^*, d]$ Elastic by $\mathbf{+6.29\,\mathrm{pp}}$ ($42.50\%{\to}48.79\%$, $p{=}0.0060$; \texttt{V*} $-2.62$\,pp, $p{=}0.125$). Without a global thumbnail, chunking adapted Elastic tokens into $[K^*/256, 256, d]$ tiles reaches only $49.38\%$ ($991$ tok); reserving $256$ tokens of the same budget $K^*$ for \texttt{InternVL3}'s $448^2$ thumbnail ($K^*{-}256$ for detail tiles when $K^*{>}256$) lifts zero-shot Elastic \texttt{DocVQA} by $\mathbf{+14.66\,\mathrm{pp}}$ ($42.50\%{\to}\mathbf{57.16\%}$, $764$ tok; $72.25\%$ \texttt{V*}) and adapted \texttt{Thumb-Elastic} to $\mathbf{73.75\%}$ ($\mathbf{+16.59\,\mathrm{pp}}$ over zero-shot \texttt{Thumb-Elastic}, and $\mathbf{+24.37\,\mathrm{pp}}$ over no-thumbnail chunking at the exact same $991$ mean tokens; $+6.86$\,pp over $K{=}256$; $70.16\%$ \texttt{V*}).

\noindent\textbf{Native-Aspect Dyadic Canvas vs.\ Square $1792^2$ Protocol.}
Main-body Panel~A and batch-$32$ serving pad inputs onto a square $1792^2$ canvas for fixed $4{,}096$-token parity. Choosing a native-aspect dyadic canvas $(H_c, W_c)$ of multiples of $224$\,px ($\le 64$ root tiles) improves both accuracy and speed on non-square inputs (\texttt{Qwen2.5-VL-7B}, Elastic). Holding fixed root-level $\tau_{\mathrm{root}} := \sqrt{2\ln N_0}$ constant across the $N{=}791$ 4-VQA stream to isolate canvas geometry, native-aspect zero-upscale tiling lifts macro accuracy from $76.09\%$ (square $1792^2$, $552$ mean tokens) to $77.29\%$ ($+7.0$\,pp on tall \texttt{InfoVQA} posters $58.3\%{\to}65.3\%$, \texttt{OCR} $97.0\%{\to}99.0\%$) while cutting mean tokens $18\%$ ($552 \to 453$, $392$\,ms); activating Eq.~\eqref{eq:noise_switch}'s native-grid $\tau(N_{\mathrm{eff}}, p_0)$ then lifts this same native-aspect arm further to $\mathbf{81.15\%}$ ($556$ mean tokens, $411$\,ms, \texttt{InfoVQA} $69.74\%$, Table~\ref{tab:frozen_vlm}B). On dense \texttt{PixMo-Count}, native-aspect tiling cuts MAE from $1.68$ to $\mathbf{1.48}$ ($-16\%$ tokens, $1.12\times$ faster).

\section{Empirical Operating Boundary Audits}
\label{app:elastic}

\subsection{\texttt{ScreenSpot-Pro} 4K GUI Box-Recall vs.\ Recognition-Ceiling Audit}
\label{app:diagnostics}

Evaluating zero-retraining \texttt{Qwen2.5-VL-7B} across $n{=}259$ \texttt{pHash}-clean 4K desktop GUI grounding queries on \texttt{ScreenSpot-Pro} separates pre-encoder coarse observability (Proposition~\ref{prop:criteria}(1)) from frozen-VLM icon semantics. At static $K{=}256$, open-world \texttt{FPN-Dual} misses specialized CAD/IDE toolbar icons where coarse semantic contrast vanishes ($27.0\%$ target-box fine-leaf recall, $26.25\%$ grounding accuracy). Expanding active support under \textbf{\peektok{} (Elastic)} lifts target-box fine-leaf recall to $86.1\%$ ($34.75\%$ accuracy), and adding \S\ref{sec:query_adapt}'s $352$\,KB ($110$-QA) box-free residual pushes fine-leaf recall to $\mathbf{94.2\%}$ ($34.36\%$ accuracy in $405\,\mathrm{ms}$). Unpruned \texttt{Dense-1792} ($4{,}096$ tokens, $2{,}018.7\,\mathrm{ms}$, $16.48\,\mathrm{GB}$) plateaus at the exact same $\mathbf{34.75\%}$ ($25.53\%$ icon / $40.00\%$ text), while higher-resolution \texttt{Dense-2688} ($9{,}216$ tokens, $5{,}083.6\,\mathrm{ms}$, $17.33\,\mathrm{GB}$) \emph{drops} $-8.11$\,pp to $26.64\%$ from unpruned desktop background dilution (the same fine-scale dilution that caps native-4K $L{=}4$ $3584^2$ tiles at $30.1$--$32.8\%$), confirming that \peektok{} reaches the frozen VLM's GUI recognition ceiling $5.0\times$--$12.6\times$ faster.

\subsection{Frozen \texttt{OWLv2} Detection and Overhead Break-Even Audit}
\label{app:owlv2}

Table~\ref{tab:owlv2} evaluates zero-retraining pre-encoder tokenization on an $86\mathrm{M}$ \texttt{OWLv2-Base-Patch16} detector~\citep{minderer2023owlv2} ($1024^2$ COCO small-object scenes, $n{=}250$). For mixed-scale tiles $(c_k, E_k)$, we bilinearly sample \texttt{OWLv2}'s learned 2D patch absolute position embedding (APE) grid at normalized centroids $2c_k/C - 1$ (\texttt{grid\_sample}, \texttt{align\_corners=False}) and set each token's box-regression prior bias via \texttt{OWLv2}'s $\epsilon$-smoothed logit $\log(u{+}10^{-4}) - \log(1{-}u{+}10^{-4})$ at its $1$-indexed bottom-right tile corner $u = (c_k + \tfrac{1}{2}E_k)/C$ (matching \texttt{OWLv2}'s native \texttt{normalize\_grid\_corner\_coordinates} convention without boundary divergence) with isotropic prior size $0.05$. Because \texttt{OWLv2} predicts boxes directly from these non-rotary APE tokens, the $2$-layer halo suppresses duplicate multi-scale proposals (gaining $+2.30\ \mathrm{AP}_{50}$ and $+1.17\ \mathrm{AP}_{75}$ over $4$-deep stacking at $K{=}901$) and retains $96.7\%$ of dense $\mathrm{AP}_S$ at $4.55\times$ fewer tokens ($3.03\times$ faster ViT). At the same time, both un-graphed $B{=}1$ \peektok{} ($39.1\,\mathrm{ms}$ scoring plus multi-round packing; $47.5$--$51.1\,\mathrm{ms}$ end-to-end) and single-pass \texttt{Disjoint Quadtree} ($26.7\,\mathrm{ms}$ scoring/packing; $35.9$--$38.7\,\mathrm{ms}$ end-to-end) confirm Proposition~\ref{prop:criteria}(2)'s break-even limit ($\rho^*{=}0$) whenever external scoring and packing approach or exceed the $36.1\,\mathrm{ms}$ dense ViT runtime.

\begin{table}[!htbp]
  \caption{Frozen \texttt{OWLv2-Base-Patch16} ($1024^2$, COCO small objects, $n{=}250$). At $K{=}901$, \peektok{} retains $96.7\%$ of \texttt{Dense} $\mathrm{AP}_S$ ($3.03\times$ faster ViT) while confirming Proposition~\ref{prop:criteria}(2)'s scorer break-even limit on sub-$100\mathrm{M}$ encoders.}
  \label{tab:owlv2}
  \vskip 0.04in
  \centering
  \scriptsize
  \setlength{\tabcolsep}{3.8pt}
  \begin{tabular}{@{}l r c c c c c c@{}}
    \toprule
    COCO Small-Object Sweep ($n{=}250$) & Tokens & $\mathrm{AP}_{50}$ & $\mathrm{AP}_{75}$ & $\mathbf{AP}_{S}$ & $\mathrm{Rec}_{50}$ & ViT (ms) & E2E (ms) \\
    \midrule
    \texttt{Dense-1024} ($1024^2$ ceiling) & $4{,}096$ & $48.97$ & $29.40$ & $16.49$ & $76.18$ & $36.10$ & $36.10$ \\
    \texttt{Uniform-640} ($640^2$ downscaled) & $1{,}600$ & $28.58$ & $0.60$ & $8.09$ & $60.01$ & $14.10$ & $14.10$ \\
    \midrule
    \textbf{\peektok{} ($2$-layer halo, \texttt{FPN-Dual})} & $400$ & $\mathbf{20.13}$ & $\mathbf{6.19}$ & $\mathbf{11.02}$ & $48.76$ & $\mathbf{8.72}$ & $47.53$ \\
    \peektok{} ($4$-deep, \texttt{FPN-Dual}) & $400$ & $19.00$ & $4.99$ & $10.20$ & $\mathbf{49.46}$ & $9.02$ & $45.92$ \\
    \texttt{Disjoint} Quadtree ($1$-pass \texttt{topk}, \texttt{FPN-Dual}) & $400$ & $19.69$ & $5.02$ & $10.92$ & $48.09$ & $9.08$ & $\mathbf{35.93}$ \\
    \midrule
    \textbf{\peektok{} ($2$-layer halo, \texttt{FPN-Dual})} & $600$ & $28.27$ & $8.90$ & $14.08$ & $\mathbf{58.86}$ & $\mathbf{10.30}$ & $49.48$ \\
    \peektok{} ($4$-deep, \texttt{FPN-Dual}) & $600$ & $27.20$ & $8.95$ & $13.50$ & $57.30$ & $10.35$ & $47.85$ \\
    \texttt{Disjoint} Quadtree ($1$-pass \texttt{topk}, \texttt{FPN-Dual}) & $600$ & $\mathbf{29.42}$ & $\mathbf{9.15}$ & $\mathbf{14.42}$ & $58.31$ & $10.42$ & $\mathbf{37.09}$ \\
    \midrule
    \textbf{\peektok{} ($2$-layer halo, \texttt{FPN-Dual})} & $901$ & $\mathbf{36.84}$ & $\mathbf{14.29}$ & $15.94$ {\tiny($96.7\%$)} & $66.82$ & $\mathbf{11.92}$ & $51.10$ \\
    \peektok{} ($4$-deep, \texttt{FPN-Dual}) & $901$ & $34.54$ & $13.12$ & $15.28$ & $65.11$ & $11.97$ & $49.60$ \\
    \texttt{Disjoint} Quadtree ($1$-pass \texttt{topk}, \texttt{FPN-Dual}) & $901$ & $36.61$ & $13.02$ & $\mathbf{16.06}$ & $\mathbf{66.96}$ & $12.03$ & $\mathbf{38.69}$ \\
    \bottomrule
  \end{tabular}
\end{table}

\clearpage
\section{Cross-Dimensional 1D/2D/3D From-Scratch Benchmarks and Sparse-Loss Derivation}
\label{app:nyquist}

\begin{figure}[!htbp]
  \centering
  \includegraphics[width=0.88\textwidth]{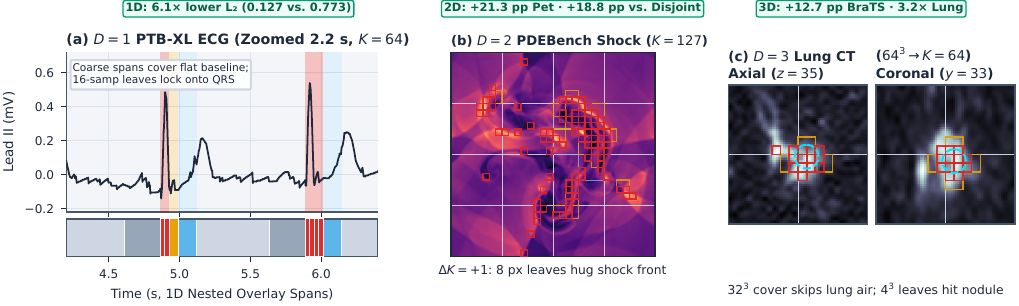}
  \caption{Unified $1{:}1$ adaptive tilings across 1D--3D (Algorithm~\ref{alg:compiler}): \textbf{(a)} 1D \texttt{PTB-XL} ECG~\citep{wagner2020ptbxl} ($4{,}096{\to}K{=}64$); \textbf{(b)} 2D \texttt{PDEBench} shock ($256^2{\to}K{=}127$); \textbf{(c)} 3D lung CT ($64^3{\to}K{=}64$, $64\times$ compression).}
  \label{fig:app_multimodal_1d2d3d}
\end{figure}

\begin{figure}[!htbp]
  \centering
  \includegraphics[width=0.88\textwidth]{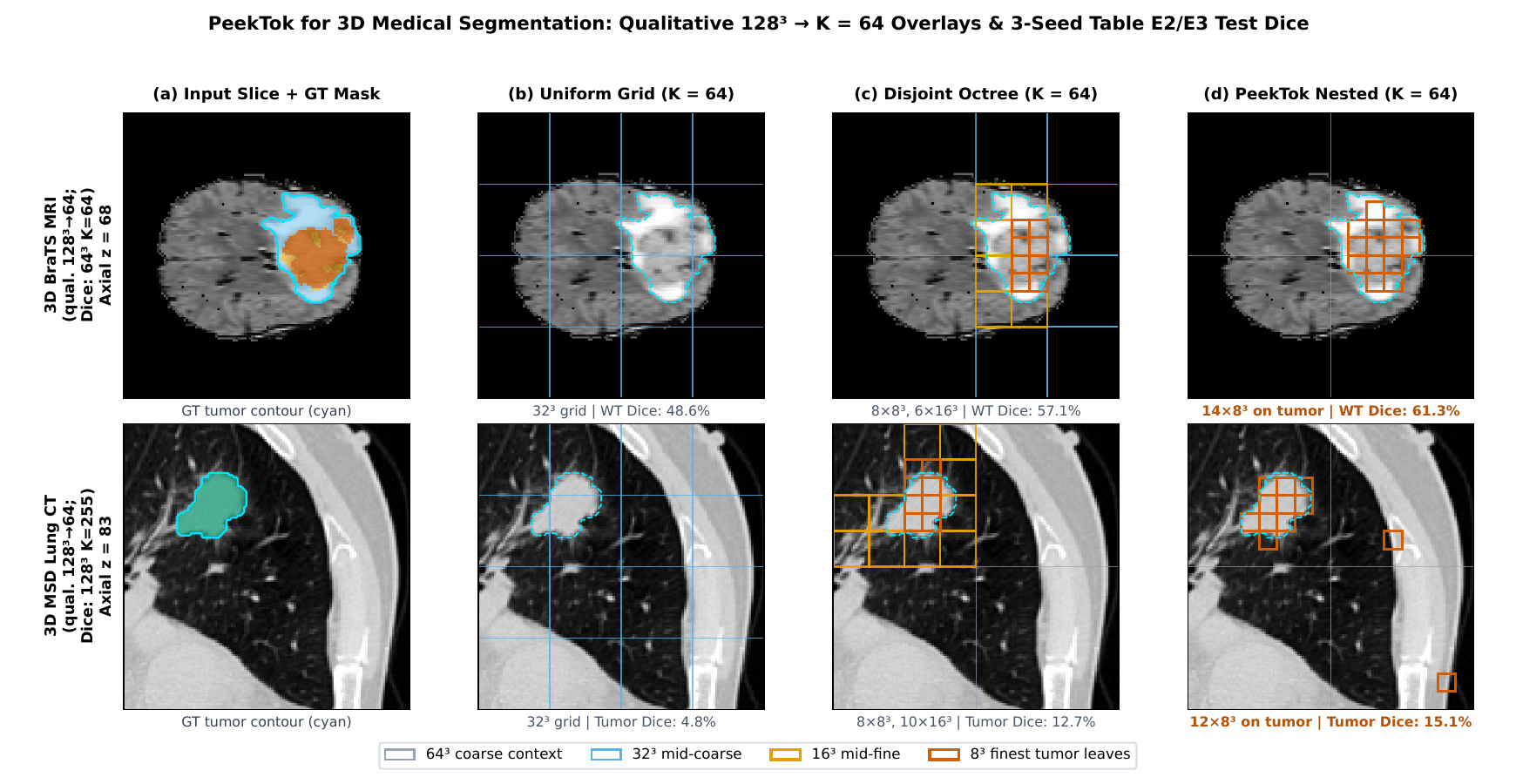}
  \caption{Qualitative 3D medical segmentation tilings ($128^3{\to}K{=}64$ axial slices) on \texttt{BraTS} MRI (top, $z{=}68$) and \texttt{MSD Lung} CT (bottom, $z{=}83$), paired with Tables~\ref{tab:app_3d_brats}--\ref{tab:app_3d_msd_medmnist} Dice: \textbf{(a)} input slice + GT tumor contour; \textbf{(b)} \texttt{Uniform} blurs margins; \textbf{(c)} disjoint octrees spill $7$ sibling cubes per split into background/air; \textbf{(d)} \peektok{} ($2$-layer halo) keeps $64^3$ context while focusing $8^3$ cubes on the tumor.}
  \label{fig:app_3d_seg_viz}
\end{figure}

Training $6$-layer, $192$-dim, $6$-head Transformers from scratch across three seeds $\{42, 43, 44\}$ tests nonlinear tree approximation scaling~\citep{cohen2001tree} across $D \in \{1, 2, 3\}$ (Figures~\ref{fig:app_multimodal_1d2d3d}--\ref{fig:app_3d_seg_viz}, Tables~\ref{tab:app_1d2d_nested}--\ref{tab:app_3d_msd_medmnist}). All runs optimize with \texttt{AdamW} ($\mathrm{lr}{=}8{\times}10^{-4}$, $\mathrm{wd}{=}10^{-2}$, cosine decay to $10^{-6}$, \texttt{bf16} AMP, gradient clip $1.0$, warmup $\lfloor\mathrm{epochs}/5\rfloor$, $20$\,ep default [$40$\,ep for 1D \texttt{Dense}], batch size $16$ on 1D/2D/\texttt{MedMNIST}, $8$ on $64^3$ and $4$ on $128^3$ \texttt{MSD}); tile selection is stop-gradient \texttt{topk} (conv scorer trained solely by auxiliary loss with weight $0.15$ on regression and $0.25$ on classification/segmentation, forward-only at test time), and dense 1D--3D outputs decode via a continuous coordinate-query \texttt{Scale-M-RoPE} cross-attention head. To ensure strict supervision parity across adaptive tree geometries, \textbf{all learned/tree variants (\peektok{} $2$-layer halo, \peektok{} $4$-deep, and \texttt{Disjoint} $1$-pass) share the identical ${\le}0.05\mathrm{M}$ \texttt{ModulusConvRouter} architecture and auxiliary target} ($0$ pretrained weights, $0$ extra annotations beyond the task's own training split, and $0$ RL; Table~\ref{tab:app_repro}): local high-frequency input energy $|X{-}\operatorname{AvgPool}(X)|$ on 1D/2D regression ($0.75$/$0.25$ blended with token latent residual $\|z_k{-}\bar{z}\|_2$ around spatial mean $\bar{z}$ on 2D PDE OOD), $0.65\,w_{\mathrm{pool}}{+}0.35\,\|\hat{z}_k{-}\bar{z}\|_2$ (attention-pool weights $w_{\mathrm{pool}}$ and unit-normalized token latents $\hat{z}_k$) on 3D \texttt{MedMNIST} classification, and pooled training-split foreground $+$ morphological edge $0.70\,\mathrm{fg}{+}0.30\,\mathrm{edge}$ on 2D/3D semantic segmentation ($0$-parameter \texttt{Local-Variance} scoring is also ablated directly in Tables~\ref{tab:app_1d2d_nested} and~\ref{tab:app_3d_msd_medmnist}). Capping overlap at two scales (\emph{$2$-layer halo}) prevents early gradient dilution across four redundant hotspot copies at tight budgets ($K{=}32$--$64$), while $4$-deep overlays and disjoint trees catch up at wider budgets ($K{=}127$--$511$).

\noindent\textbf{1D Oscillatory Carriers, 2D Contours, and \texttt{PDEBench} Extrapolation (Table~\ref{tab:app_1d2d_nested}, Figure~\ref{fig:app_multimodal_1d2d3d}).}
\begin{itemize}
  \item \textbf{1D \texttt{WavePacket} ($b{=}2$, $L{=}5$ octaves, $512$ train / $128$ val, $4{,}096$ samples):} Each pair sums a background wave $0.20\sin(4\pi x{+}\phi_{\mathrm{bg}})$ (shifted $+0.03$) with two Gaussian-enveloped chirps ($\sigma \in [0.014, 0.036]$, carrier $f \in [36, 96]$, amp $\in [0.75, 1.25]$) advected $+0.025$ and dispersed to $1.12\sigma$ (phase $+0.6$). Because $b{-}1{=}1$, selecting either half-interval under iterative $\texttt{avgpool}_2$ immediately triggers a zero-cost sibling swap, cutting $K{=}32$ seed SD by $45\%$ over $1$-pass $\texttt{maxpool}_2$ disjoint splits ($0.0321$ vs.\ $0.0586$) and reaching $9.5\times$ lower error at $K{=}128$ than \texttt{SpectralFNO1D-16}~\citep{li2021fno} ($0.0867$ vs.\ $0.8208$; $40$\,ep \texttt{Dense} $K{=}256$ hits $0.0628$). At $K{=}64$ ($3$ seeds), \texttt{Scale-M-RoPE} beats $s_{\min}$ \texttt{Point-RoPE} on every seed ($[0.1256, 0.1320]$ vs.\ $[0.1430, 0.1531]$), confirming footprint damping suppresses high-frequency phase aliasing across $5$ octaves.
  \item \textbf{2D \texttt{Oxford-IIIT Pet} ($256^2$, $b{=}4$, official \texttt{trainval} $3{,}680$ / \texttt{test} $512$-cap, $3$-class trimap: bg, body, official boundary) and \texttt{PDEBench}~\citep{takamoto2022pdebench} ($128^2{\to}256^2$ out-of-distribution [OOD]):} Thin object boundaries force disjoint quadtrees at $K{=}64$ to waste $75\%$ of split tokens off-contour ($0.71\%$ Boundary Dice), whereas $+1$-token nested overlays beat \texttt{Disjoint} $K{=}127$ at half the budget. Across piecewise-smooth 2D contours and $3$-seed 2D \texttt{PDEBench} / Helmholtz extrapolation (Rel-$L_2 \downarrow$), \texttt{Scale-M-RoPE} ($0.4776{\pm}0.0357$ OOD) eliminates continuous $\log_2 E$ aliasing ($0.5590$) while statistically tying $s_{\min}$ integer \texttt{Point-RoPE} ($0.4540{\pm}0.0198$) and \texttt{YaRN-2D}~\citep{peng2024yarn} ($0.4950{\pm}0.0084$; Helmholtz: \texttt{Scale-M-RoPE} $0.7618{\pm}0.0949$ vs.\ \texttt{Point-RoPE} $0.7659{\pm}0.0968$).
\end{itemize}

\begin{table}[!htbp]
  \centering
  \caption{Three-seed from-scratch 1D \texttt{WavePacket} ($4{,}096$ samples, $L{=}5$) and 2D \texttt{Oxford-IIIT Pet} trimap semantic segmentation ($256^2$, reporting \texttt{MeanFG} / \texttt{Thin-Boundary} Dice \%).}
  \label{tab:app_1d2d_nested}
  \vskip 0.05in
  \scriptsize
  \setlength{\tabcolsep}{1.8pt}
  \begin{tabular}{@{}l c c c@{}}
    \toprule
    \textbf{A.\ 1D \texttt{WavePacket} ($4{,}096$ samples, Rel-$L_2 \downarrow$)} & $K{=}32$ ($128\times$) & $K{=}64$ ($64\times$) & $K{=}128$ ($32\times$) \\
    \midrule
    \textbf{\peektok{} ($2$-layer halo)} & $\mathbf{0.3710 \pm 0.0321}$ & $0.1273 \pm 0.0151$ & $0.0867 \pm 0.0158$ \\
    \textbf{\peektok{} ($4$-deep)} & $0.3758 \pm 0.0384$ & $0.1298 \pm 0.0169$ & $0.0867 \pm 0.0158$ \\
    \texttt{Disjoint} Binary Tree ($1$-pass) & $0.3846 \pm 0.0586$ & $\mathbf{0.1250 \pm 0.0178}$ & $0.0942 \pm 0.0011$ \\
    \texttt{Local-Variance} ($0$-param scorer) & $0.4074 \pm 0.0327$ & $0.1263 \pm 0.0168$ & $\mathbf{0.0741 \pm 0.0116}$ \\
    \texttt{Uniform} {\tiny(\texttt{FNO1D-16} $0.8208$; \texttt{Dense} $K{=}256$: $0.0668{\pm}0.0029$)} & $0.8203 \pm 0.0000$ & $0.7727 \pm 0.0822$ & $0.2511 \pm 0.0910$ \\
    \multicolumn{4}{@{}l}{\emph{Matched $20$\,ep $K{=}64$ RoPE ($3$ seeds):} \texttt{Scale-M-RoPE} $\mathbf{0.1286{\pm}0.0033}$ vs.\ $s_{\min}$ \texttt{Point} $0.1472{\pm}0.0052$ ($-12.6\%$; $19.8$ vs.\ $4.1$\,ms \texttt{Dense} $K{=}256$)} \\
    \midrule
    \textbf{B.\ 2D \texttt{Oxford-IIIT Pet} ($256^2$, \texttt{FG}/\texttt{Bnd} \%)} & $K{=}64$ ($16\times$) & $K{=}127$ ($8\times$) & $K{=}256$ ($4\times$) \\
    \midrule
    \textbf{\peektok{} ($2$-layer halo)} & $\mathbf{41.49{\pm}1.58}$ / $\mathbf{19.50{\pm}2.33}$ & $42.24{\pm}4.19$ / $19.68{\pm}8.78$ & $46.89{\pm}0.58$ / $\mathbf{28.05{\pm}0.79}$ \\
    \textbf{\peektok{} ($4$-deep)} & $37.56{\pm}4.08$ / $11.66{\pm}9.14$ & $\mathbf{43.16{\pm}1.01}$ / $\mathbf{22.11{\pm}2.97}$ & $\mathbf{47.18{\pm}0.86}$ / $27.68{\pm}1.69$ \\
    \texttt{Disjoint} Quadtree ($1$-pass) & $31.34{\pm}0.55$ / $\phantom{0}0.71{\pm}0.38$ & $41.37{\pm}1.79$ / $18.58{\pm}3.69$ & $44.29{\pm}2.04$ / $22.85{\pm}3.89$ \\
    \texttt{Uniform} & $31.04{\pm}0.31$ / $\phantom{0}0.28{\pm}0.25$ & $37.08{\pm}9.45$ / $\phantom{0}9.66{\pm}15.51$ & $36.16{\pm}5.29$ / $\phantom{0}6.72{\pm}8.69$ \\
    \texttt{Local-Variance} ($0$-param scorer) & $29.86{\pm}0.31$ / $\phantom{0}0.00{\pm}0.01$ & $30.93{\pm}0.06$ / $\phantom{0}1.02{\pm}1.27$ & $35.75{\pm}1.99$ / $10.41{\pm}3.07$ \\
    \multicolumn{4}{@{}l}{\emph{$20$\,ep $K{=}64$ RoPE:} \texttt{Scale} $45.66$/$28.09$ vs.\ \texttt{Point} $45.87$/$28.26$; \texttt{Dense} $K{=}1024$: $42.04{\pm}6.78$/$22.01{\pm}10.21\%$ ($18.0$--$19.9$ vs.\ $7.5$\,ms \texttt{Dense})} \\
    \bottomrule
  \end{tabular}
\end{table}

\noindent\textbf{3D Medical Volumes and Skip-Decoder Trade-Off (Tables~\ref{tab:app_3d_brats}--\ref{tab:app_3d_msd_medmnist}, Figure~\ref{fig:app_3d_seg_viz}).}
In 3D ($b{=}8$), one disjoint octree split wastes $7$ sibling cubes ($\Delta K{=}{+}7$, or $21$ extra tokens per isolated $4^3$ block). On \texttt{BraTS} ($484$ MRIs, Table~\ref{tab:app_3d_brats}), $2$-layer halo \peektok{} leads all 3D ViTs in \texttt{WT} Dice across budgets, cuts $K{=}64$ \texttt{MeanDice} seed SD $4\times$ vs.\ $4$-deep ($9.54\%{\to}2.39\%$), and gains $+2.3$\,pp \texttt{MeanDice} across all $3$ seeds from \texttt{Scale-M-RoPE} over $s_{\min}$ \texttt{Point-RoPE} ($49.26{\pm}0.77\%$ vs.\ $46.98{\pm}0.16\%$, where $32^3$ cubes span $512\times$ the volume of $4^3$ leaves). Matching Proposition~\ref{prop:criteria}(2), tree overhead outweighs short-sequence ViTs ($19.8$ vs.\ $4.1$\,ms at $K{=}256$ in 1D; $18.0$ vs.\ $7.5$\,ms at $K{=}1024$ in 2D), crosses break-even on $64^3$ ($27.9$ vs.\ $36.6$\,ms, $1.3\times$), and yields $9.7\times$--$11.3\times$ speedups on $128^3$ ($130.3$--$150.9$ vs.\ $1{,}466.9$\,ms at $K{=}32{,}768$). On \texttt{MSD Task06\_Lung} ($N_{\mathrm{tr}}{=}50$, Table~\ref{tab:app_3d_msd_medmnist}A), \texttt{Dense} $K{=}4096$ collapses to $0.35\%$ Dice while \peektok{} reaches $14.87\%$ ($64^3$) and $15.63\%$ ($128^3$); on \texttt{MedMNIST} 3D~\citep{yang2023medmnist} (Panel~B), \peektok{}-$255$ matches or beats 3D-ResNets from scratch. Adding a 2-layer 3D \texttt{ConvStem} ($16$ ch) yields $49.52{\pm}11.13\%$ \texttt{BraTS} MeanDice ($K{=}255$, peak $61.58\%$, $17.6$\,ms) and $8.12{\pm}4.57\%$ on $128^3$ \texttt{Lung}, showing domain \texttt{Conv3DUNet}s~\citep{cicek2016unet3d} win small-sample 3D segmentation via multi-scale U-Net skip decoders rather than patch stems alone.

\paragraph{Why Pure Horvitz--Thompson Soft-Dice Stalls at $2{,}576{:}1$ Background Imbalance.}
When a lung tumor occupies $<0.04\%$ of a CT volume, inverse-probability weighting makes background false positives dominate the soft-Dice denominator so heavily at random initialization that each individual background query receives almost zero repulsive gradient. Formally, our continuous 3D point-query head uses a single multi-head \texttt{Scale-M-RoPE} cross-attention block where continuous query coordinates $q \in \Omega$ ($\tilde{E}_q{=}0$) attend to the $K$ encoded mixed-scale tokens. To train it without materializing dense $128^3$ voxel logits at every step, we draw a stratified sample $\mathcal{S} = \mathcal{S}_{\mathrm{fg}} \sqcup \mathcal{S}_{\mathrm{bg}}$ of $m_+$ foreground voxels from $\Omega_{\mathrm{FG}}$ and $m_- = m_+$ background voxels from $\Omega_{\mathrm{BG}}$, assigning Horvitz--Thompson inverse-probability weights $w_{\mathrm{fg}} = |\Omega_{\mathrm{FG}}|/(|\Omega|m_+)$ and $w_{\mathrm{bg}} = |\Omega_{\mathrm{BG}}|/(|\Omega|m_-)$ so $\sum_{i \in \mathcal{S}} w_i p_i$ is an unbiased estimator of full-volume foreground mass. Under the Horvitz--Thompson soft-Dice loss $\mathcal{L}_{\mathrm{ht\_dice}} = 1 - \frac{2\,\mathrm{inter}}{\mathrm{denom}}$ with $\mathrm{inter} = \sum_{i \in \mathcal{S}_{\mathrm{fg}}} w_{\mathrm{fg}} p_i$ and $\mathrm{denom} = \sum_{i \in \mathcal{S}_{\mathrm{fg}}} w_{\mathrm{fg}}(1 + p_i) + \sum_{j \in \mathcal{S}_{\mathrm{bg}}} w_{\mathrm{bg}} p_j$, differentiating with respect to any background prediction $p_{\mathrm{bg}}$ ($y_{\mathrm{bg}} = 0$) at step-0 random initialization ($p_i \approx \tfrac{1}{2}$ spatially constant across point queries) yields $\mathrm{inter} \approx \tfrac{1}{2}|\Omega_{\mathrm{FG}}|/|\Omega|$ and $\mathrm{denom} \approx \tfrac{3}{2}|\Omega_{\mathrm{FG}}|/|\Omega| + \tfrac{1}{2}|\Omega_{\mathrm{BG}}|/|\Omega| \approx \tfrac{1}{2}|\Omega_{\mathrm{BG}}|/|\Omega|$ whenever $|\Omega_{\mathrm{BG}}| \gg |\Omega_{\mathrm{FG}}|$, giving
\[
\frac{\partial\,\mathcal{L}_{\mathrm{ht\_dice}}}{\partial p_{\mathrm{bg}}}
\;=\; \frac{2\,w_{\mathrm{bg}}\,\mathrm{inter}}{\mathrm{denom}^2}
\;\approx\; \frac{4}{m_-}\,\frac{|\Omega_{\mathrm{FG}}|}{|\Omega_{\mathrm{BG}}|}
\;\propto\; \frac{|\mathrm{FG}|}{m_-\,|\mathrm{BG}|}.
\]
In full-torso \texttt{MSD Task06\_Lung} ($0.0388\%$ mean tumor occupancy, $2{,}576{:}1$ background-to-tumor imbalance, $m_-{=}2{,}048$), this gradient collapses to $\partial\mathcal{L}_{\mathrm{ht\_dice}}/\partial p_{\mathrm{bg}} \approx \mathbf{7.6 \times 10^{-7}}$. It vanishes numerically against unweighted $50/50$ balanced cross-entropy ($\mathcal{L}_{\mathrm{bal\_ce}}$), locking $0.04\,\mathcal{L}_{\mathrm{bal\_ce}} + 0.96\,\mathcal{L}_{\mathrm{ht\_dice}}$ into an all-foreground plateau ($0.03\%$--$0.22\%$ Dice at $64^3$; $4.15\%$ \peektok{} vs.\ $2.52\%$ \texttt{Disjoint} at $128^3$). Combining stratified sample soft-Dice ($\mathcal{L}_{\mathrm{bal\_dice}}$ with $w_i \equiv 1$, whose step-0 false-positive gradient scales as $\Theta(1/m_-) \approx 1.2{\times}10^{-4}$, two orders of magnitude larger) with Horvitz--Thompson calibration via
\[
\mathcal{L}_{\mathrm{seg}} = 0.35\,\mathcal{L}_{\mathrm{bal\_ce}} + 0.35\,\mathcal{L}_{\mathrm{bal\_dice}} + 0.30\,\mathcal{L}_{\mathrm{ht\_dice}}
\]
restores an immediate $\Theta(1/m_-)$ repulsive background gradient from step~0 while preserving unbiased volume calibration.

\begin{table}[!htbp]
  \centering
  \caption{Three-seed from-scratch 3D \texttt{BraTS} multi-modal brain tumor MRI segmentation (\texttt{Task01\_BrainTumour}, $484$ $4$-channel volumes, $387$ train / $97$ val, $64^3$, scales $(32,16,8,4)$, $b{=}8$), reporting Whole-Tumor (\texttt{WT}), Tumor-Core (\texttt{TC}), Enhancing-Tumor (\texttt{ET}), and \texttt{MeanDice} (\%).}
  \label{tab:app_3d_brats}
  \vskip 0.05in
  \scriptsize
  \setlength{\tabcolsep}{2.4pt}
  \begin{tabular}{@{}l c c c@{}}
    \toprule
    3D \texttt{BraTS} (\texttt{WT}/\texttt{TC}/\texttt{ET}/\textbf{\texttt{Mean}} \%) & $K{=}64$ ($64\times$) & $K{=}127$ ($32\times$) & $K{=}255$ ($16\times$) \\
    \midrule
    \textbf{\peektok{} ($2$-layer halo)} & $\mathbf{61.33}$/$42.27$/$18.39$/$\mathbf{40.66{\pm}2.39}$ & $\mathbf{63.86}$/$44.14$/$\mathbf{24.60}$/$44.20{\pm}1.76$ & $\mathbf{67.42}$/$51.45$/$27.89$/$48.92{\pm}3.28$ \\
    \textbf{\peektok{} ($4$-deep)} & $56.07$/$35.46$/$17.21$/$36.25{\pm}9.54$ & $62.41$/$42.08$/$21.99$/$42.16{\pm}3.24$ & $67.40$/$49.32$/$27.07$/$47.93{\pm}5.11$ \\
    \texttt{Disjoint} Octree ($1$-pass) & $57.14$/$\mathbf{43.35}$/$18.55$/$39.68{\pm}3.45$ & $62.33$/$\mathbf{47.34}$/$23.42$/$\mathbf{44.36{\pm}2.70}$ & $66.65$/$\mathbf{51.65}$/$\mathbf{29.42}$/$\mathbf{49.24{\pm}3.88}$ \\
    \texttt{Uniform} & $48.59$/$27.53$/$11.97$/$29.36{\pm}9.88$ & $58.02$/$40.61$/$18.39$/$39.01{\pm}1.15$ & $62.19$/$44.46$/$20.92$/$42.52{\pm}0.26$ \\
    \midrule
    \emph{$20$\,ep $K{=}64$ RoPE ($64^3$)} & \multicolumn{3}{c}{\texttt{Scale-M-RoPE} $\mathbf{49.26{\pm}0.77\%}$ vs.\ $s_{\min}$ \texttt{Point-RoPE} $46.98{\pm}0.16\%$ \texttt{MeanDice}} \\
    \emph{$20$\,ep \texttt{Dense ViT} ($K{=}4096$)} & \multicolumn{3}{c}{$65.15$ \texttt{WT} / $63.82$ \texttt{TC} / $42.10$ \texttt{ET} / $57.02{\pm}0.80\%$ \texttt{Mean} ($27.9$--$30.3$ vs.\ $36.6$\,ms)} \\
    \emph{Dense Domain Ref.\ (\texttt{Conv3DUNet}~\citep{cicek2016unet3d})} & \multicolumn{3}{c}{\emph{$87.52{\pm}0.13\%$ \texttt{WT} / $76.07{\pm}0.24\%$ \texttt{TC} / $64.46{\pm}0.48\%$ \texttt{ET} / $76.02{\pm}0.22\%$ \texttt{MeanDice} ($14.15\,\mathrm{ms}$)}} \\
    \bottomrule
  \end{tabular}
\end{table}

\begin{table}[!htbp]
  \centering
  \caption{\textbf{Panel~A:} Three-seed from-scratch 3D \texttt{MSD Task06\_Lung} off-center thoracic CT tumor segmentation ($50$ train / $13$ val, $b{=}8$, scales $(32,16,8,4)$) across $64^3$, zero-shot $64^3{\to}128^3$ OOD extrapolation, and native $128^3$ ($64\times$--$256\times$ compression). \textbf{Panel~B:} Three-seed 3D \texttt{NoduleMNIST3D} and \texttt{VesselMNIST3D} ($64^3$, scales $(16,8,4)$) classification accuracy (\%).}
  \label{tab:app_3d_msd_medmnist}
  \vskip 0.05in
  \scriptsize
  \setlength{\tabcolsep}{2.2pt}
  \begin{tabular}{@{}l c c c@{}}
    \toprule
    \textbf{A.\ 3D \texttt{MSD Task06\_Lung} (Tumor Dice \%)} & $64^3$ ($K{=}64 / 127 / 255$) & Zero-Shot $64^3{\to}128^3$ OOD & Native $128^3$ ($K{=}127 / 255 / 511$) \\
    \midrule
    \textbf{\peektok{} ($2$-layer halo)} & $\mathbf{14.87{\pm}1.5}$ / $\mathbf{12.06{\pm}1.4}$ / $10.24{\pm}1.4$ & $5.45{\pm}4.8$ / $3.51$ / $2.52$ & $11.55{\pm}7.0$ / $15.09{\pm}4.6$ / $15.63{\pm}1.1$ \\
    \textbf{\peektok{} ($4$-deep)} & $12.44{\pm}2.5$ / $10.77{\pm}0.9$ / $9.74{\pm}0.9$ & $\mathbf{5.77{\pm}1.2}$ / $\mathbf{3.55}$ / $0.81$ & $\mathbf{12.88{\pm}6.2}$ / $\mathbf{15.27{\pm}3.6}$ / $15.77{\pm}2.6$ \\
    \texttt{Disjoint} Octree ($1$-pass) & $9.01{\pm}0.8$ / $8.73{\pm}1.5$ / $9.78{\pm}1.7$ & $4.34{\pm}1.4$ / $2.20$ / $\mathbf{3.58}$ & $9.14{\pm}2.1$ / $12.66{\pm}2.1$ / $\mathbf{16.50{\pm}0.9}$ \\
    \texttt{Local-Variance} ($0$-param scorer) & $4.63{\pm}0.2$ / $4.46{\pm}0.4$ / $4.41{\pm}0.1$ & $0.02$ / $0.00$ / $0.34$ & \emph{collapses onto rib/pleural edges} \\
    \texttt{Uniform} & $3.30{\pm}0.0$ / $3.44{\pm}0.5$ / $5.21{\pm}0.2$ & $1.56{\pm}0.3$ / $1.96$ / $0.88$ & $4.44{\pm}0.7$ / $4.78{\pm}0.3$ / $4.05{\pm}1.0$ \\
    \emph{3D \texttt{Dense ViT} \& Latency} & \multicolumn{3}{c}{$64^3$ $K{=}4096$: $0.35{\pm}0.01\%$ ($36.6$\,ms); $128^3$ \peektok{} $130$--$151$ vs.\ $1{,}467$\,ms ($9.7\times$--$11.3\times$)} \\
    \emph{Dense Domain Ref.\ (\texttt{Conv3DUNet}, $N_{\mathrm{tr}}{=}50$)} & \emph{$39.56 \pm 3.97\%$ ($7.18\,\mathrm{ms}$)} & --- & \emph{$40.07 \pm 2.25\%$ ($47.75\,\mathrm{ms}$)} \\
    \midrule
    \textbf{B.\ 3D \texttt{MedMNIST} Classification ($64^3$, Acc \%)} & \multicolumn{2}{c}{\texttt{NoduleMNIST3D} ($K{=}64 / 127 / 255$)} & \texttt{VesselMNIST3D} ($K{=}64 / 127 / 255$) \\
    \midrule
    \textbf{\peektok{} ($2$-layer halo)} & \multicolumn{2}{c}{$80.97{\pm}3.99$ / $84.34{\pm}3.67$ / $\mathbf{85.52{\pm}2.25}$} & $86.77{\pm}1.53$ / $87.45{\pm}1.82$ / $87.65{\pm}1.07$ \\
    \textbf{\peektok{} ($4$-deep)} & \multicolumn{2}{c}{$79.69{\pm}3.25$ / $83.65{\pm}0.52$ / $83.72{\pm}1.50$} & $87.64{\pm}1.97$ / $86.08{\pm}1.31$ / $\mathbf{88.34{\pm}1.97}$ \\
    \texttt{Disjoint} Octree ($1$-pass) & \multicolumn{2}{c}{$80.80{\pm}4.64$ / $83.82{\pm}1.83$ / $79.44{\pm}3.95$} & $\mathbf{88.17{\pm}0.64}$ / $\mathbf{88.36{\pm}0.81}$ / $87.47{\pm}1.41$ \\
    \texttt{Uniform} & \multicolumn{2}{c}{$\mathbf{83.72{\pm}3.89}$ / $83.82{\pm}4.85$ / $84.93{\pm}2.46$} & $87.10{\pm}1.15$ / $87.29{\pm}2.23$ / $86.78{\pm}1.99$ \\
    \texttt{Local-Variance} ($0$-param scorer) & \multicolumn{2}{c}{$79.69{\pm}2.73$ / $80.73{\pm}3.24$ / $80.87{\pm}1.08$} & $85.90{\pm}2.12$ / $88.19{\pm}0.60$ / $86.93{\pm}0.51$ \\
    \emph{\texttt{Dense ViT} ($K{=}4{,}096$, full $64^3$ grid)} & \multicolumn{2}{c}{\emph{$83.47{\pm}1.31$}} & \emph{$88.54{\pm}0.00$ ($4.40\,\mathrm{ms}$)} \\
    \bottomrule
  \end{tabular}
\end{table}

\end{document}